\documentclass{article} 
\usepackage{iclr2027_conference,times}

\newcommand{\blue}[1]{{#1}}

\usepackage{amsmath,amsfonts,bm}

\def\Figref#1{Figure~\ref{#1}}

\def\eqref#1{equation~\ref{#1}}

\def\1{\bm{1}}

\def\rva{{\mathbf{a}}}

\def\rvx{{\mathbf{x}}}

\def\vtheta{{\bm{\theta}}}

\def\mA{{\bm{A}}}

\def\mF{{\bm{F}}}

\def\mL{{\bm{L}}}

\def\mR{{\bm{R}}}

\def\mT{{\bm{T}}}

\DeclareMathAlphabet{\mathsfit}{\encodingdefault}{\sfdefault}{m}{sl}
\SetMathAlphabet{\mathsfit}{bold}{\encodingdefault}{\sfdefault}{bx}{n}

\def\gA{{\mathcal{A}}}

\def\gM{{\mathcal{M}}}

\def\gO{{\mathcal{O}}}

\def\gS{{\mathcal{S}}}

\def\gV{{\mathcal{V}}}

\def\sN{{\mathbb{N}}}

\newcommand{\pdata}{p_{\rm{data}}}

\newcommand{\Ptrain}{\hat{P}_{\rm{data}}}

\newcommand{\E}{\mathbb{E}}

\newcommand{\R}{\mathbb{R}}

\newcommand{\softmax}{\mathrm{softmax}}

\newcommand{\KL}{D_{\mathrm{KL}}}

\newcommand{\normltwo}{L^2}

\newcommand{\normmax}{L^\infty}

\usepackage{hyperref}
\usepackage{url}

\usepackage{amsthm}
\usepackage{wrapfig}
\usepackage{graphicx}
\usepackage{subfigure}
\usepackage{caption}
\usepackage{booktabs}
\usepackage{xltabular}
\usepackage{multirow} 
\usepackage{titletoc}

\newtheorem{theorem}{Theorem}
\newtheorem{corollary}{Corollary}
\newtheorem{lemma}{Lemma}
\newtheorem{remark}{Remark}
\newtheorem{proposition}{Proposition}
\newtheorem{property}{Property}
\newtheorem{example}{Example}
\newtheorem{definition}{Definition}
\newtheorem{assumption}{Assumption}

\newcommand{\mytitle}{Transformer Depth Up-Scaling: An Infinite-Depth Perspective}

\title{\mytitle}

\author{\makebox[0.464\textwidth][l]{Tianyi Han} \\
\small Hong Kong Polytechnic University, HK \\
\footnotesize\texttt{tian1.han@connect.polyu.hk} \\
\And
\makebox[0.475\textwidth][l]{Zicheng Qiu} \\
\small Shenzhen Research Institute, \\
\small Hong Kong Polytechnic University, HK \\
\footnotesize\texttt{zicheng.qiu@connect.polyu.hk} \\
\AND
\makebox[0.464\textwidth][l]{Hongfeng Zhou} \\
\small Shenzhen VPAI Info \& Tech Co., Ltd., CN \\
\footnotesize\texttt{zhou.hongfeng@vpclub.cn} \\
\And
\makebox[0.475\textwidth][l]{Dongdong Zhan} \\
\small CITIC Telecom International Holdings Limited, HK \\
\footnotesize\texttt{adanzhan@citictel.com } \\
\AND
\makebox[0.464\textwidth][l]{Zhensheng Di} \\
\small Tsinghua University, CN \\
\footnotesize\texttt{dizhensheng@sz.tsinghua.edu.cn} \\
\And
\makebox[0.475\textwidth][l]{Lili Jia} \\
\small Tsinghua University, CN \\
\footnotesize\texttt{jialili@sz.tsinghua.edu.cn} \\
\AND
\makebox[0.464\textwidth][l]{Wei Liu} \\
\small Wuhan University, CN \\
\small Hong Kong Polytechnic University, HK \\
\footnotesize\texttt{lwdsdqqb@gmail.com}\\
\And
\makebox[0.475\textwidth][l]{Guan Wang} \\
\small Hong Kong Polytechnic University, HK \\
\footnotesize\texttt{guan1.wang@polyu.edu.hk} \\
}

\newcommand{\dt}{\frac{\mathrm{d}}{\mathrm{d}t}}

\iclrfinalcopy 
\begin{document}

\maketitle

\begin{abstract}
    Progressive training iteratively up-scales small checkpoints to reduce the cost of training large language models.
    We observe that, as base-model depth increases, layer concatenation leads to greater performance degradation immediately after up-scaling, whereas in-place stacking becomes more stable.
    Inspired by this depth-dependence trend, we consider an infinite-depth formulation of Transformers, treating depth up-scaling as continuation of parameters and study the consistency problems with a controlled ODE.
    A criterion on this ODE's terminal-state ensures the consistent next-token predictions between the base and the up-scaled models.
    For base models of depth $L$, piecewise-constant simple-continuation yields an $\gO(L^{-1})$ terminal-state error and thus asymptotically preserves immediate performance.
    As a concrete continuation scheme, scaled stacking approximates the Euler refinement of simple-continuation, with the same error order uniformly over growth-factors.
    Moreover, the ODE's adjoint gives $\gO(L^{-1})$-consistent directional derivatives, providing a criterion for preserving descent directions.
    Benchmarking and progressive training provide support for these consistency results.
    The connection to looped Transformers and multigrid methods is elaborated on in the Discussions section.
\end{abstract}

\section{Introduction}

Scaling laws suggest that the performance of large language models (LLMs) predictably improves given sufficient data and compute \citep{kaplan2020scaling,hoffmann2022training}.
Training from scratch, however, incurs escalating computational, energy, and engineering costs \citep{biderman2023pythia}.
\emph{Model up-scaling} offers a promising alternative that grows a model progressively throughout training \citep{samragh2024scaling,du2024stacking,wang2024lemon}.
Given a target model with a predetermined width and depth, training starts from a shallower and narrower model rather than from a randomly initialized target-scale model.
When the smaller model is trained close to completion, model up-scaling is applied to expand it into a larger model, which is then trained further.
Repeating this alternating cycle of training and expansion gradually grows the model until it reaches the target scale and finishes training.
Closely related strategies have been studied under terms such as progressive, staged, and continual training \citep{bengio2006greedy,hinton2006fast,li2020shallow,li2022automated,shen2022staged,pan2024preparing,yanoefficient}.

In practice, model up-scaling substantial saves the training FLOPs and compute \citep{young2024yi,kim2024solar,infixv1}.
Comparing various depth- and width-growth methods for decoder-only Transformers, \citet{du2024stacking} find that \emph{depth up-scaling} via layer duplication is most effective and adopt full-block \emph{concatenation} ($(l_1,l_2,l_1,l_2)$, see \Figref{fig:concatenation}).
At matched loss, concatenation reduces training FLOPs by nearly 50\% over training from scratch, delivers the highest FLOP efficiency among evaluated growth methods, and surpasses both competing baselines and from-scratch training on most downstream metrics.
This concatenation strategy has also been applied to a 560B modern-scale LLM reported by \citet{meituanlongcatteam2025longcatflashtechnicalreport}.

Furthermore, empirical ablations show that exact function preservation \citep{chen2015net2net,shen2022staged} is unnecessary for progressive training, countering the design of LLaMA-Pro \citep{wu2024llama}.
Nevertheless, preserving performance remains important, since severe initial degradation can cause continual training to collapse \citep{dong2020towards,du2024stacking}.

\begin{figure}[htbp]
    \centering
    \subfigure[Stacking.]{
        \includegraphics[width=0.45\textwidth]{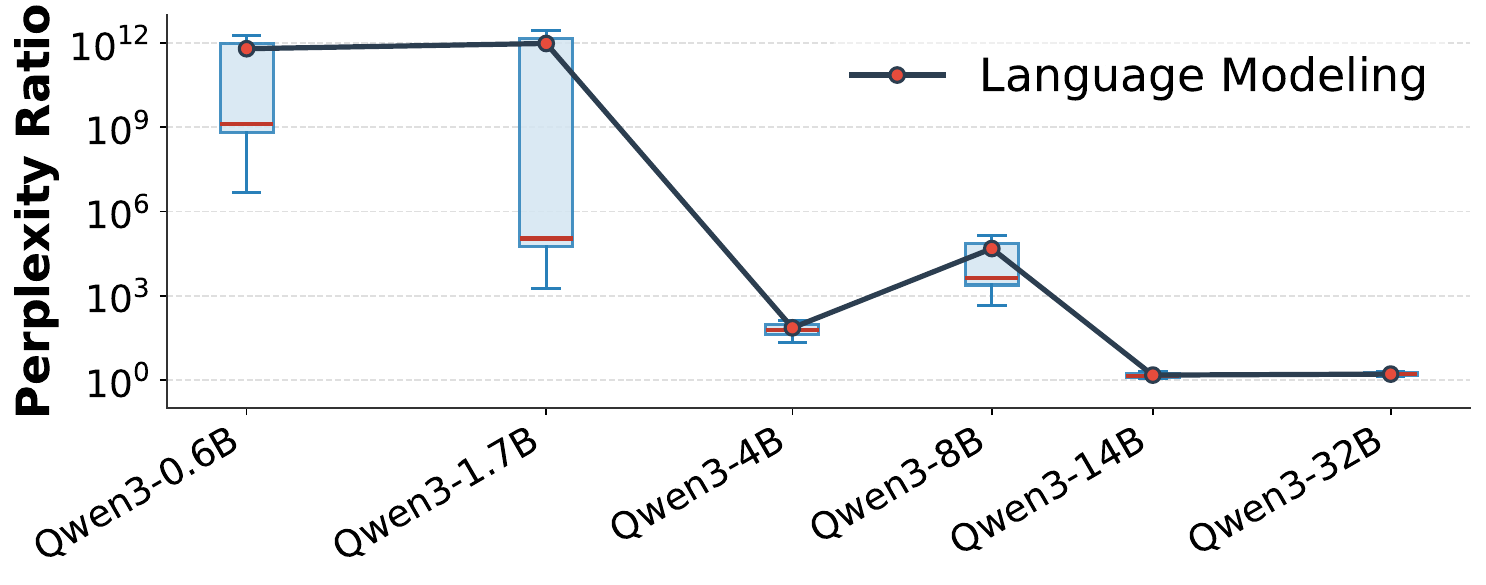}
        \label{fig:Qwen_const_deepen_ppl}
    }
    \subfigure[Concatenation.]{
        \includegraphics[width=0.45\textwidth]{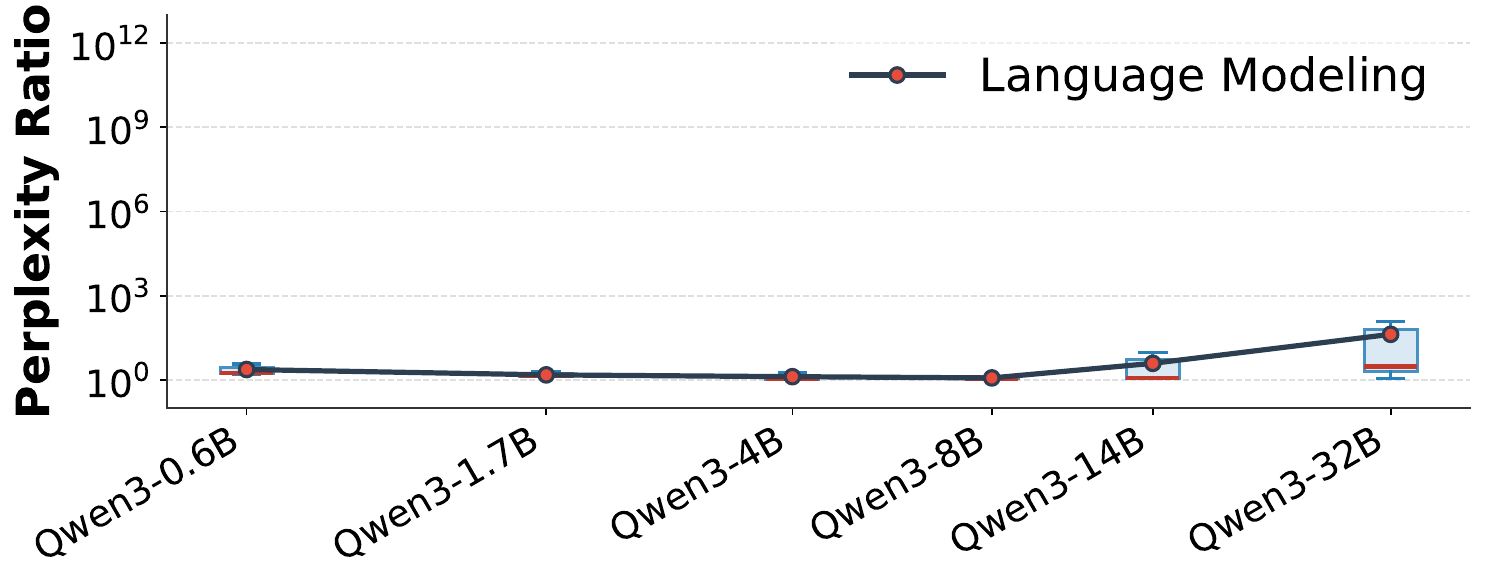}
        \label{fig:Qwen_copy_ppl}
    }
    \caption{Perplexity of each up-scaled model relative to its corresponding base model.
    As the base-model depth increases, the ratio for stacking approaches the base-model level (\ref{fig:Qwen_const_deepen_ppl}), whereas the ratio for concatenation reaches $\gO(10^2)$ on the language-modeling benchmarks at 32B (\ref{fig:Qwen_copy_ppl}).}
    \label{fig:PPL_ratio_upscaling}
\end{figure}

The layer-duplication ablations in \citet{du2024stacking} slightly favor concatenation over in-place \emph{stacking} ($(l_1,l_1,l_2,l_2)$, see \Figref{fig:stacking}), but consider relatively shallow models up-scaled from 8 to 24 layers.
The 560B-parameter model is likewise up-scaled from 14 to 28 layers \citep{meituanlongcatteam2025longcatflashtechnicalreport}.
It is however unclear whether this superiority extends to deeper models.
We encounter an empirical puzzle when investigating this question.
Using the Qwen3 family \citep{yang2025qwen3}, we compare how well in-place stacking and concatenation preserve performance after up-scaling.
For the deepest case, stacking yields perplexity ratios of about $\gO(1)$, whereas concatenation leads to much larger increases in perplexity (\Figref{fig:PPL_ratio_upscaling}).
This trend is particularly relevant in the deep-model regime, where training from scratch is most expensive and stable depth up-scaling is most valuable.

This trend drives us to study the infinite-depth limits.
Pre-norm Transformer blocks take a residual form \citep{he2016deep,vaswani2017attention}, and a trained model of depth $L$ can be approximately viewed as an $L$-step forward-Euler discretization.
From this perspective, layer parameters are discretized control variables along depth rather than an unordered collection of tensors.
Depth up-scaling therefore asks how to continue these controls to a finer grid while maintaining stability and consistency.

Within this framework, we consider two consistency questions.
The \emph{zeroth-order} (forward) consistency question asks whether the up-scaled model preserves the base model's next-token prediction.
The \emph{first-order} (backward) consistency question asks whether loss differentials computed by backpropagation remain consistent along corresponding parameter directions, and under what conditions descent directions remain valid after up-scaling.
The latter concerns the reuse of optimization information during continual training.

\paragraph{Contributions.}
Our contributions are threefold.
\begin{enumerate}
    \item We formulate depth up-scaling of pre-norm Transformers as parameter continuation followed by grid refinement in a controlled ordinary differential equation (ODE) framework.
    From this perspective, we analyze the zeroth-order consistency of next-token predictions and the first-order consistency of descent directions.
    \item We establish a terminal-state criterion for zeroth-order consistency and show that simple-continuation (\ref{eq:simp}) satisfies it.
    We further show that scaled stacking approximates the Euler refinement under simple-continuation, and thus preserves the next-token predictions.
    \item We relate the adjoint of simple-continuation to backpropagation and establish first-order consistency of loss differentials under scaled stacking.
    This yields a criterion for preserving descent directions after depth up-scaling.
\end{enumerate}

\section{Background}\label{sec:setup}

\subsection*{Residual Transformer Dynamics}

Let $T$ be the maximal context length, $d$ be the hidden dimension, and $x_k\in\R^{T\times d}$ be the hidden-state of the $k$-th block.
The standard pre-norm Transformer block contains a multi-head attention (MHA) sublayer and a feed-forward network (FFN) sublayer.
We allow arbitrary attention implementations and smooth gated activations, provided that both mappings are smooth, and hence locally Lipschitz, in the hidden state and parameters. 
The serial MHA-FFN update is
\begin{equation*}
    \begin{split}
        x_{k+\frac{1}{2}} &= x_k+\mA(x_k, \theta^A_k),\\
        x_{k+1} &= x_{k+\frac{1}{2}}+\mF(x_{k+\frac{1}{2}}, \theta^F_k).
    \end{split}
\end{equation*}
For simplicity, let $\theta_k:=(\theta^A_k,\theta^F_k)\in\Theta$ denote all parameters in the $k$-th block and define
\begin{equation*}
    \mT(x_k,\theta_k):=\mA(x_k, \theta_k)+\mF(x_k+\mA(x_k, \theta_k), \theta_k),
\end{equation*}
so that the update is $x_{k+1}=x_k+\mT(x_k,\theta_k)$.
Let $\gV$ be a finite vocabulary and $z_0\in\prod_{i=1}^{T}\gV$ an input sequence. Training a depth-$L$ model is then equivalent to the constrained optimization problem:
\begin{equation}\label{eq:resnet}
    \begin{split}
        \min_{\theta^L,V_{\mathrm{em}},V_{\mathrm{de}},x^L}\ &\E\left[\ell(x^L_L)\right]\\
        {\rm{s.t.~}}\ &x^L_{k+1}=x^L_k+\mT(x^L_k,\theta^L_k), \quad \forall k=0,1,\ldots,L-1,\\
        &x^L_0=z_0(\xi)V_{\mathrm{em}}, \quad z_0(\xi)\sim\Ptrain,\quad \xi\in\Xi.
    \end{split}
\end{equation}
Here the tensors are $\theta^L:=(\theta^L_0,\ldots,\theta^L_{L-1})$ and $x^L:=(x^L_1,\ldots,x^L_L)$, and the matrices are $V_{\mathrm{em}}\in\R^{|\gV|\times d}$ and $V_{\mathrm{de}}\in\R^{d\times |\gV|}$, respectively.
The loss is $\ell(x):=H\bigl(q(\cdot|z_0),\softmax(\mathrm{Norm}(x)V_{\mathrm{de}})\bigr)$, where $q(\cdot|z_0)$ is the target next-token distribution and $H(\cdot,\cdot)$ is the cross-entropy.
Here and below, the output readout is evaluated at the final non-padding position of the input sequence.
It is worth noting that $\mA$ and $\mF$ are smooth and locally Lipschitz in the hidden-state and parameter, and the training and test sets are finite given a finite vocabulary and a fixed maximal context length.

Let $(\theta^{L,\ast},V^{L,\ast}_{\mathrm{em}},V^{L,\ast}_{\mathrm{de}},x^{L,\ast})$ be a solution of \eqref{eq:resnet}, where $\theta^{L,\ast}=(\theta^{L,\ast}_k)_{k=0}^{L-1}$ and $x^{L,\ast}=(x^{L,\ast}_k)_{k=1}^{L}$.
We assume a boundedness condition on the trained parameters.
\begin{assumption}\label{assm:bound}
    There exist $M_\theta,M_V>0$ such that for all $L>1$, $\max\{\|V^{L,\ast}_{\mathrm{em}}\|,\|V^{L,\ast}_{\mathrm{de}}\|\}\le M_V$ and $\|\theta^{L,\ast}_k\|\le M_\theta$ for all $k=0,\ldots,L-1$.
\end{assumption}

\subsection*{Infinite-Depth View of Trained Transformers}\label{sec:continuous}

We next introduce the conditions under which an infinite-depth formulation is appropriate for trained Transformers.
Such a formulation requires (i) that the hidden-state path neither diverges nor becomes increasingly oscillatory with depth and (ii) that each hidden layer contributes.
When depth is interpreted as time on the fixed interval $[0,1]$, a stable finite-time trajectory requires each residual increment to be of order $1/L$.
This scaling follows directly from any uniformly Lipschitz infinite-depth interpolation of the trained hidden-states.
\begin{proposition}[Depth-stable path]\label{prop:stable_path}
Let $\bar x^L:[0,1]\to\R^{T\times d}$ be the piecewise-linear interpolation satisfying $\bar x^L(k/L)=x_k^{L,\ast}$.
If $\bar x^L$ is Lipschitz with a constant independent of $L$, then
\begin{equation*}
    \|x_{k+1}^{L,\ast}-x_k^{L,\ast}\|=\gO(L^{-1}),\qquad k=0,\ldots,L-1.
\end{equation*}
\end{proposition}

Proposition \ref{prop:stable_path} formalizes the residual scale implied by a uniformly stable depth trajectory \citep{haber2018stable}.
Prior work provides empirical evidence for this residual-scaling behavior.
For general residual networks of the form $x^{L,\ast}_{k+1}=x^{L,\ast}_k+\alpha^{L,\ast} \mR(x^{L,\ast}_k,\theta^{L,\ast}_k)$, \citet{cohen2021scaling} observe the scalings $|\alpha^{L,\ast}|\sim\gO(L^{-a})$ and $\|\mR(x^{L,\ast}_k,\theta^{L,\ast}_k)\|\sim\gO(L^{-b})$ with $a+b\approx1$.
For Transformers with the same rescaling coefficients $\alpha^L_k$, \citet{wang2024deepnet} propose using prescribed rescaling coefficients $\alpha^{L,\ast}_k=(2L)^{-1/4}$ to accelerate convergence, while \citet{bachlechner2021rezero} propose learning the coefficients and observe that they decay approximately as $1/L$ as the depth grows.

Rigorous analysis of the connection between discrete residuals and infinite-depth limits remains an open mathematical problem \citep{marion2024implicit,barboni2025understanding}.
We therefore require neither convergence nor the existence of limiting trained parameters.
Instead, we impose a local stability condition on the residual mappings, without assuming convergence of the trained parameters.
\begin{assumption}[Depth-stable residual dynamics]\label{assm:rescale}
    Let
    \begin{equation*}
        \tilde{\mA}(x, \theta^{L,\ast}_k)=L\cdot \mA(x, \theta^{L,\ast}_k),\qquad
        \tilde{\mF}(x, \theta^{L,\ast}_k)=L\cdot \mF(x, \theta^{L,\ast}_k)
    \end{equation*}
    be the rescaled mappings of $\mA$ and $\mF$.
    Assume $\|\tilde{\mA}(x,\theta^{L,\ast}_k)\|\le M_A$ and $\|\tilde{\mF}(x,\theta^{L,\ast}_k)\|\le M_F$ for all $x$, uniformly in $L$ and $k$.
    Moreover, $\tilde{\mA}(\cdot,\theta^{L,\ast}_k)$ and $\tilde{\mF}(\cdot,\theta^{L,\ast}_k)$ are locally Lipschitz continuous in $x$, uniformly in $L$ and $k$.
\end{assumption}

Assumption \ref{assm:rescale} states the regularity needed for the composite residual in \eqref{eq:resnet} \blue{(see Appendix \ref{subsec:parallel} for discussions)}.
Proposition \ref{prop:stable_path} establishes $\gO(1/L)$ scaling along a stable hidden-state path, whereas the assumption imposes boundedness and local Lipschitz regularity off that path, but is sufficient to relate the discrete Transformer to a Carath\'eodory ODE.
Set $h:=1/L$ and define
\begin{equation*}
    f_L(x,\theta):=\tilde{\mA}(x,\theta)+\tilde{\mF}\bigl(x+h\tilde{\mA}(x,\theta),\theta\bigr).
\end{equation*}
Under this assumption, the trained Transformer update can be regarded as a forward-Euler step with step size $h=1/L$.
The associated optimal control formulation is
\begin{equation}\label{eq:control}
    \begin{split}
        \min_{\vtheta,V_{\mathrm{em}},V_{\mathrm{de}},\rvx}\ &\E\left[\ell(\rvx(1))\right]\\
        {\rm{s.t.}}\ &\dt\rvx=f_L(\rvx,\vtheta),\\
        &\rvx(0)=z_0(\xi)V_{\mathrm{em}},\quad z_0(\xi)\sim\Ptrain,\quad \xi\in\Xi.
    \end{split}
\end{equation}
Here $\rvx(t)$ is an absolutely continuous state trajectory, and $\vtheta(t)$ is a time-dependent control.
This formulation follows the optimal-control perspective of \citet{E2017APO}, with related formulations developed by \citet{li2018optimal,lu2018beyond,ruthotto2020deep,vialard2020shooting}.
Generalization analyses in this setting include those of \citet{ma2020machine,weinan2022barron}.
Neural ODEs likewise describe hidden-state evolution through a learned vector \citep{chen2018neural}.

\section{Consistent Depth Up-Scaling for Transformers}

A trained Transformer provides the discrete parameters $\{\theta^{L,\ast}_k\}_{k=0}^{L-1}$.
Depth up-scaling therefore requires a continuation rule for these discrete parameters along the grid points.
Prior work studies piecewise-linear interpolation in depth \citep{cohen2021scaling,sander2022residual}:
\begin{equation*}
    \vtheta^{L,\ast}_{\mathrm{lin}}(t):=
    \begin{cases}
        \theta^{L,\ast}_k+\frac{t-kh}{h}(\theta^{L,\ast}_{k+1}-\theta^{L,\ast}_k), & t\in\left[kh,(k+1)h\right),\quad k=0,\ldots,L-2,\\
        \theta^{L,\ast}_{L-1}, & t\in[(L-1)h,Lh].
    \end{cases}
\end{equation*}
For piecewise-linear interpolation, the infinite-depth analyses impose the convergence of the interpolated parameters.
As $L$ tends to infinity, \citet{cohen2021scaling} prove the convergence of hidden-states $\rvx^{L,\ast}_{\mathrm{lin}}(t)$ when the limits of the parameters $\vtheta^{L,\ast}_{\mathrm{lin}}(t)$ exist.
However, \citet{sander2022residual} show that $\vtheta^{L,\ast}_{\mathrm{lin}}(t)$ does not converge in general.
Crucially, the control $\vtheta(t)$ in \eqref{eq:control} need not be smooth or even continuous in time $t$, but merely be bounded and Lebesgue measurable \citep{li2018maximum}:
\begin{property}\label{prop:control}
    The admissible control of problem (\ref{eq:control}) satisfies $\vtheta\in\mathbf{\Theta}:=\normmax\bigl([0,1], \Theta\bigr)$.
\end{property}
Notably, Property \ref{prop:control} also implies the admissible depth up-scaling.
We therefore work with a broader notion of continuations that allows bounded measurable controls.
\begin{definition}[Weak continuation]\label{def:weak_continuation}
    Let $\rvx^{L}(t)=\rvx(0)+\int_{0}^{t} f_L(\rvx^{L}(s),\vtheta^{L}(s))\,\mathrm{d}s$ be absolutely continuous on $[0,1]$, and let $\vtheta^{L}\in\mathbf{\Theta}$ be a bounded continuation of the discrete parameters $\{\theta^{L}_k\}_{k=0}^{L-1}$.
    We call $(\rvx^{L},\vtheta^{L})$ a weak continuation of the solution of \eqref{eq:resnet}.
\end{definition}

\subsection{Forward Consistency}\label{sec:generalization}

We first relate terminal-state consistency to the preservation of the discrete model's output.
A Transformer's next-token prediction is determined by its terminal hidden-states.
On a \emph{finite} evaluation domain, the terminal-state therefore controls the convergence of the KL divergence in expectation.
\begin{theorem}[Terminal-state criterion]\label{thm:scaling}
    Suppose Assumption \ref{assm:bound} holds.
    If a weak continuation $(\rvx^{L,\ast},\vtheta^{L,\ast})$ satisfies $\lim_{L\to\infty}\|\rvx^{L,\ast}(1)-x_L^{L,\ast}\|=0$ for every $z_0(\xi)\sim\pdata$, then
    \begin{equation*}
        \lim_{L\to\infty}\E_{z_0\sim\pdata}\left[\KL\bigl(p^{L,\ast}(\cdot|z_0)\,\|\,p^{L,\ast}_{\mathrm{cont}}(\cdot|z_0)\bigr)\right]=0,
    \end{equation*}
    where $p^{L,\ast}=\softmax(\mathrm{Norm}(x_L^{L,\ast})V^{L,\ast}_{\mathrm{de}})$ and $p^{L,\ast}_{\mathrm{cont}}=\softmax(\mathrm{Norm}(\rvx^{L,\ast}(1))V^{L,\ast}_{\mathrm{de}})$.
\end{theorem}

The key task is then to identify continuations that are numerically consistent in the terminal-states.

\citet{sander2022residual} prove that $\vtheta^{L,\ast}_{\mathrm{lin}}(t)$ converges to a Lipschitz function when the residual mapping is linear and the trained parameters vary smoothly across layers.
However, these conditions do not hold for Transformers, whose dynamics are nonlinear and whose discretely trained parameters need not vary smoothly, or even continuously, between layers.
More fundamentally, the admissible controls need merely be Lebesgue measurable.
Smoothness is an additional constraint on the control class and can restrict the approximation and generalization properties studied in \citet{weinan2022barron}.

More importantly, $\rvx^{L,\ast}_{\mathrm{lin}}(t)$ does not generally satisfy the terminal-state criterion under nonlinear dynamics.
The one-dimensional nonlinear control problem in Example \ref{ex:lin_fail} isolates this failure.
For comparison, define the simple-(weak)continuation associated with $\{\theta^{L,\ast}_k\}_{k=0}^{L-1}$ as
\begin{equation}\label{eq:simp}
    \vtheta_{\mathrm{simp}}^{L,\ast}(t)=\theta^{L,\ast}_k,\qquad t\in[kh,(k+1)h),\quad k=0,\ldots,L-1.
\end{equation}
The following result shows the terminal-state consistency of simple-continuation.

\begin{theorem}[Zeroth-order consistency]\label{thm:simp}
    Suppose that the trained parameters $\{\theta^{L,\ast}_k\}_{k=0}^{L-1}$ satisfy Assumptions \ref{assm:bound} and \ref{assm:rescale}.
    Then 
    \begin{equation*}
        \|\rvx^{L,\ast}_{\mathrm{simp}}(1)-x_L^{L,\ast}\|=\gO(L^{-1}).
    \end{equation*}
\end{theorem}

\blue{%
\begin{corollary}\label{cor:weak_consistency}
    Suppose Assumptions \ref{assm:bound} and \ref{assm:rescale} hold.
    Set $K:=\overline{B}_{R+1}(0)$, with $R$ as in Lemma~\ref{lem:lipschitz}.
    If
    \begin{equation*}
        \lim_{L\to\infty}\int_0^1\sup_{x\in K}\left\|f_L\bigl(x,\vtheta^{L,\ast}(t)\bigr)-f_L\bigl(x,\vtheta_{\mathrm{simp}}^{L,\ast}(t)\bigr)\right\|\,\mathrm{d}t=0,
    \end{equation*}
    then $\|\rvx^{L,\ast}(1)-x_L^{L,\ast}\|\longrightarrow0$.
\end{corollary}%
}

\subsection{Depth Up-Scaling via Grid Refinement}\label{sec:stacking}

Theorem \ref{thm:simp} suggests refining the grid under the piecewise-constant simple-continuation $\vtheta_{\mathrm{simp}}^{L,\ast}$, rather than constructing a continuous control by interpolation or reordering layers through concatenation.
Consider a trained depth-$L$ model.
For $M\ge1$, set $\delta:=h/M=1/(ML)$ and define the index mapping $\pi_M(j):=\left\lfloor\frac{j}{M}\right\rfloor$, $j=0,\ldots,ML-1$.
Partitioning each interval $[kh,(k+1)h]$ into $M$ subintervals produces an $(ML)$-step refined grid.
Let $\{y_j^{L,M}\}_{j=0}^{ML}$ denote its hidden-states, with $y_0^{L,M}=x_0^{L,\ast}$.
Applying forward Euler to the simple-continuation gives
\begin{equation}\label{eq:fe}
    y_{j+1}^{L,M}=y_j^{L,M}+\delta f_L\bigl(y_j^{L,M},\theta_{\pi_M(j)}^{L,\ast}\bigr),
    \qquad j=0,\ldots,ML-1.
\end{equation}
Equation \ref{eq:fe} is the ideal Euler refinement associated with simple continuation.
Since $\vtheta_{\mathrm{simp}}^{L,\ast}$ is piecewise-constant, \eqref{eq:fe} indicates depth upscaling through in-place layer duplication.
Following \citet{du2024stacking}, we refer to $M$ as the growth-factor.

To compare this ideal refinement \eqref{eq:fe} with the serial MHA-FFN implementation, expand $f_L$ into its two residual branches.
Since the MHA's output is passed to the FFN in a serial Transformer block, the exact refined Euler update is
\begin{equation*}
    y_{j+1}^{L,M}=y_j^{L,M}+\delta\tilde{\mA}\bigl(y_j^{L,M},\theta_{\pi_M(j)}^{L,\ast}\bigr)+\delta\tilde{\mF}\left(y_j^{L,M}+h\tilde{\mA}\bigl(y_j^{L,M},\theta_{\pi_M(j)}^{L,\ast}\bigr),\theta_{\pi_M(j)}^{L,\ast}\right).
\end{equation*}
This distinction in the FFN evaluation leads to two practical stacking variants.

\paragraph{Direct stacking.}
Direct stacking is employed as a baseline in \citet{du2024stacking}.
Each Transformer block is duplicated without rescaling its residual outputs by $M$, as illustrated in \Figref{fig:stacking}.
\begin{equation*}
    \widehat{x}_{j+1}^{L,M}:=\widehat{x}_j^{L,M}+h\tilde{\mA}\bigl(\widehat{x}_j^{L,M},\theta_{\pi_M(j)}^{L,\ast}\bigr)+h\tilde{\mF}\left(\widehat{x}_j^{L,M}+h\tilde{\mA}\bigl(\widehat{x}_j^{L,M},\theta_{\pi_M(j)}^{L,\ast}\bigr),\theta_{\pi_M(j)}^{L,\ast}\right).
\end{equation*}

\paragraph{Scaled stacking.}
Scaled stacking instead divides both residual outputs by $M$, so that each duplicated block uses the refined step size $\delta$.
Let $\{x_j^{L,M}\}_{j=0}^{ML}$ be the hidden-states, with $x_0^{L,M}=x_0^{L,\ast}$.
\begin{equation*}
    x_{j+1}^{L,M}:=x_j^{L,M}+\delta\tilde{\mA}\bigl(x_j^{L,M},\theta_{\pi_M(j)}^{L,\ast}\bigr)+\delta\tilde{\mF}\left(x_j^{L,M}+\delta\tilde{\mA}\bigl(x_j^{L,M},\theta_{\pi_M(j)}^{L,\ast}\bigr),\theta_{\pi_M(j)}^{L,\ast}\right).
\end{equation*}

Both variants approximate the ideal Euler refinement.
However, the resulting perturbation can be controlled for scaled stacking, and its accumulation over the $ML$ refined steps remains of order $1/L$ uniformly in $M$.

\begin{theorem}\label{thm:scaled_stacking}
    For $L\ge2$ and $M\ge1$, let $\{x_j^{L,M}\}_{j=0}^{ML}$ be the states obtained by applying scaled stacking to a depth-$L$ model with growth-factor $M$.
    Under Assumptions \ref{assm:bound} and \ref{assm:rescale}, the following bounds hold uniformly over all growth-factors:
    \begin{equation*}
        \sup_{M\in\sN_{+}}\|x_{ML}^{L,M}-\rvx^{L,\ast}_{\mathrm{simp}}(1)\|=\gO(L^{-1}),
        \qquad
        \sup_{M\in\sN_{+}}\|x_{ML}^{L,M}-x^{L,\ast}_L\|=\gO(L^{-1}).
    \end{equation*}
\end{theorem}

\subsection{Backward Consistency}\label{sec:backward}

Forward (zeroth-order) consistency does not determine whether continual training follows the optimization dynamics.
We thus characterize the backward (first-order) consistency of depth up-scaling.

The simple-continuation admits a consistent continuous adjoint-state, which is approximated by Lagrange multipliers produced during backpropagation on both the coarse and refined grids.
This adjoint consistency controls the loss differentials and directional derivatives.
The state--adjoint system follows from Pontryagin's Minimum Principle (PMP) for almost every $t\in[0,1]$:
\begin{align}
    &\rva_{\mathrm{simp}}^{L,\ast}(1)=\partial_\rvx \ell\bigl(\rvx_{\mathrm{simp}}^{L,\ast}(1)\bigr),\quad\forall\xi\in\Xi,\tag{\text{Terminal}}\label{eq:terminal}\\
    &\dt\rva_{\mathrm{simp}}^{L,\ast}(t)=-\partial_\rvx f_L\bigl(\rvx_{\mathrm{simp}}^{L,\ast}(t),\vtheta_{\mathrm{simp}}^{L,\ast}(t)\bigr)^T\rva_{\mathrm{simp}}^{L,\ast}(t),\quad\forall\xi\in\Xi,\tag{\text{Adjoint}}\label{eq:adjoint}\\
    &\dt\rvx_{\mathrm{simp}}^{L,\ast}(t)=f_L\bigl(\rvx_{\mathrm{simp}}^{L,\ast}(t),\vtheta_{\mathrm{simp}}^{L,\ast}(t)\bigr),\quad\forall\xi\in\Xi.\tag{\text{Dynamic}}\label{eq:dynamic}
\end{align}

\begin{definition}[Consistent adjoint-state]\label{def:consistent_adjoint_states}
    We call $\rva_{\mathrm{simp}}^{L,\ast}$ a consistent adjoint-state associated with $(\rvx_{\mathrm{simp}}^{L,\ast},\vtheta_{\mathrm{simp}}^{L,\ast})$ if it satisfies \eqref{eq:terminal} and \eqref{eq:adjoint}.
\end{definition}

\begin{proposition}[Adjoint well-definedness]\label{prop:definedness}
    Under Assumptions \ref{assm:bound} and \ref{assm:rescale}, the simple-continuation $(\rvx_{\mathrm{simp}}^{L,\ast},\vtheta_{\mathrm{simp}}^{L,\ast})$ of the trained depth-$L$ model admits a unique consistent adjoint-state $\rva_{\mathrm{simp}}^{L,\ast}$.
\end{proposition}

\begin{assumption}\label{assm:first_order}
    Suppose that $\partial_x\mR(x,\theta_k^{L,\ast})$ and $\partial_\theta\mR(x,\theta_k^{L,\ast})$, for $\mR\in\{\tilde{\mA},\tilde{\mF}\}$, are bounded and Lipschitz continuous in $x$ independently of $L$ and $k$, with $x\in K_A$ and $K_A$ defined in Lemma \ref{lem:lipschitz}.
\end{assumption}

\begin{proposition}\label{prop:simplectic_discretization}
    Under Assumptions \ref{assm:bound}--\ref{assm:first_order}, the Lagrange multipliers $\{\lambda_k^{L,\ast}\}_{k=0}^L$ implicitly generated by backpropagation at the trained depth-$L$ model, together with the hidden-states $\{x_k^{L,\ast}\}_{k=0}^L$, form a symplectic discretization of \eqref{eq:adjoint} and \eqref{eq:dynamic}.
    Moreover,
    \begin{equation*}
        \max_{0\le k\le L}\|\lambda_k^{L,\ast}-\rva_{\mathrm{simp}}^{L,\ast}(kh)\|=\gO(L^{-1}), \quad\forall\xi\in\Xi.
    \end{equation*}
\end{proposition}

Proposition \ref{prop:simplectic_discretization} indicates that the Lagrange multipliers $\{\lambda_k^{L,\ast}\}_{k=0}^L$  are consistent with the adjoint-state $\rva_{\mathrm{simp}}^{L,\ast}$.
Indeed, the partial derivative of the loss is $\frac{\partial}{\partial\theta_k^{L,\ast}}\E[\ell(x_L^{L,\ast})]=\E[(\lambda_{k+1}^{L,\ast})^T\frac{\partial x_{k+1}^{L,\ast}}{\partial\theta_k^{L,\ast}}]$.
Therefore, the consistent multipliers, together with the parameters duplicated through scaled-stacking, yield consistent loss differentials and directional derivatives after depth up-scaling.
\begin{theorem}[First-order consistency]\label{thm:descent_criterion}
    Suppose Assumptions \ref{assm:bound}--\ref{assm:first_order} hold.
    Consider the $ML$-layer scaled-stacking up-scaling of a trained depth-$L$ model.
    Initialize $\theta_j^{L,M}=\theta_{\pi_M(j)}^{L,\ast}$ and denote the corresponding Lagrange multipliers by $\{\lambda^{L,M}_j\}_{j=0}^{ML}$.
    Then
    \begin{align*}
        \sup_{M\in\sN_{+}}\max_{0\le j\le ML}&
        \|\lambda^{L,M}_j-\rva_{\mathrm{simp}}^{L,\ast}(j\delta)\|=\gO(L^{-1}),\qquad\forall\xi\in\Xi,\\
        \sup_{M\in\sN_{+}}\max_{0\le j<ML}&
        \left\|
        \frac{1}{\delta}\frac{\partial}{\partial\theta_j^{L,M}}\E[\ell(x_{ML}^{L,M})]
        -\frac{1}{h}\frac{\partial}{\partial\theta_{\pi_M(j)}^L}\E[\ell(x^{L,\ast}_L)]
        \right\|=\gO(L^{-1}).
    \end{align*}
    For base-model directions $v_k^L$, define their refinement by $v_j^{L,M}:=v_{\pi_M(j)}^L$.
    Then
    \begin{equation*}
        \sup_{M\in\sN_{+}}\Bigg|\sum_{j=0}^{ML-1}\left\langle
        \frac{\partial}{\partial\theta_j^{L,M}}\E[\ell(x_{ML}^{L,M})],v_j^{L,M}\right\rangle
        -\sum_{k=0}^{L-1}\left\langle
        \frac{\partial}{\partial\theta_k^L}\E[\ell(x_L^{L,\ast})],v_k^L\right\rangle
        \Bigg|=\gO(L^{-1})\sum_{k=0}^{L-1}h\|v_k^L\|.
    \end{equation*}
\end{theorem}

The refined directional derivative thus remains negative along the inherited negative direction of the base model given large depth.
For AdamW, this motivates us to scale the copied first-order moments by $1/M$ and the second-order moments by $1/M^2$.
Then, the descent direction is guaranteed, eliminating the need for a warm-up at the next stage.

\section{Experiments}\label{sec:experiments}

We evaluate the observable consequences of the two consistency notions.
Immediate post-growth behavior probes zeroth-order preservation, while continual training examines both zeroth- and first-order consistency.
For reproducibility, the immediate post-growth behavior is tested on open-source models, while the continual training is conducted using the nanoGPT project.

\subsection*{Post-Growth Performance}

We evaluate each growth rule before any additional training, thereby isolating the quality of the up-scaled initialization.
Our primary testbed is the dense Qwen3 family ranging from 0.6B to 32B parameters \citep{yang2025qwen3}, evaluated in BF16 with \texttt{lm-evaluation-harness} \citep{eval-harness} on 14 downstream metrics.
Scores are normalized by the corresponding base-model scores: $100\%$ indicates preservation for accuracy and exact match, while $1$ indicates preservation for perplexity.
Given that Qwen3-0.6B and Qwen3-1.7B both have 28 blocks, and Qwen3-4B and Qwen3-8B both have 36 blocks, trends indexed by model-scale need not be monotone.
Architectures, tasks, and metric definitions are listed in Appendix~\ref{sec:experiment_settings}.

\begin{figure}[htbp]
    \centering
    \subfigure[Simple continuation.]{
        \includegraphics[width=0.48\textwidth]{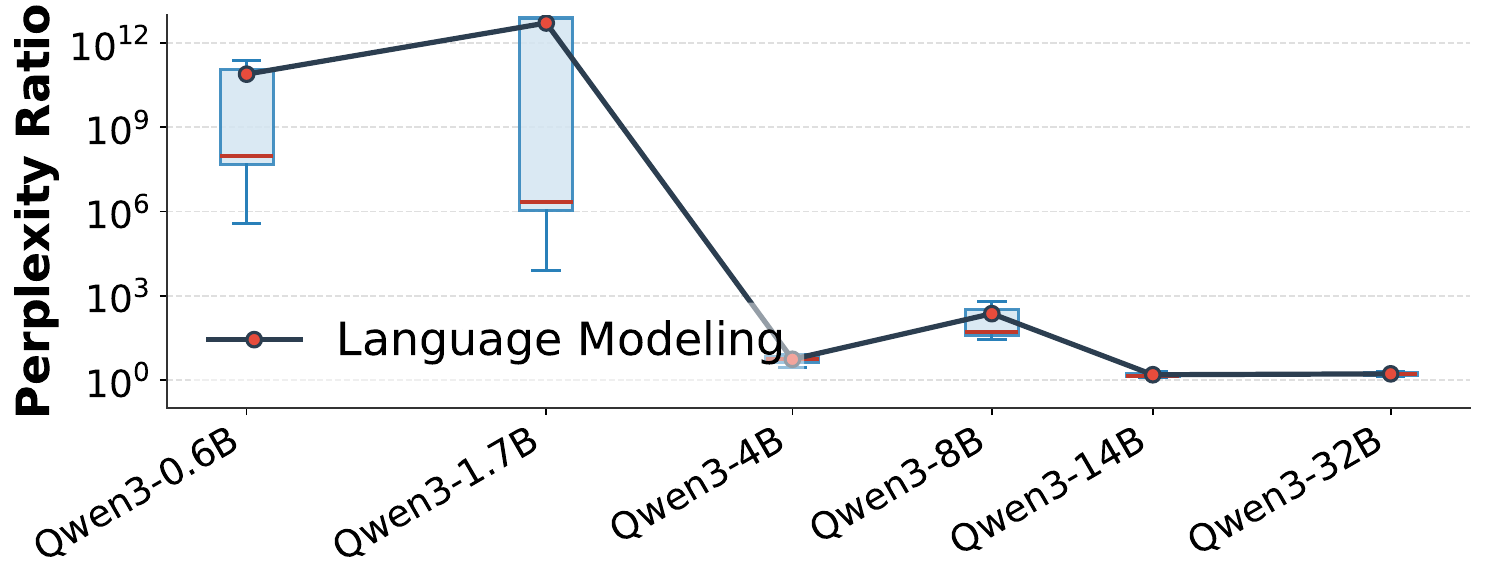}
        \label{fig:simple_euler_ppl}
    }
    \subfigure[Linear interpolation.]{
        \includegraphics[width=0.48\textwidth]{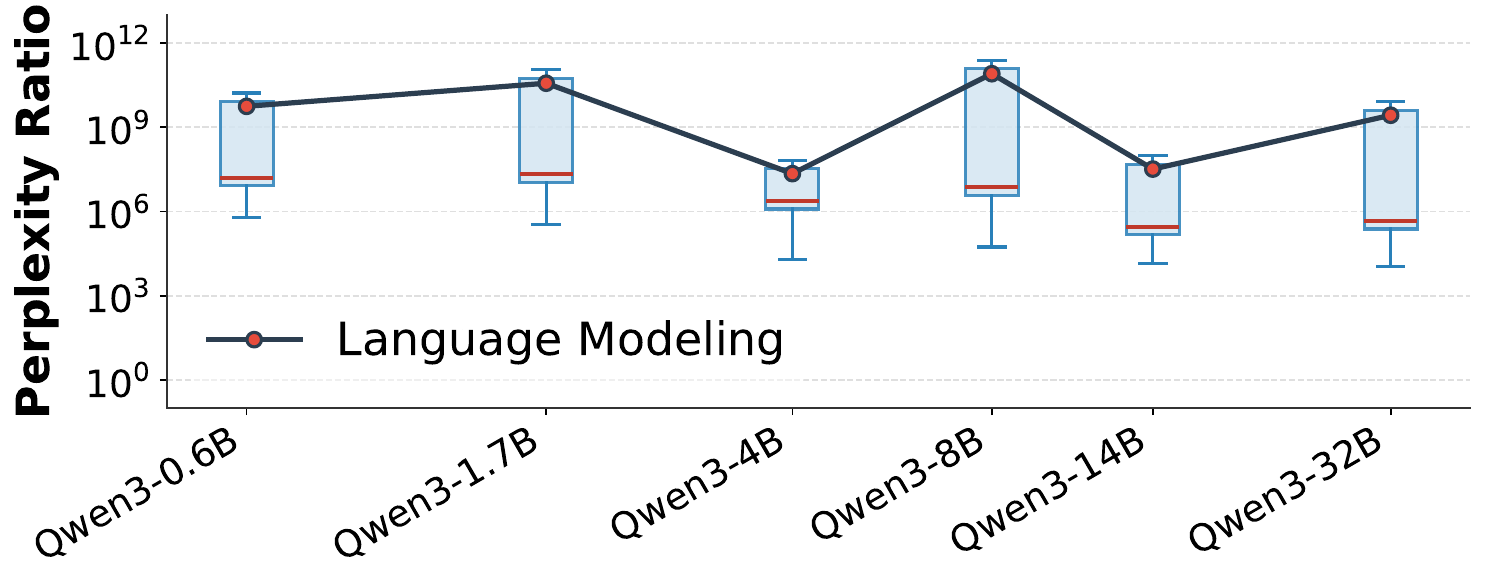}
        \label{fig:linear_euler_ppl}
    }
    \caption{Immediate perplexity ratios after doubling the depth of dense Qwen3 models ($M=2$). Simple-continuation approaches the base-model level at 14B and 32B, whereas linear interpolation remains severely degraded across the evaluated checkpoints.}
    \label{fig:euler_ppl}
\end{figure}

\paragraph{Simple-continuation versus linear interpolation.}
We first test the prediction that simple-continuation preserves immediate model quality in the deep regime, whereas linear parameter interpolation need not do so.
To implement the ideal Euler update on the refined grid for a serial Transformer while retaining the KV cache, we use the update rule:
\begin{equation*}
    \hat{y}_{j+1}^{L,M}=\hat{y}_{j}^{L,M}+\delta\tilde{\mA}\bigl(\hat{y}_j^{L,M},\theta_{\pi_M(j)}^{L,\ast}\bigr)
    +\delta\tilde{\mF}\left(\hat{y}_j^{L,M}+M\delta\tilde{\mA}\bigl(\hat{y}_j^{L,M},\theta_{\pi_M(j)}^{L,\ast}\bigr),\theta_{\pi_M(j)}^{L,\ast}\right).
\end{equation*}
Up to BF16 arithmetic, this construction implements the refined Euler update with step size $1/(ML)$.
We use a growth-factor of $M=2$ in this experiment.

\begin{wrapfigure}[21]{r}{0.48\textwidth}
    \centering
    \includegraphics[width=0.47\textwidth]{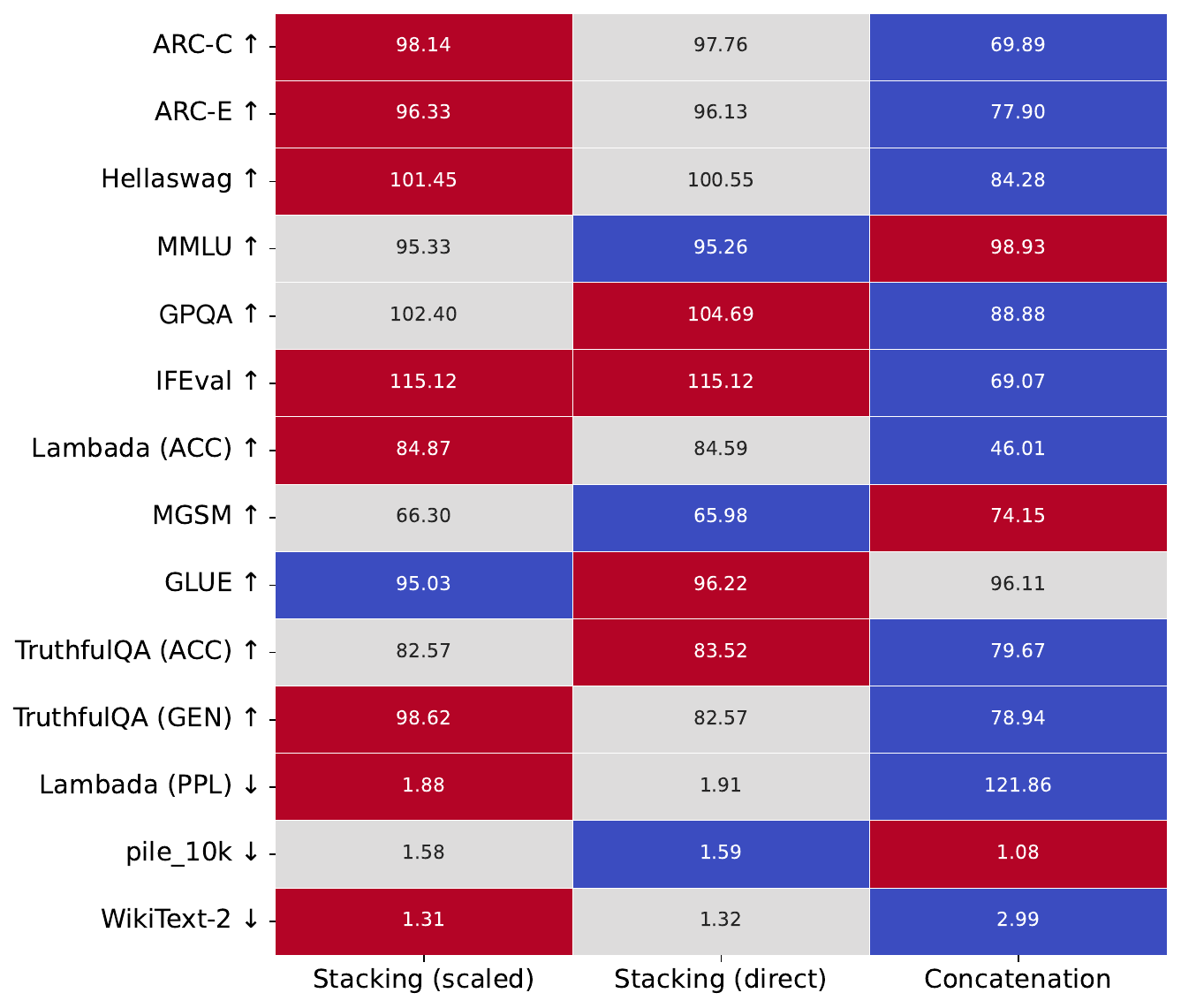}
    \caption{Post-growth performance of Qwen3-32B relative to the base model. Scaled stacking leads direct stacking in 10 of 14 metrics, and both stacking variants outperform concatenation on most metrics.}
    \label{fig:heatmap_32b}
\end{wrapfigure}
As shown in \Figref{fig:euler_ppl}, simple-continuation is inaccurate for the shallower checkpoints but approaches the base-model perplexity at 14B and 32B, whereas linear interpolation remains unstable throughout the evaluated range.
The remaining results in \Figref{fig:euler}, together with the practical implementations in \Figref{fig:lin}, show the same qualitative separation.
These results support the predicted deep-regime stabilization and show that interpolation between adjacent trained layers is not a reliable initialization.

\paragraph{Stacking versus concatenation.}
We next compare direct stacking, scaled stacking, and concatenation.
At 32B (\Figref{fig:heatmap_32b}), the two stacking variants retain the highest accuracy and remain stable.
Concatenation degrades generative metrics and increases Lambada perplexity by a factor of $121.86$.
Scaled stacking attains better values on 10 of 14 metrics than direct stacking.
Across the dense Qwen3 family, \Figref{fig:up} shows a scale-ladder trend: concatenation can be stable for shallow checkpoints but degrade for deeper ones, whereas stacking recovers sharply in the deep regime.
Additional comparisons across growth-factors and on an MoE model are reported in Appendix~\ref{sec:additional_experiments}.

\subsection*{Continual Training}

\begin{figure}[htbp]
    \centering
    \subfigure[Residual scaling.]{
        \includegraphics[width=0.475\textwidth]{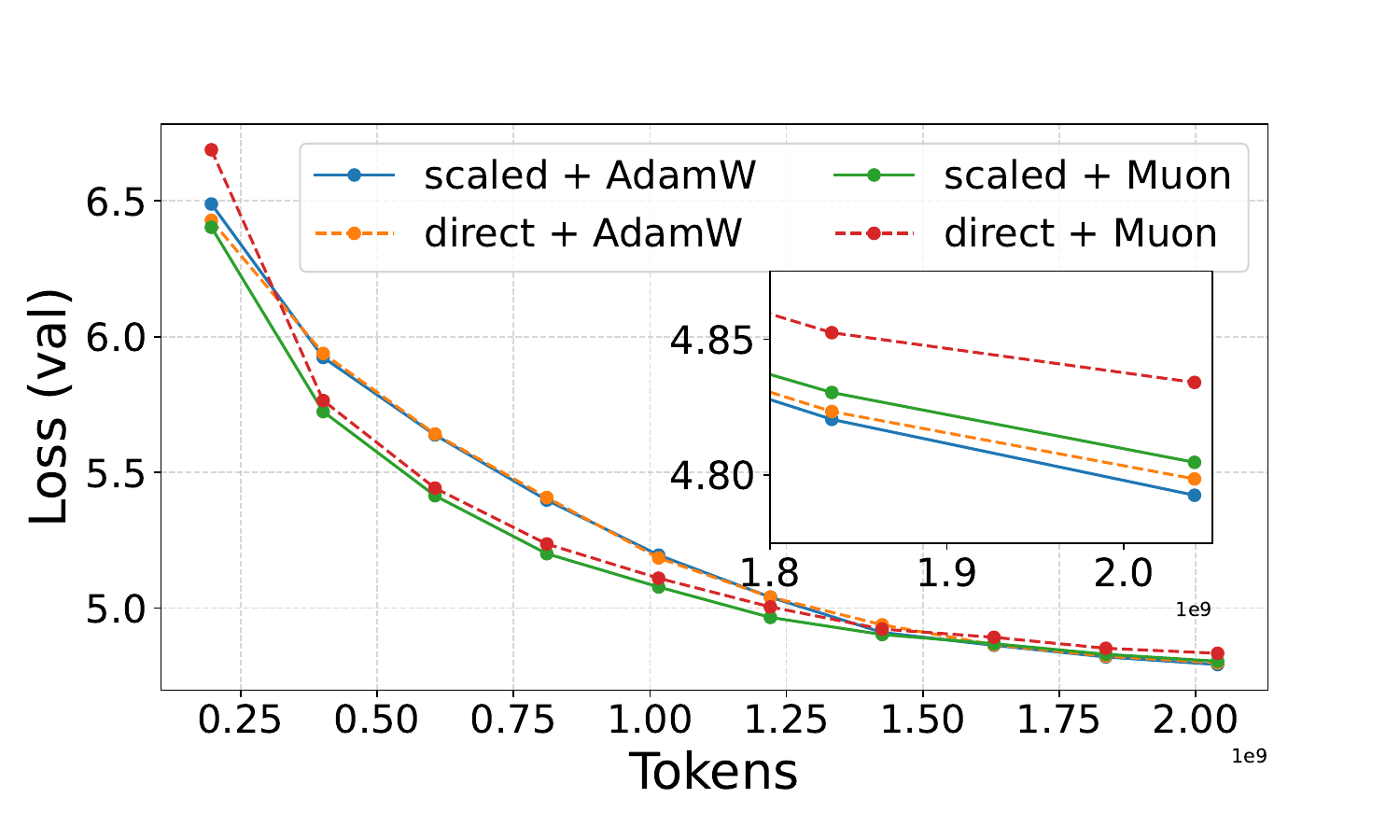}
        \label{fig:direct_scaled}
    }
    \subfigure[Optimizer-state inheritance.]{
        \includegraphics[width=0.475\textwidth]{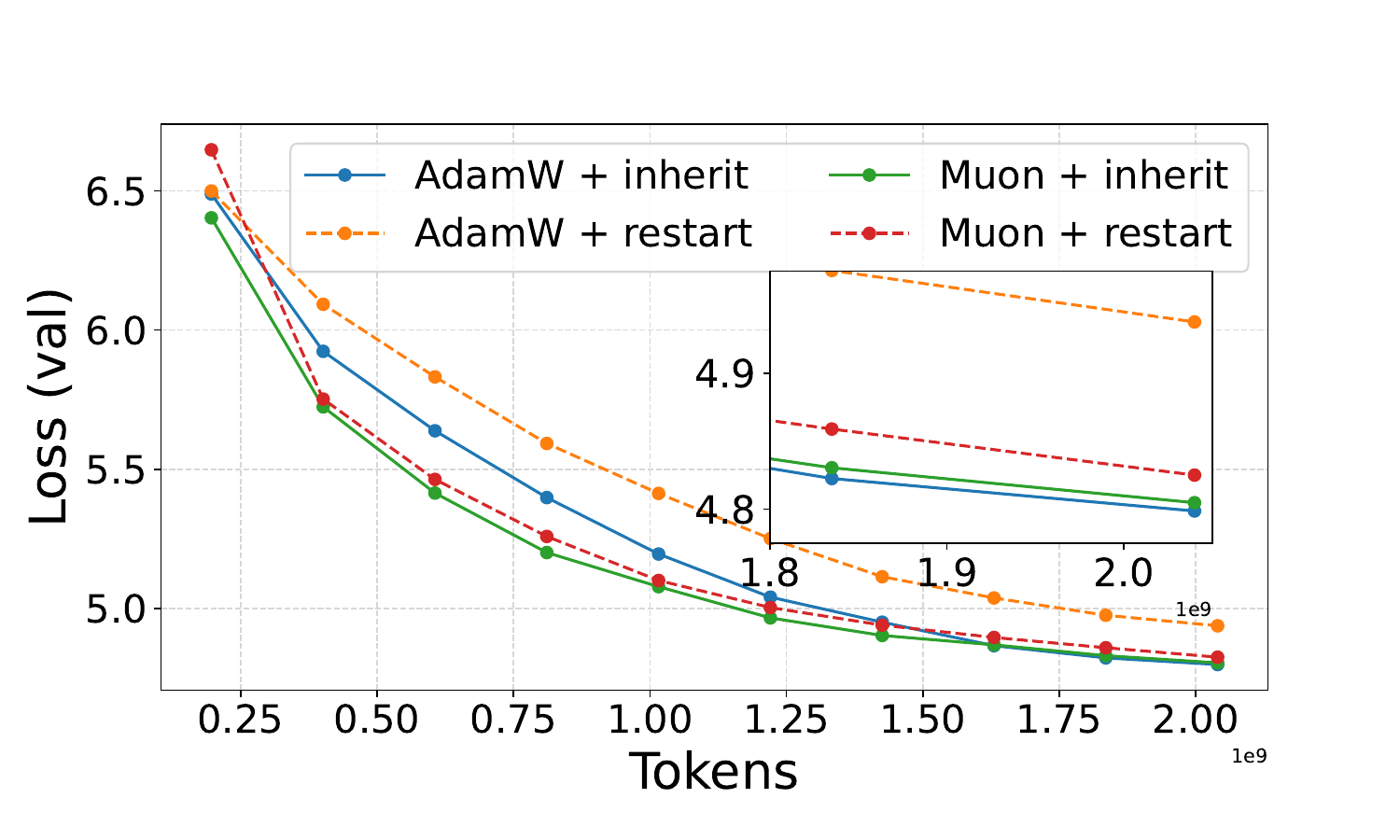}
        \label{fig:restart}
    }
    \caption{Validation loss after the 12.6M-to-25.2M depth up-scaling. Left: scaled stacking lowers loss compared to direct stacking under both Muon and AdamW. Right: inheriting the descent-direction lowers loss relative to restart for both optimizers, with a much larger gain under AdamW.}
    \label{fig:first_order_consistency}
\end{figure}

We study continual training with GPT-2 models\footnote{\url{https://github.com/karpathy/nanogpt}} \citep{radford2019language} on OpenWebText \citep{Gokaslan2019OpenWeb}.
Given that the speedup of concatenation-based progressive training over training from scratch is well-demonstrated \citep{du2024stacking}, we restrict our comparison to stacking against concatenation.
Starting with compact yet deep models, we demonstrate that the predicted consistency is independent of model scale.
Each comparison expands the same 12.6M, 64-layer checkpoint to 25.2M and 128 layers.
We then scale our experiments to a 0.9B, 512-layer model, maintaining the depth-to-width proportions in the small-scale setup.

\begin{figure}[htbp]
    \centering
    \includegraphics[width=0.95\textwidth]{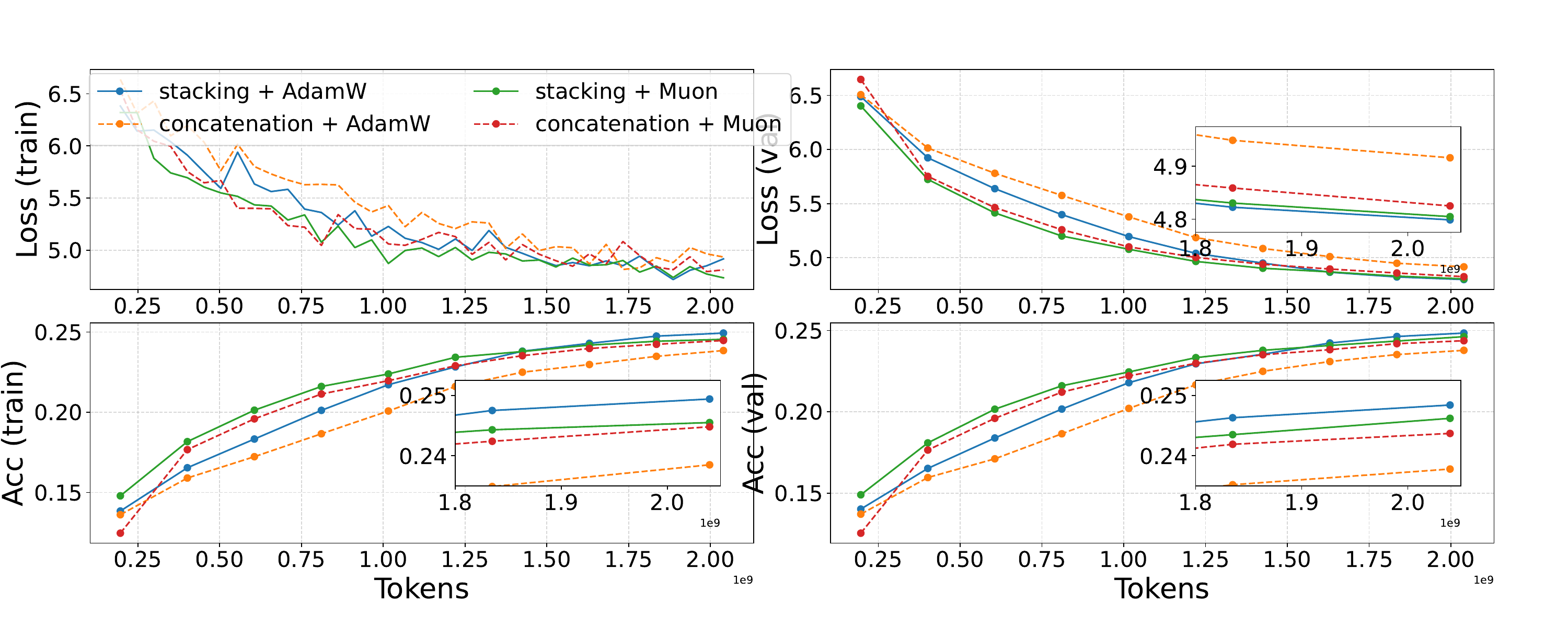}
    \caption{Continual training for the 12.6M, 64-layer to 25.2M, 128-layer expansion. Scaled stacking achieves lower loss and higher accuracy than concatenation under both AdamW and Muon.}
    \label{fig:25M}
\end{figure}

\Figref{fig:first_order_consistency} examines the two predictions derived from consistency.
Scaled stacking outperforms direct stacking, and optimizer-state inheritance benefits both AdamW \citep{loshchilov2017decoupled} and Muon \citep{jordan2024muon}.
The improvement is especially marked for AdamW, which overtakes Muon with optimizer-state inheritance.
Refer to Figures \ref{fig:38M_direct_scaled} and \ref{fig:38M_restart} for detailed comparisons.
In \Figref{fig:25M}, concatenation yields a larger initial loss spike and slower recovery following up-scaling.
Conversely, scaled stacking induces milder perturbation, and achieves lower loss and higher accuracy after continual training across both optimizers.

\begin{figure}[htbp]
    \centering
    \includegraphics[width=0.95\textwidth]{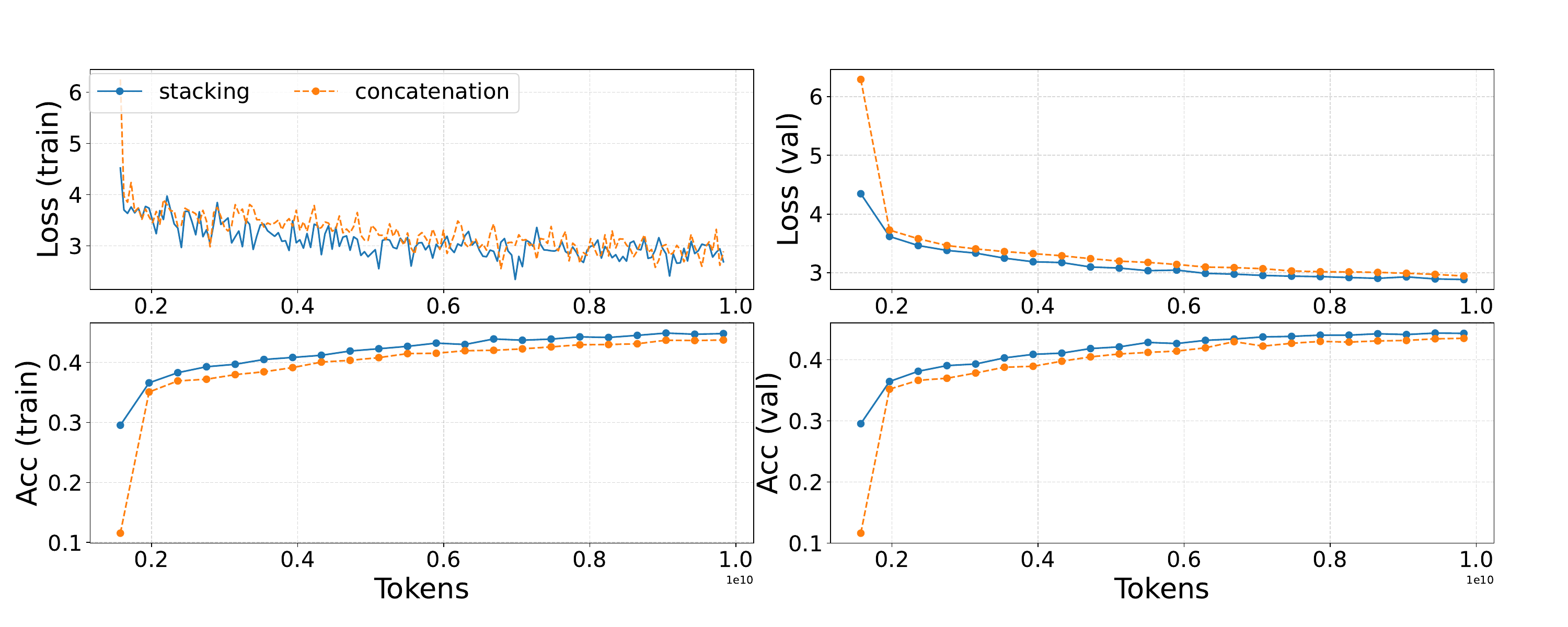}
    \caption{Continual training for the 453.2M, 256-layer to 906.4M, 512-layer expansion. Under AdamW, scaled stacking achieves lower loss and higher accuracy than concatenation.}
    \label{fig:900M}
\end{figure}

In our large-scale experiments, we upscale a 453.2M, 256-layer checkpoint to 906.4M and 512 layers, followed by next-stage training on 10B tokens.
Based on the observation from smaller-scale experiments that optimizer-state inheritance provides a particularly pronounced speedup for AdamW, these experiments are conducted using AdamW.
As shown in \Figref{fig:900M}, concatenation causes a much larger loss spike and slow recovery, whereas scaled stacking consistently outperforms concatenation, confirming that its advantage holds at the 0.9B scale.
\blue{
Scaled stacking also yields better downstream metrics compared with concatenation, refer to Appendix \ref{sec:first_order_additional} for details.
}


\section{Conclusions}\label{sec:conclusion}

We study Transformer depth up-scaling through a controlled-ODE formulation.
Under this perspective, piecewise-constant simple-continuation is consistent in preserving both next-token predictions and descent directions.
This motivates duplicating layers in place, scaling their residual outputs, and inheriting optimizer state.
Specifically, for depth-$L$ base models, scaled stacking approximates the corresponding Euler refinement with an $\gO(L^{-1})$ error order, uniformly over growth-factors.
Moreover, the ODE adjoint under simple-continuation is consistent with the Lagrange multipliers, providing a criterion for preserving descent directions and helping stabilize continual training after growth.
Experiments further support these zeroth- and first-order consistency results.

\section{Discussions}\label{sec:discussion}

Zeroth-order consistency is directly relevant to looped Transformers, which reuse layers across recurrent inference steps \citep{dehghani2018universal,geiping2026scaling}.
Recent empirical studies report differences in output stability across looping schemes, such as layer-, block-, and model-level loops \citep{gao2026loop}.
Notably, a layer-loop coincides in form with in-place stacking during inference.
Our asymptotic analysis further explains these differences by showing that layer-loops become increasingly stable as model depth increases (with $\gO(L^{-1})$ error).
In particular, our experiments on the 40- and 64-layer Qwen3 models further extend current results \citep{chen2026training}, reinforcing the validity of layer-loops.
Beyond inference, our backward consistency analysis applies to training looped Transformers with adaptive loop counts and enables the reuse of AdamW's first and second moments, substantially reducing the GPU memory.
Exploring this direction is natural and open.

\blue{
The coarse-to-fine structure connects with multigrid methods for ODE-constrained optimization \citep{borzi2009multigrid}, which formulate the ResNet training in continuous time and then discretize it with forward Euler \citep{chang2018multi,queiruga2021stateful,gaedke2021multilevel,kopanicakova2023globally,zou2024multi,doi:10.1137/23M1553455}.
Our construction performs a single coarse-to-fine transfer, whereas classical multigrid cycles alternate restriction, prolongation, and coarse-grid correction.
Extending the approach with such cycles is a natural direction.
Rigorous complexity bounds and provable computational gains for this extension remain open.
}

\blue{
Standard multigrid methods alternate between coarse and fine grids to solve a \textit{fixed} controlled ODE problem.
However, under the ``formulate in continuous time and then discretize'' perspective, a serial Transformer block corresponds to the forward-forward splitting of $\dt\rvx=\tilde{\mA}+\tilde{\mF}$, while its forward Euler discretization produces a parallel Transformer block (see in Appendix \ref{subsec:parallel}).
This discrepancy brings a depth-dependent ODE $f_L$, and successive growth stages move between different controlled ODEs.
For example, the $M$-fold grid refinement of $f_L$ generally differs from $ML$-step forward Euler applied to the up-scaled serial dynamics $f_{ML}$.
}

\blue{
More importantly, without sufficient regularities, the optimal value of the discretized problem does not generally converge to that of its continuous limit (see Example \ref{ex:optimal_value_gap}). 
Therefore it is more reasonable to view depth up-scaling as a continuation problem followed by grid refinement, instead of discretize the continuous formulation with a finer grid.
Prior studies of ResNet limits focus on the convergence of the prolonged parameter or its hidden-state trajectories \citep{cohen2021scaling,sander2022residual}.
In contrast, our objective is to identify the convergence of the terminal state, which suffices for preserving model outputs.
Therefore, the convergence of the trajectories across depths does not matter.
Notably, these studies still leave open whether general ResNets converge to ODE or SDE limits \citep{barboni2025understanding}.
}

\subsection*{AI use statement}

In this work, generative AI tools were used solely for assistance in literature review, initial text drafting, code development and debugging, and verifying mathematical proofs.
Generative AI was not employed for conceptualizing research ideas, deriving mathematical proofs, conducting theoretical analysis, or designing and analyzing experiments.
All AI-assisted outputs were rigorously reviewed and validated by the authors.
Specifically, LLM-generated literature references were manually verified against original sources to prevent hallucinations and plagiarism, and generated code was thoroughly tested for functional correctness.
We take responsibility for the final content of this work, including text, claims or artifacts produced with the aid of generative AI.


\bibliography{iclr2027_conference}
\bibliographystyle{iclr2027_conference}

\newpage
\appendix
\begin{center}
    \noindent\rule{\textwidth}{1.2pt}
    
    {\Large \mytitle \\[0.3cm]
    ---Supplementary Materials---}
    
    \noindent\rule{\textwidth}{1.2pt}
\end{center}
\vspace{0.5cm}

\setcounter{lemma}{0}
\setcounter{theorem}{0}
\setcounter{corollary}{0}
\renewcommand{\theHcorollary}{appendix.\arabic{corollary}}
\setcounter{proposition}{1}

\tableofcontents
\newpage

\section{Theoretical Analysis}\label{sec:proofs}

\subsection{Forward Regularity and Well-Definedness}\label{sec:forward_regularity}

\begin{lemma}\label{lem:lipschitz}
    Under Assumptions \ref{assm:bound} and \ref{assm:rescale}, all trained hidden-states $\{x_k^{L,\ast}\}_{k=0}^L$ lie in a fixed compact set $K_x$ for every $L\ge2$.
    There is also a fixed compact set $K_A$ containing $x+s\tilde{\mA}(x,\theta_k^{L,\ast})$ for every $L\ge2$, $k=0,\ldots,L-1$, $x\in K_x$, and $s\in[0,1/L]$.
    Moreover, on $K_x$, $f_L(\cdot,\theta_k^{L,\ast})$ is uniformly bounded and globally Lipschitz in the state variable, with constants independent of $L$ and $k$.
\end{lemma}

\begin{proof}
    Set $M_f:=M_A+M_F$.
    Assumption~\ref{assm:rescale} gives, for every $x$, $L$, and $k$,
    \begin{equation*}
        \|f_L(x,\theta_k^{L,\ast})\|
        \le \|\tilde{\mA}(x,\theta_k^{L,\ast})\|
        +\left\|\tilde{\mF}\left(x+\frac1L\tilde{\mA}(x,\theta_k^{L,\ast}),\theta_k^{L,\ast}\right)\right\|
        \le M_f.
    \end{equation*}
    By Assumption~\ref{assm:bound} and the finiteness of the data domain, there is $M_0>0$, independent of $L$ and the input $z_0$, such that $\|x_0\|=\|z_0(\xi)V_{\mathrm{em}}^{L,\ast}\|\le M_0$.
    Since the trained update is $x_{k+1}^{L,\ast}=x_k^{L,\ast}+L^{-1}f_L(x_k^{L,\ast},\theta_k^{L,\ast})$,
    \begin{equation*}
        \|x_k^{L,\ast}\|\le M_0+\frac{k}{L}M_f\le M_0+M_f=:R.
    \end{equation*}
    Hence, all trained states lie in the compact ball $K_x:=\overline{B}_R(0)$.

    For $x\in K_x$ and $s\in[0,1/L]$, every relevant MHA-shifted state satisfies
    \begin{equation*}
        \left\|x+s\tilde{\mA}(x,\theta_k^{L,\ast})\right\|\le R+M_A.
    \end{equation*}
    Define the compact set $K_A:=\overline{B}_{R+M_A}(0)$, on which we have uniform Lipschitz continuity:
    \begin{align*}
        \|\tilde{\mA}(x,\theta_k^{L,\ast})-\tilde{\mA}(y,\theta_k^{L,\ast})\|&\le L_A\|x-y\|, &&\forall x,y\in K_x,\\
        \|\tilde{\mF}(u,\theta_k^{L,\ast})-\tilde{\mF}(v,\theta_k^{L,\ast})\|&\le L_F\|u-v\|, &&\forall u,v\in K_A.
    \end{align*}
    For $x,y\in K_x$, define
    $\tilde x=x+L^{-1}\tilde{\mA}(x,\theta_k^{L,\ast})$ and
    $\tilde y=y+L^{-1}\tilde{\mA}(y,\theta_k^{L,\ast})$.
    Then
    \begin{align*}
        \|f_L(x,\theta_k^{L,\ast})-f_L(y,\theta_k^{L,\ast})\|
        &\le L_A\|x-y\|+L_F\|\tilde x-\tilde y\|\\
        &\le \left[L_A+L_F\left(1+\frac{L_A}{L}\right)\right]\|x-y\|\\
        &\le \bigl[L_A+L_F(1+L_A)\bigr]\|x-y\|.
    \end{align*}
    Thus $f_L$ is globally Lipschitz on $K_x$ with the depth-uniform constant $L_f:=L_A+L_F(1+L_A)$, and its uniform bound on $K_x$ is $M_f$.
\end{proof}

\begin{lemma}\label{lem:continuous_traj}
    The ODE $\frac{\mathrm{d}}{\mathrm{d}t} \rvx = f_L(\rvx, \vtheta_{\mathrm{simp}}^{L,\ast}(t))$ with $\|\rvx(0)\| \le M_0$ admits a unique Carath\'eodory solution $\rvx_{\mathrm{simp}}^{L,\ast}(t)$ on $[0,1]$.
    The solution $\rvx_{\mathrm{simp}}^{L,\ast}(t)$ remains in the compact set $K_x = \overline{B}_{M_0 + M_f}(0)$ defined in Lemma \ref{lem:lipschitz} for all $t \in [0, 1]$.
    Moreover, along this trajectory, $f_L(\rvx_{\mathrm{simp}}^{L,\ast}(t), \vtheta_{\mathrm{simp}}^{L,\ast}(t))$ is uniformly bounded by $M_f$ and Lipschitz in the state variable with constant $L_f$.
\end{lemma}

\begin{proof}
    By construction, the simple-continuation control $\vtheta_{\mathrm{simp}}^{L,\ast}(t)$ takes values in the finite set $\{\theta_k^{L,\ast}:0\le k<L\}$ and hence the same depth-uniform bounds apply.
    Since $f_L(\rvx_{\mathrm{simp}}^{L,\ast}(t), \vtheta_{\mathrm{simp}}^{L,\ast}(t))$ is measurable in time and uniformly locally Lipschitz in the state, the standard Carath\'eodory theorem gives a unique absolutely continuous solution.
    Hence, for almost every $t \in [0, 1]$ and every state $x$, $\|f_L(x, \vtheta_{\mathrm{simp}}^{L,\ast}(t))\| \le M_f$.
    
    Since the Carath\'eodory solution $\rvx_{\mathrm{simp}}^{L,\ast}(t)$ is absolutely continuous, it satisfies
    \begin{equation*}
        \|\rvx_{\mathrm{simp}}^{L,\ast}(t)\| = \left\|\rvx_{\mathrm{simp}}^{L,\ast}(0) + \int_{0}^{t} f_L(\rvx_{\mathrm{simp}}^{L,\ast}(s), \vtheta_{\mathrm{simp}}^{L,\ast}(s))\,\mathrm{d}s\right\| \le M_0 + \int_{0}^{t} M_f\,\mathrm{d}s = M_0 + M_f t.
    \end{equation*}
    Therefore, for every $t \in [0, 1]$,
    \begin{equation*}
        \|\rvx_{\mathrm{simp}}^{L,\ast}(t)\| \le M_0 + M_f = R.
    \end{equation*}
    Thus, $\rvx_{\mathrm{simp}}^{L,\ast}(t)\in K_x$ for all $t \in [0, 1]$.
    Because the trajectory remains in $K_x$ and the control takes values in $\{\theta_k^{L,\ast}:0\le k<L\}$, Lemma~\ref{lem:lipschitz} supplies the same uniform Lipschitz constant $L_f$ along the entire trajectory.
\end{proof}

\subsection{Forward Consistency}\label{sec:consistency}

\subsubsection*{Proof of Theorem \ref{thm:scaling}}\label{sec:proofs:scaling}

\begin{theorem}
    Suppose Assumption \ref{assm:bound} holds.
    If a weak continuation $(\rvx^{L,\ast},\vtheta^{L,\ast})$ satisfies $\lim_{L\to\infty}\|\rvx^{L,\ast}(1)-x_L^{L,\ast}\|=0$ for every $z_0(\xi)\sim\pdata$, then
    \begin{equation*}
        \lim_{L\to\infty}\E_{z_0\sim\pdata}\left[\KL\bigl(p^{L,\ast}(\cdot|z_0)\,\|\,p^{L,\ast}_{\mathrm{cont}}(\cdot|z_0)\bigr)\right]=0,
    \end{equation*}
    where $p^{L,\ast}=\softmax(\mathrm{Norm}(x_L^{L,\ast})V^{L,\ast}_{\mathrm{de}})$ and $p^{L,\ast}_{\mathrm{cont}}=\softmax(\mathrm{Norm}(\rvx^{L,\ast}(1))V^{L,\ast}_{\mathrm{de}})$.
\end{theorem}

\begin{proof}
    Recall the construction of the loss function in \eqref{eq:resnet}.
    For a fixed $z_0$, define the discrete and continued logits by
    \begin{equation*}
        u_L:=\mathrm{Norm}(x_L^{L,\ast})V_{\mathrm{de}}^{L,\ast},
        \qquad
        v_L:=\mathrm{Norm}(\rvx^{L,\ast}(1))V_{\mathrm{de}}^{L,\ast}.
    \end{equation*}
    Given that the normalization term is Lipschitz continuous, Assumption~\ref{assm:bound} gives
    \begin{equation*}
        \|v_L-u_L\|\le L_{\mathrm{Norm}}M_V\|\rvx^{L,\ast}(1)-x_L^{L,\ast}\|\xrightarrow{L\to\infty}0.
    \end{equation*}
    Let $G_L(z):=\KL(p^{L,\ast}(\cdot|z_0)\,\|\,\softmax(z))$.
    Since $\nabla G_L(z)=\softmax(z)-p^{L,\ast}(\cdot|z_0)$, its norm is bounded by $2$, independent of $L$ and $z_0$.
    As $G_L(u_L)=0$,
    \begin{equation*}
        0\le \KL\bigl(p^{L,\ast}(\cdot|z_0)\,\|\,p^{L,\ast}_{\mathrm{cont}}(\cdot|z_0)\bigr)
        \le 2\|v_L-u_L\|\longrightarrow0.
    \end{equation*}
    The evaluation domain is finite, so the convergence also holds after taking the expectation.
\end{proof}

\subsubsection*{CounterExamples}\label{sec:counterexample}

\begin{example}[Counterexample for linear interpolation]\label{ex:lin_fail}
    Consider the optimal control problem
    \begin{align*}
        \min_\vtheta~&\ell(\rvx(1)):=(\rvx(1)-e^2)^2\\
        {\rm{s.t.}}~&\frac{\mathrm{d}}{\mathrm{d}t}\rvx=f_L(\rvx,\vtheta)\equiv \vtheta^2\rvx,\qquad \rvx(0)=1.
    \end{align*}
    Let $h=1/L$, so the forward-Euler discretization is
    \begin{equation*}
        x_{k+1}^L=x_k^L+h({\theta_k^L})^2x_k^L=x_k^L\bigl(1+h({\theta_k^L})^2\bigr).
    \end{equation*}
    For every even $L\ge4$, set
    \begin{equation*}
    \theta_k^{L,\ast}=\begin{cases}
        2, & \text{even } k<L-2,\\
        0, & \text{odd } k<L-2.
    \end{cases}
    \end{equation*}
    The first $L-2$ steps give $x^{L,\ast}_{L-2}=(1+4h)^{(L-2)/2}$.
    Then choose $\theta_{L-2}^{L,\ast}=\theta_{L-1}^{L,\ast}=a$ such that
    \begin{equation*}
        x^{L,\ast}_{L-2}(1+ha^2)^2=e^2.
    \end{equation*}
    Such an $a\in[0,2]$ exists for all sufficiently large even $L$, and in fact $a\to2$ as $L\to\infty$.
    Hence the discrete trajectory attains the optimal terminal state $x^{L,\ast}_L=e^2$.
    
    Next, linearly interpolate the controls between adjacent layers.
    Away from the final two intervals, each pair of controls gives the integral
    \begin{equation*}
        \int_0^h\left(2-\frac{2s}{h}\right)^2\,\mathrm{d}s
        +\int_0^h\left(\frac{2s}{h}\right)^2\,\mathrm{d}s
        =\frac{8h}{3}.
    \end{equation*}
    Summing up the integrals yields
    \begin{equation*}
        \int_0^1 (\vtheta_{\mathrm{lin}}^{L,\ast}(t))^2\,dt
        =(L-3)\frac{4h}{3}+\frac{7}{3}ha^2
        \longrightarrow \frac{4}{3}.
    \end{equation*}
    The trajectory driven by the linear interpolation consequently satisfies
    \begin{equation*}
        \rvx_{\mathrm{lin}}^{L,\ast}(1)=\exp\left(\int_0^1(\vtheta_{\mathrm{lin}}^{L,\ast}(t))^2\,\mathrm{d}t\right)
        \longrightarrow e^{4/3}\neq e^2.
    \end{equation*}
    Thus the discrete controls attain the optimal terminal state, whereas their linear interpolation fails the terminal-state criterion.
    
    For comparison, let $\vtheta^\ast(t)=2\cdot\mathbf{1}_C(t)$, where $C\subseteq[0,1]$ is a Cantor set of Lebesgue measure $1/2$.
    The resulting hidden-state is $x^\ast(t)=\exp(4m(C\cap[0,t]))$ with terminal value $x^\ast(1)=e^2$.
    This $\vtheta^\ast(t)$ is Lebesgue measurable but is even not Riemann integrable, illustrating that the optimal controls need not possess the continuity imposed by linear-interpolation.
    Moreover, $\vtheta^\ast(t)$ is not the point-wise limit of any bounded measurable continuation of $\{\theta^{L,\ast}_k\}_{k=0}^{L-1}$.
\end{example}

\blue{%
\begin{example}\label{ex:optimal_value_gap}
    Consider the optimal control problem
    \begin{align*}
        V:=\min_{\vtheta}~&\ell(\rvx(1))+R(\vtheta)\\
        {\rm{s.t.}}~&\dt\rvx=f_L(\rvx,\vtheta)\equiv-\vtheta^2\rvx,\qquad \rvx(0)=1,
    \end{align*}
    where $\ell(x):=(2+x-x^2)^2$ and $R(\vtheta):=\int_0^1\vtheta(t)^2\,\mathrm{d}t$.
    The dynamics and terminal loss are smooth, and $R$ is coercive in $L^2$.
    Every admissible control has the unique absolutely continuous state
    \begin{equation*}
        \rvx(t)=\exp\left(-\int_0^t\vtheta(s)^2\,\mathrm{d}s\right)\in(0,1].
    \end{equation*}
    Since $2+x-x^2\ge2$ on $[0,1]$,
    \begin{equation*}
        \ell(\rvx(1))+R(\vtheta)\ge4+\|\vtheta\|_{L^2}^2\ge4.
    \end{equation*}
    The infimum is obtained if and only if $\vtheta=0$ almost everywhere.
    Thus $V=4$, with $\rvx^\ast(t)=1$.
    For each integer $L\ge1$, let $h=1/L$ and consider the forward-Euler discretization
    \begin{align*}
        V_L:=\min_{\theta^L\in\R^L}~&\ell(x_L^L)+h\sum_{k=0}^{L-1}(\theta_k^L)^2\\
        {\rm{s.t.}}~&x_{k+1}^L=x_k^L\bigl(1-h(\theta_k^L)^2\bigr),\quad k=0,\ldots,L-1,\qquad x_0^L=1.
    \end{align*}
    Set $a_k:=h(\theta_k^L)^2\ge0$ and $S:=\sum_{k=0}^{L-1}a_k$.
    Then
    \begin{equation*}
        x_L^L=\prod_{k=0}^{L-1}(1-a_k).
    \end{equation*}
    Define $J_L(\theta^L):=\ell(x_L^L)+S$, which is continuous with nonnegative $\ell$ and coercive $S$, so its minimum is attained.
    For any $b\in[0,1]$, choosing $\theta_0^L=\sqrt{(1+b)/h}$ and $\theta_k^L=0$ for $k\ge1$ gives $x_L^L=-b$ and $S=1+b$.
    Hence
    \begin{equation*}
        V_L\le c:=\min_{0\le b\le1}\bigl\{(2-b-b^2)^2+1+b\bigr\}\le2.
    \end{equation*}
    Consequently,
    \begin{equation*}
        V_L=c\le2<4=V\qquad\text{for every }L\ge1.
    \end{equation*}
\end{example}%
}

\subsubsection*{Proof of Theorem \ref{thm:simp}}\label{sec:proofs:simp}

\begin{theorem}
    Suppose that the trained parameters $\{\theta^{L,\ast}_k\}_{k=0}^{L-1}$ satisfy Assumptions \ref{assm:bound} and \ref{assm:rescale}.
    Then 
    \begin{equation*}
        \|\rvx^{L,\ast}_{\mathrm{simp}}(1)-x_L^{L,\ast}\|=\gO(L^{-1}).
    \end{equation*}
\end{theorem}

\begin{proof}
    Consider the ODE driven by the simple-continuation:
    \begin{equation*}
        \frac{\mathrm{d}}{\mathrm{d}t} \rvx_{\mathrm{simp}}^{L,\ast} = f_L\bigl(\rvx_{\mathrm{simp}}^{L,\ast},\vtheta_{\mathrm{simp}}^{L,\ast}(t)\bigr).
    \end{equation*}
    The trained states $\{x_k^{L,\ast}\}_{k=0}^{L}$ are exactly the forward-Euler iterates with step size $h=1/L$ for this piecewise-constant control.
    By Lemma \ref{lem:lipschitz}, these discrete states lie in $K_x$.
    Because the simple control is measurable and takes values in the trained parameter set, Lemma~\ref{lem:continuous_traj} gives a unique Carath\'eodory solution $\rvx_{\mathrm{simp}}^{L,\ast}(t)$ that remains in the same compact set $K_x$ for all $t \in [0, 1]$.
    On this domain, $f_L(\cdot, \vtheta_{\mathrm{simp}}^{L,\ast}(t))$ is uniformly bounded by $M_f$ and globally Lipschitz continuous in $x$ with constant $L_f$.

    Define the grid-point error by $e_k := \|\rvx_{\mathrm{simp}}^{L,\ast}(kh) - x_k^{L,\ast}\|$.
    On each interval $[kh,(k+1)h]$, the exact trajectory satisfies $\rvx_{\mathrm{simp}}^{L,\ast}((k+1)h) = \rvx_{\mathrm{simp}}^{L,\ast}(kh) + \int_{0}^{h} f_L(\rvx_{\mathrm{simp}}^{L,\ast}(kh+s), \theta_k^{L,\ast})\,\mathrm{d}s$.
    Subtracting the Euler update $x_{k+1}^{L,\ast} = x_k^{L,\ast} + h f_L(x_k^{L,\ast}, \theta_k^{L,\ast})$ and taking norms gives the recursion
    \begin{equation*}
        \begin{aligned}
        e_{k+1} &= \Bigl\| \rvx_{\mathrm{simp}}^{L,\ast}(kh) - x_k^{L,\ast} + \int_{0}^{h} \bigl[ f_L(\rvx_{\mathrm{simp}}^{L,\ast}(kh+s),\theta_k^{L,\ast}) - f_L(x_k^{L,\ast},\theta_k^{L,\ast}) \bigr]\,\mathrm{d}s \Bigr\| \\
        &\le e_k + \int_{0}^{h} L_f \|\rvx_{\mathrm{simp}}^{L,\ast}(kh+s) - x_k^{L,\ast}\|\,\mathrm{d}s \\
        &\le e_k + \int_{0}^{h} L_f \Bigl( \|\rvx_{\mathrm{simp}}^{L,\ast}(kh+s) - \rvx_{\mathrm{simp}}^{L,\ast}(kh)\| + \|\rvx_{\mathrm{simp}}^{L,\ast}(kh) - x_k^{L,\ast}\| \Bigr)\,\mathrm{d}s \\
        &\le e_k + h L_f e_k + L_f \int_{0}^{h} \left( \int_{0}^{s} \|f_L(\rvx_{\mathrm{simp}}^{L,\ast}(kh+\tau), \theta_k^{L,\ast})\|\,\mathrm{d}\tau \right)\,\mathrm{d}s \\
        &\le (1 + h L_f) e_k + L_f M_f \int_{0}^{h} s\,\mathrm{d}s \\
        &= (1 + h L_f) e_k + \frac{L_f M_f}{2}\,h^2 .
        \end{aligned}
    \end{equation*}
    Since $e_0=0$, iterating this recursion yields
    \begin{align*}
        e_L
        &\le \frac{L_f M_f}{2}h^2\sum_{j=0}^{L-1}(1+hL_f)^j
        \le \frac{L_f M_f}{2}h^2Le^{L_f}
        =\frac{L_f M_f}{2}e^{L_f}\frac1L.
    \end{align*}
    Consequently, $\lim\limits_{L\to\infty} \|\rvx_{\mathrm{simp}}^{L,\ast}(1) - x_L^{L,\ast}\| = 0$.
\end{proof}

\subsubsection*{\blue{Proof of Corollary \ref{cor:weak_consistency}}}\label{sec:proofs:weak_consistency}

\blue{%
\begin{corollary}
    Suppose Assumptions \ref{assm:bound} and \ref{assm:rescale} hold.
    Set $K:=\overline{B}_{R+1}(0)$, with $R$ as in Lemma~\ref{lem:lipschitz}.
    If
    \begin{equation*}
        \lim_{L\to\infty}\int_0^1\sup_{x\in K}\left\|f_L\bigl(x,\vtheta^{L,\ast}(t)\bigr)-f_L\bigl(x,\vtheta_{\mathrm{simp}}^{L,\ast}(t)\bigr)\right\|\,\mathrm{d}t=0,
    \end{equation*}
    then $\|\rvx^{L,\ast}(1)-x_L^{L,\ast}\|\longrightarrow0$.
\end{corollary}%
}

\blue{%
\begin{proof}
    Lemma~\ref{lem:lipschitz} extends its Lipschitz estimate $L_f$ to $K$, independently of $L$ and $k$.
    Subtracting the integral equations gives
    \begin{align*}
        &\|\rvx^{L,\ast}(t)-\rvx_{\mathrm{simp}}^{L,\ast}(t)\|\\
        &=\left\|\int_0^t\left[f_L\bigl(\rvx^{L,\ast}(s),\vtheta^{L,\ast}(s)\bigr)-f_L\bigl(\rvx_{\mathrm{simp}}^{L,\ast}(s),\vtheta_{\mathrm{simp}}^{L,\ast}(s)\bigr)\right]\,\mathrm{d}s\right\|\\
        &\le\int_0^t\left\|f_L\bigl(\rvx^{L,\ast}(s),\vtheta^{L,\ast}(s)\bigr)-f_L\bigl(\rvx^{L,\ast}(s),\vtheta_{\mathrm{simp}}^{L,\ast}(s)\bigr)\right\|\,\mathrm{d}s\\
        &\quad+\int_0^t\left\|f_L\bigl(\rvx^{L,\ast}(s),\vtheta_{\mathrm{simp}}^{L,\ast}(s)\bigr)-f_L\bigl(\rvx_{\mathrm{simp}}^{L,\ast}(s),\vtheta_{\mathrm{simp}}^{L,\ast}(s)\bigr)\right\|\,\mathrm{d}s\\
        &\le\int_0^1\sup_{x\in K}\left\|f_L\bigl(x,\vtheta^{L,\ast}(s)\bigr)-f_L\bigl(x,\vtheta_{\mathrm{simp}}^{L,\ast}(s)\bigr)\right\|\,\mathrm{d}s\\
        &\quad+L_f\int_0^t\|\rvx^{L,\ast}(s)-\rvx_{\mathrm{simp}}^{L,\ast}(s)\|\,\mathrm{d}s.
    \end{align*}
    Gronwall's inequality yields
    \begin{equation*}
        \|\rvx^{L,\ast}(t)-\rvx_{\mathrm{simp}}^{L,\ast}(t)\|
        \le e^{L_f}\int_0^1\sup_{x\in K}\left\|f_L\bigl(x,\vtheta^{L,\ast}(s)\bigr)-f_L\bigl(x,\vtheta_{\mathrm{simp}}^{L,\ast}(s)\bigr)\right\|\,\mathrm{d}s\longrightarrow0.
    \end{equation*}
    Theorem~\ref{thm:simp} gives
    \begin{align*}
        \|\rvx^{L,\ast}(1)-x_L^{L,\ast}\|
        &\le\|\rvx^{L,\ast}(1)-\rvx_{\mathrm{simp}}^{L,\ast}(1)\|+\|\rvx_{\mathrm{simp}}^{L,\ast}(1)-x_L^{L,\ast}\|\\
        &=\|\rvx^{L,\ast}(1)-\rvx_{\mathrm{simp}}^{L,\ast}(1)\|+\gO(L^{-1})\longrightarrow0.
    \end{align*}
\end{proof}%
}

\blue{%
\begin{remark}
    In Example~\ref{ex:lin_fail}, $f_L(1,\vtheta)=\vtheta^2$ and
    \begin{equation*}
        \int_0^1\left|\bigl(\vtheta_{\mathrm{lin}}^{L,\ast}(t)\bigr)^2-\bigl(\vtheta_{\mathrm{simp}}^{L,\ast}(t)\bigr)^2\right|\,\mathrm{d}t\longrightarrow2>0.
    \end{equation*}
    Thus linear interpolation fails the condition of Corollary~\ref{cor:weak_consistency} on any fixed ball $K$ containing $1$.
\end{remark}%
}

\subsubsection*{Proof of Theorem \ref{thm:scaled_stacking}}\label{sec:proofs:scaled_stacking}

\begin{theorem}
    For $L\ge2$ and $M\ge1$, let $\{x_j^{L,M}\}_{j=0}^{ML}$ be the states obtained by applying scaled stacking to a depth-$L$ model with growth-factor $M$.
    Under Assumptions \ref{assm:bound} and \ref{assm:rescale}, the following bounds hold uniformly over all growth-factors:
    \begin{equation*}
        \sup_{M\in\sN_{+}}\|x_{ML}^{L,M}-\rvx^{L,\ast}_{\mathrm{simp}}(1)\|=\gO(L^{-1}),
        \qquad
        \sup_{M\in\sN_{+}}\|x_{ML}^{L,M}-x^{L,\ast}_L\|=\gO(L^{-1}).
    \end{equation*}
\end{theorem}

\begin{proof}
    Fix $L\ge2$ and $M\ge1$, and set $h:=1/L$ and $\delta:=1/(ML)$.
    Define
    \begin{equation*}
        g_{L,M}(x,\theta):=\tilde{\mA}(x,\theta)
        +\tilde{\mF}\left(x+\delta\tilde{\mA}(x,\theta),\theta\right).
    \end{equation*}
    Thus a scaled-stacking substep with parent-layer indexed by $k$ is $x\mapsto x+\delta g_{L,M}(x,\theta_k^{L,\ast})$.

    We first identify a common compact set. Every refined-Euler or scaled-stacking substep has increment norm at most $\delta(M_A+M_F)=\delta M_f$. Starting from $\|x_0\|\le M_0$, after at most $ML$ substeps, we obtain
    \begin{equation*}
        \|x\|\le M_0+ML\delta M_f=M_0+M_f=R.
    \end{equation*}
    Hence all states lie in $K_x=\overline{B}_R(0)$, while for every parent layer $k$ both intermediate arguments $x+h\tilde{\mA}(x,\theta_k^{L,\ast})$ and $x+\delta\tilde{\mA}(x,\theta_k^{L,\ast})$ lie in $K_A=\overline{B}_{R+M_A}(0)$.
    The constants $L_A,L_F,L_f$ from Lemma~\ref{lem:lipschitz} therefore apply uniformly in $L$ and $M$.
    In particular, $g_{L,M}$ is Lipschitz on $K_x$ with constant at most $L_f$.

    \paragraph{Scaled stacking versus exact Euler refinement.}
    Let $\{y_j^{L,M}\}_{j=0}^{ML}$ be the exact Euler refinement of the simple-continuation and $\{x_j^{L,M}\}_{j=0}^{ML}$ the scaled-stacking states, with $y_0^{L,M}=x_0^{L,M}=x_0^{L,\ast}$.
    For $j=0,\ldots,ML-1$, set $k:=\pi_M(j)$; then
    \begin{equation*}
        y_{j+1}^{L,M}=y_j^{L,M}+\delta f_L(y_j^{L,M},\theta_k^{L,\ast}),
        \qquad
        x_{j+1}^{L,M}=x_j^{L,M}+\delta g_{L,M}(x_j^{L,M},\theta_k^{L,\ast}).
    \end{equation*}
    For every $x\in K_x$,
    \begin{align*}
        \|g_{L,M}(x,\theta_k^{L,\ast})-f_L(x,\theta_k^{L,\ast})\|
        &\le L_F(h-\delta)\|\tilde{\mA}(x,\theta_k^{L,\ast})\|\\
        &\le L_F M_A h.
    \end{align*}
    Set $d_j:=\|x_j^{L,M}-y_j^{L,M}\|$. Then
    \begin{equation*}
        d_{j+1}\le(1+\delta L_f)d_j+\delta L_F M_A h,
        \qquad d_0=0,
    \end{equation*}
    and hence by Gronwall's inequality,
    \begin{equation*}
        d_{ML}\le ML\delta L_F M_A h(1+\delta L_f)^{ML}
        \le L_F M_A e^{L_f}h.
    \end{equation*}
    This bound is independent of the growth-factor $M$.

    \paragraph{Exact Euler refinement versus the simple-continuation.}
    Set $e_j:=\|\rvx_{\mathrm{simp}}^{L,\ast}(j\delta)-y_j^{L,M}\|$.
    For $j=0,\ldots,ML-1$, set $k:=\pi_M(j)$; then $[j\delta,(j+1)\delta]\subseteq[kh,(k+1)h]$, and the control equals $\theta_k^{L,\ast}$ almost everywhere on this refined interval.
    Lemma~\ref{lem:continuous_traj} gives $\|\rvx_{\mathrm{simp}}^{L,\ast}(j\delta+s)-\rvx_{\mathrm{simp}}^{L,\ast}(j\delta)\|\le M_f s$ for $0\le s\le\delta$.
    Therefore, the local truncation error satisfies
    \begin{align*}
        &\left\|\rvx_{\mathrm{simp}}^{L,\ast}((j+1)\delta)-\rvx_{\mathrm{simp}}^{L,\ast}(j\delta)
        -\delta f_L(\rvx_{\mathrm{simp}}^{L,\ast}(j\delta),\theta_k^{L,\ast})\right\|\\
        &\qquad\le\int_0^\delta L_f\|\rvx_{\mathrm{simp}}^{L,\ast}(j\delta+s)-\rvx_{\mathrm{simp}}^{L,\ast}(j\delta)\|\,\mathrm{d}s
        \le\frac{L_f M_f}{2}\delta^2.
    \end{align*}
    Thus
    \begin{equation*}
        e_{j+1}\le(1+\delta L_f)e_j+\frac{L_f M_f}{2}\delta^2,
        \qquad e_0=0,
    \end{equation*}
    and
    \begin{equation*}
        e_{ML}\le\frac{L_f M_f}{2}ML\delta^2(1+\delta L_f)^{ML}
        \le\frac{L_f M_f}{2}e^{L_f}\frac{1}{ML}.
    \end{equation*}

    Combining the estimates $d_j$ and $e_j$ gives
    \begin{equation*}
        \|x_{ML}^{L,M}-\rvx_{\mathrm{simp}}^{L,\ast}(1)\|
        \le\frac{e^{L_f}}{L}\left(L_F M_A+\frac{L_f M_f}{2M}\right)
        \le\frac{C}{L},
    \end{equation*}
    where $C:=e^{L_f}(L_F M_A+L_f M_f/2)$ is independent of $L$ and $M$. From the proof of Theorem~\ref{thm:simp},
    \begin{equation*}
        \|\rvx_{\mathrm{simp}}^{L,\ast}(1)-x_L^{L,\ast}\|\le \frac{C_{\mathrm{simp}}}{L},
        \qquad C_{\mathrm{simp}}:=\frac{L_f M_f}{2}e^{L_f}.
    \end{equation*}
    Hence the triangle inequality gives
    \begin{equation*}
        \sup_{M\in\sN_{+}}\|x_{ML}^{L,M}-x_L^{L,\ast}\|\le\frac{C^\prime}{L},
        \qquad C^\prime:=C+C_{\mathrm{simp}},
    \end{equation*}
    with $C^\prime$ independent of $L$ and $M$.

\end{proof}

\subsection{Backward Regularity and Well-Definedness}\label{sec:backward_regularity}

\begin{lemma}\label{lem:first_order_bounds}
    Suppose Assumptions \ref{assm:bound}--\ref{assm:first_order} hold.
    Then there exist $C_f,C_a,C_g>0$, independent of $L$, $k$, and $M$, such that for every $x,y\in K_x$ and $k=0,\ldots,L-1$,
    \begin{equation}\label{eq:first_order_bounds}
        \begin{aligned}
            &\|f_L(x,\theta_k^{L,\ast})\|+\|\partial_x f_L(x,\theta_k^{L,\ast})\|+\|\partial_\theta f_L(x,\theta_k^{L,\ast})\|\le C_f,\\
            &\|\partial_x f_L(x,\theta_k^{L,\ast})-\partial_x f_L(y,\theta_k^{L,\ast})\|
            +\|\partial_\theta f_L(x,\theta_k^{L,\ast})-\partial_\theta f_L(y,\theta_k^{L,\ast})\|\le C_f\|x-y\|.
        \end{aligned}
    \end{equation}
    Moreover, for $M\ge1$, let $\delta=h/M=1/(ML)$ and define
    \begin{equation*}
        g_{L,M}(x,\theta):=\tilde{\mA}(x,\theta)
        +\tilde{\mF}\bigl(x+\delta\tilde{\mA}(x,\theta),\theta\bigr).
    \end{equation*}
    Uniformly in $M$, $x\in K_x$, and $k$, we have
    \begin{equation}\label{eq:first_order_field_consistency}
        \begin{aligned}
            &\|g_{L,M}(x,\theta_k^{L,\ast})-f_L(x,\theta_k^{L,\ast})\|
            +\|\partial_x g_{L,M}(x,\theta_k^{L,\ast})-\partial_x f_L(x,\theta_k^{L,\ast})\|\\
            &\qquad+\|\partial_\theta g_{L,M}(x,\theta_k^{L,\ast})-\partial_\theta f_L(x,\theta_k^{L,\ast})\|
            \le C_g(h-\delta)\le C_gh.
        \end{aligned}
    \end{equation}
    The consistent adjoint-state of the trained simple-continuation satisfies
    \begin{equation}\label{eq:adjoint_uniform_bounds}
        \|\rva_{\mathrm{simp}}^{L,\ast}\|_\infty+\left\|\dt\rva_{\mathrm{simp}}^{L,\ast}\right\|_\infty\le C_a.
    \end{equation}
\end{lemma}

\begin{proof}
    Let $B_1,L_1$ denote the uniform bounds and Lipschitz constants in Assumption \ref{assm:first_order}.
    For the loss $\ell$ defined in Section~\ref{sec:setup}, softmax cross-entropy has bounded first and second derivatives with respect to the logits. Together with the smoothness of the fixed normalization map $\mathrm{Norm}$, compactness of $K_x$, and the bound on $V_{\mathrm{de}}$ in Assumption~\ref{assm:bound}, the chain rule yields constants $C_\ell,L_\ell>0$, independent of $L$ and $z_0$, such that
    \begin{equation*}
        \|\partial_x\ell(x)\|\le C_\ell,\qquad
        \|\partial_x\ell(x)-\partial_x\ell(y)\|\le L_\ell\|x-y\|,
        \quad x,y\in K_x.
    \end{equation*}

    Fix $L$ and $k$. For $s\in[0,h]$, define
    \begin{equation*}
        \Phi_{L,s}(x,\theta):=\tilde{\mA}(x,\theta)
        +\tilde{\mF}\bigl(x+s\tilde{\mA}(x,\theta),\theta\bigr).
    \end{equation*}
    Thus $f_L=\Phi_{L,h}$ and $g_{L,M}=\Phi_{L,\delta}$.
    For $x\in K_x$, Assumption \ref{assm:rescale} gives
    \begin{equation*}
        \|x+s\tilde{\mA}(x,\theta_k^{L,\ast})\|\le R+M_A,
    \end{equation*}
    so every argument below lies in $K_A$.
    The chain rule gives
    \begin{align*}
        \partial_x\Phi_{L,s}(x,\theta)
        &=\partial_x\tilde{\mA}(x,\theta)
        +\partial_x\tilde{\mF}\bigl(x+s\tilde{\mA}(x,\theta),\theta\bigr)
        \bigl(I+s\partial_x\tilde{\mA}(x,\theta)\bigr),\\
        \partial_\theta\Phi_{L,s}(x,\theta)
        &=\partial_\theta\tilde{\mA}(x,\theta)
        +s\partial_x\tilde{\mF}\bigl(x+s\tilde{\mA}(x,\theta),\theta\bigr)
        \partial_\theta\tilde{\mA}(x,\theta)
        +\partial_\theta\tilde{\mF}\bigl(x+s\tilde{\mA}(x,\theta),\theta\bigr).
    \end{align*}
    Moreover, at $\theta=\theta_k^{L,\ast}$,
    \begin{equation*}
        \left\|x+s\tilde{\mA}(x,\theta_k^{L,\ast})
        -y-s\tilde{\mA}(y,\theta_k^{L,\ast})\right\|
        \le(1+B_1)\|x-y\|.
    \end{equation*}
    Assumptions \ref{assm:rescale} and \ref{assm:first_order}, applied to these identities, yield \eqref{eq:first_order_bounds} with a constant $C_f$ depending only on $M_A$, $M_F$, $B_1$, and $L_1$.

    For the field-consistency estimate, observe that
    \begin{equation*}
        \left\|x+\delta\tilde{\mA}(x,\theta_k^{L,\ast})
        -x-h\tilde{\mA}(x,\theta_k^{L,\ast})\right\|
        \le M_A(h-\delta).
    \end{equation*}
    Assumption \ref{assm:first_order} therefore gives
    \begin{equation*}
        \|g_{L,M}(x,\theta_k^{L,\ast})-f_L(x,\theta_k^{L,\ast})\|
        \le B_1M_A(h-\delta).
    \end{equation*}
    Given the structures of $f_L$ and $g_{L,M}$, subtracting the preceding chain-rule identities with $s=\delta$ and $s=h$ yields
    \begin{align*}
        \|\partial_x g_{L,M}(x,\theta_k^{L,\ast})-\partial_x f_L(x,\theta_k^{L,\ast})\|
        &\le \bigl[L_1M_A(1+B_1)+B_1^2\bigr](h-\delta),\\
        \|\partial_\theta g_{L,M}(x,\theta_k^{L,\ast})-\partial_\theta f_L(x,\theta_k^{L,\ast})\|
        &\le \bigl[B_1^2+L_1M_A(B_1+1)\bigr](h-\delta).
    \end{align*}
    Summing these three bounds proves \eqref{eq:first_order_field_consistency} for a depth- and growth-factor-independent $C_g$.

    Finally, the adjoint equation has the integral form
    \begin{equation*}
        \rva_{\mathrm{simp}}^{L,\ast}(t)=\partial_\rvx\ell\bigl(\rvx_{\mathrm{simp}}^{L,\ast}(1)\bigr)
        +\int_t^1\partial_\rvx f_L\bigl(\rvx_{\mathrm{simp}}^{L,\ast}(s),\vtheta_{\mathrm{simp}}^{L,\ast}(s)\bigr)^T\rva_{\mathrm{simp}}^{L,\ast}(s)\,\mathrm{d}s.
    \end{equation*}
    Its coefficient is bounded and measurable, so this linear terminal-value problem has a unique absolutely continuous solution. Backward Gronwall and \eqref{eq:adjoint} give
    \begin{equation*}
        \|\rva_{\mathrm{simp}}^{L,\ast}\|_\infty\le C_\ell e^{C_f},
        \qquad
        \left\|\dt\rva_{\mathrm{simp}}^{L,\ast}\right\|_\infty\le C_fC_\ell e^{C_f}.
    \end{equation*}
    Hence \eqref{eq:adjoint_uniform_bounds} holds with $C_a:=(1+C_f)C_\ell e^{C_f}$.
\end{proof}

\subsubsection*{Proof of Proposition \ref{prop:definedness}}\label{sec:proofs:definedness}

\begin{proposition}
    Under Assumptions \ref{assm:bound} and \ref{assm:rescale}, the simple-continuation $(\rvx_{\mathrm{simp}}^{L,\ast},\vtheta_{\mathrm{simp}}^{L,\ast})$ of the trained depth-$L$ model admits a unique consistent adjoint-state $\rva_{\mathrm{simp}}^{L,\ast}$.
\end{proposition}

\begin{proof}
    Define
    \begin{equation*}
        \gA(t):=\partial_\rvx f_L\bigl(\rvx_{\mathrm{simp}}^{L,\ast}(t),\vtheta_{\mathrm{simp}}^{L,\ast}(t)\bigr).
    \end{equation*}
    Lemma \ref{lem:continuous_traj} ensures that the state remains in $K_x$, and the control takes values in the finite trained parameter set.
    The smoothness of $f_L$ therefore makes $\gA$ bounded and measurable for each $L$, while the smoothness of $\ell$ makes its terminal derivative well defined.
    Hence the linear terminal-value problem
    \begin{equation*}
        \dt\rva_{\mathrm{simp}}^{L,\ast}(t)=-\gA(t)^T\rva_{\mathrm{simp}}^{L,\ast}(t),
        \qquad \rva_{\mathrm{simp}}^{L,\ast}(1)=\partial_\rvx\ell\bigl(\rvx_{\mathrm{simp}}^{L,\ast}(1)\bigr),
    \end{equation*}
    has a unique absolutely continuous solution by Carath\'eodory's existence theorem.
\end{proof}

\subsection{Backward Consistency}\label{sec:backward_consistency}
We first show that $\rva_{\mathrm{simp}}^{L,\ast}(\tau)$ is the sensitivity of the terminal loss relative to the state at time $\tau$.
\begin{lemma}\label{lem:loss_sensitivity}
    Let $(\rvx_{\mathrm{simp}}^{L,\ast},\vtheta_{\mathrm{simp}}^{L,\ast})$ be the simple-continuation of the trained depth-$L$ solution, and let $\rva_{\mathrm{simp}}^{L,\ast}$ be its consistent adjoint-state.
    Fix $\tau\in[0,1]$ and a state perturbation $\eta$ at time $\tau$.
    If $\zeta$ solves
    \begin{equation}\label{eq:adjoint_sensitivity}
        \dt\zeta(t)=\partial_\rvx f_L\bigl(\rvx_{\mathrm{simp}}^{L,\ast}(t),\vtheta_{\mathrm{simp}}^{L,\ast}(t)\bigr)\zeta(t),
        \qquad \zeta(\tau)=\eta,
    \end{equation}
    then
    \begin{equation*}
        \partial_{\rvx_{\mathrm{simp}}^{L,\ast}(\tau)}\bigl[\ell(\rvx_{\mathrm{simp}}^{L,\ast}(1))\bigr][\eta]
        =\langle\rva_{\mathrm{simp}}^{L,\ast}(\tau),\eta\rangle,
        \qquad\forall\xi\in\Xi.
    \end{equation*}
\end{lemma}

\begin{proof}
    Proposition \ref{prop:definedness} shows that the \eqref{eq:adjoint_sensitivity} is well-defined.
    Write
    \begin{equation*}
        \gA(t):=\partial_\rvx f_L\bigl(\rvx_{\mathrm{simp}}^{L,\ast}(t),\vtheta_{\mathrm{simp}}^{L,\ast}(t)\bigr).
    \end{equation*}
    For almost every $t\in[\tau,1]$, the adjoint and linearized state equations give
    \begin{align*}
        \dt\langle\rva_{\mathrm{simp}}^{L,\ast}(t),\zeta(t)\rangle
        &=\left\langle-\gA(t)^T\rva_{\mathrm{simp}}^{L,\ast}(t),\zeta(t)\right\rangle
        +\left\langle\rva_{\mathrm{simp}}^{L,\ast}(t),\gA(t)\zeta(t)\right\rangle\\
        &=0.
    \end{align*}
    Hence $\langle\rva_{\mathrm{simp}}^{L,\ast}(t),\zeta(t)\rangle$ is constant on $[\tau,1]$.
    Using \eqref{eq:terminal} and $\zeta(\tau)=\eta$ yields
    \begin{equation*}
        \partial_{\rvx_{\mathrm{simp}}^{L,\ast}(\tau)}\bigl[\ell(\rvx_{\mathrm{simp}}^{L,\ast}(1))\bigr][\eta]
        =\left\langle \partial_\rvx\ell\bigl(\rvx_{\mathrm{simp}}^{L,\ast}(1)\bigr),\zeta(1)\right\rangle
        =\langle\rva_{\mathrm{simp}}^{L,\ast}(\tau),\eta\rangle.
    \end{equation*}
\end{proof}

\begin{lemma}\label{lem:multipliers}
    Set $h=1/L$ and write the discrete Transformer dynamics equivalently as
    \begin{equation*}
        x_{k+1}^L=x_k^L+h f_L(x_k^L,\theta_k^L),
        \qquad k=0,\ldots,L-1.
    \end{equation*}
    Define the Lagrangian
    \begin{equation*}
        \mL(x,\theta,\lambda):=\E\bigg[\ell(x_L^L)+\sum_{k=0}^{L-1}(\lambda^L_{k+1})^T\left(x_k^L+h f_L(x_k^L,\theta_k^L)-x_{k+1}^L\right)\bigg].
    \end{equation*}
    The Lagrange multipliers of these constraints satisfy the following backward recursion for all $\xi\in\Xi$:
    \begin{align*}
        \lambda_L^L&=\partial_{x_L^L}\ell(x_L^L),\\
        \lambda_k^L&=\lambda_{k+1}^L
        +h\partial_x f_L(x_k^L,\theta_k^L)^T\lambda_{k+1}^L,
        \qquad k=L-1,\ldots,0.
    \end{align*}
    For every $\xi\in\Xi$, they coincide with the discrete loss sensitivities,
    \begin{equation*}
        \lambda_k^L=\partial_{x_k^L}\ell(x_L^L),
        \qquad k=1,\ldots,L.
    \end{equation*}
\end{lemma}

\begin{proof}
    Stationarity of the Lagrangian with respect to the states gives the terminal identity and the backward multiplier recursion.
    The well-definedness of the corresponding KKT system has been proved by \citet{liu2023inexact,wang2025augmented,jin2025nonconvex}.
    If $\lambda_{k+1}^L=\partial_{x_{k+1}^L}\ell(x_L^L)$, the chain rule and the forward update imply
    \begin{align*}
        \partial_{x_k^L}\ell(x_L^L)
        &=\left(I+h\partial_x f_L(x_k^L,\theta_k^L)\right)^T\lambda_{k+1}^L\\
        &=\lambda_{k+1}^L+h\partial_x f_L(x_k^L,\theta_k^L)^T\lambda_{k+1}^L
        =\lambda_k^L.
    \end{align*}
    Backward induction proves the sensitivity formula.
    Differentiating the same update with respect to $\theta_k^L$ gives
    \begin{equation*}
        \partial_{\theta_k^L}\ell(x_L^L)
        =h\partial_\theta f_L(x_k^L,\theta_k^L)^T\lambda_{k+1}^L.
    \end{equation*}
    Thus
    \begin{equation*}
        \frac{1}{h}\frac{\partial}{\partial\theta_k^L}\E[\ell(x_L^L)]
        =\E\left[\partial_\theta f_L(x_k^L,\theta_k^L)^T\lambda_{k+1}^L\right].
    \end{equation*}
\end{proof}

\subsubsection*{Proof of Proposition \ref{prop:simplectic_discretization}}\label{sec:proofs:simplectic_discretization}

\begin{proposition}
    Under Assumptions \ref{assm:bound}--\ref{assm:first_order}, the Lagrange multipliers $\{\lambda_k^{L,\ast}\}_{k=0}^L$ implicitly generated by backpropagation at the trained depth-$L$ model, together with the hidden-states $\{x_k^{L,\ast}\}_{k=0}^L$, form a symplectic discretization of \eqref{eq:adjoint} and \eqref{eq:dynamic}.
    Moreover,
    \begin{equation*}
        \max_{0\le k\le L}\|\lambda_k^{L,\ast}-\rva_{\mathrm{simp}}^{L,\ast}(kh)\|=\gO(L^{-1}), \quad\forall\xi\in\Xi.
    \end{equation*}
\end{proposition}

\begin{proof}
    For a fixed trained layer parameter $\theta_k^{L,\ast}$, introduce the generating function
    \begin{equation*}
        S_k(x,\lambda):=\lambda^T\bigl(x+h f_L(x,\theta_k^{L,\ast})\bigr).
    \end{equation*}
    Its recursions hold for all $\xi\in\Xi$:
    \begin{align*}
        x_{k+1}^{L,\ast}&=\partial_\lambda S_k(x_k^{L,\ast},\lambda_{k+1}^L)
        =x_k^{L,\ast}+h f_L(x_k^{L,\ast},\theta_k^{L,\ast}),\\
        \lambda_k^L&=\partial_x S_k(x_k^{L,\ast},\lambda_{k+1}^L)
        =\lambda_{k+1}^L+h\partial_x f_L(x_k^{L,\ast},\theta_k^{L,\ast})^T\lambda_{k+1}^L.
    \end{align*}
    Lemma \ref{lem:multipliers} identifies the second relation with ordinary backpropagation.
    The pair of relations is precisely the symplectic-Euler scheme for the state--adjoint system.

    We next establish the consistency estimate.
    Set $t_k:=kh$ and define $e_k^x:=\|x_k^{L,\ast}-\rvx_{\mathrm{simp}}^{L,\ast}(t_k)\|$.
    On $[kh,(k+1)h]$, the control is constant. By \eqref{eq:first_order_bounds},
    \begin{equation*}
        \left\|\rvx_{\mathrm{simp}}^{L,\ast}(t_{k+1})-\rvx_{\mathrm{simp}}^{L,\ast}(t_k)
        -hf_L(\rvx_{\mathrm{simp}}^{L,\ast}(t_k),\theta_k^{L,\ast})\right\|
        \le\frac{C_f^2}{2}h^2.
    \end{equation*}
    Therefore
    \begin{equation*}
        e_{k+1}^x\le(1+hC_f)e_k^x+\frac{C_f^2}{2}h^2,
        \qquad e_0^x=0.
    \end{equation*}
    Discrete Gronwall yields
    \begin{equation}\label{eq:coarse_state_error}
        \max_{0\le k\le L}e_k^x\le C_{\mathrm{state}}h,
        \qquad C_{\mathrm{state}}:=\frac{C_f^2}{2}e^{C_f}.
    \end{equation}

    On the common compact state set, let $L_\ell$ be a Lipschitz constant of $\partial_\rvx\ell$, and set $e_k^a:=\|\lambda_k^L-\rva_{\mathrm{simp}}^{L,\ast}(t_k)\|$.
    The terminal discrepancy satisfies
    \begin{equation*}
        e_L^a\le L_\ell C_{\mathrm{state}}h.
    \end{equation*}
    Integrating \eqref{eq:adjoint} backward over $[kh,(k+1)h]$ and comparing it with the multiplier recursion gives
    \begin{equation*}
        e_k^a\le(1+hC_f)e_{k+1}^a+C_{\mathrm{adj}}h^2,
    \end{equation*}
    where, using \eqref{eq:first_order_bounds}, \eqref{eq:adjoint_uniform_bounds}, and \eqref{eq:coarse_state_error}, one may take
    \begin{equation*}
        C_{\mathrm{adj}}:=C_fC_a(C_{\mathrm{state}}+C_f+1).
    \end{equation*}
    Here $C_fC_a(C_{\mathrm{state}}+C_f)h^2$ controls the change in $\partial_\rvx f_L$ caused by the state discretization and the within-step state variation, while $C_fC_ah^2$ controls the within-step adjoint variation.
    Backward discrete Gronwall now gives
    \begin{equation*}
        \max_{0\le k\le L}e_k^a
        \le e^{C_f}\bigl(L_\ell C_{\mathrm{state}}+C_{\mathrm{adj}}\bigr)h=:C_\lambda h.
    \end{equation*}
    The constants $C_{\mathrm{state}}$, $C_{\mathrm{adj}}$, and $C_\lambda$ are independent of $L$, $k$, and $\xi$, proving the proposition.
\end{proof}

\subsubsection*{Proof of Theorem \ref{thm:descent_criterion}}\label{sec:proofs:descent_criterion}

\begin{theorem}
    Suppose Assumptions \ref{assm:bound}--\ref{assm:first_order} hold.
    Consider the $ML$-layer scaled-stacking up-scaling of a trained depth-$L$ model.
    Initialize $\theta_j^{L,M}=\theta_{\pi_M(j)}^{L,\ast}$ and denote the corresponding Lagrange multipliers by $\{\lambda^{L,M}_j\}_{j=0}^{ML}$.
    Then
    \begin{align*}
        \sup_{M\in\sN_{+}}\max_{0\le j\le ML}&
        \|\lambda^{L,M}_j-\rva_{\mathrm{simp}}^{L,\ast}(j\delta)\|=\gO(L^{-1}),\qquad\forall\xi\in\Xi,\\
        \sup_{M\in\sN_{+}}\max_{0\le j<ML}&
        \left\|
        \frac{1}{\delta}\frac{\partial}{\partial\theta_j^{L,M}}\E[\ell(x_{ML}^{L,M})]
        -\frac{1}{h}\frac{\partial}{\partial\theta_{\pi_M(j)}^L}\E[\ell(x^{L,\ast}_L)]
        \right\|=\gO(L^{-1}).
    \end{align*}
    For base-model directions $v_k^L$, define their refinement by $v_j^{L,M}:=v_{\pi_M(j)}^L$.
    Then
    \begin{equation*}
        \sup_{M\in\sN_{+}}\Bigg|\sum_{j=0}^{ML-1}\left\langle
        \frac{\partial}{\partial\theta_j^{L,M}}\E[\ell(x_{ML}^{L,M})],v_j^{L,M}\right\rangle
        -\sum_{k=0}^{L-1}\left\langle
        \frac{\partial}{\partial\theta_k^L}\E[\ell(x_L^{L,\ast})],v_k^L\right\rangle
        \Bigg|=\gO(L^{-1})\sum_{k=0}^{L-1}h\|v_k^L\|.
    \end{equation*}
\end{theorem}

\begin{proof}
    Fix $L\ge2$ and $M\ge1$, and set $h:=1/L$, $\delta:=h/M$, and $t_j:=j\delta$.
    For $j=0,\ldots,ML-1$, write $k:=\pi_M(j)$. At the copied initialization,
    \begin{equation}\label{eq:fine_state_update}
        x_{j+1}^{L,M}=x_j^{L,M}+\delta g_{L,M}(x_j^{L,M},\theta_k^{L,\ast}),
        \qquad \theta_j^{L,M}=\theta_k^{L,\ast}.
    \end{equation}
    Assumptions \ref{assm:bound} and \ref{assm:rescale} keep the continuous, coarse-grid, ideal-refinement, and scaled-stacking states in the common compact set $K_x$; see Lemmas \ref{lem:lipschitz} and \ref{lem:continuous_traj} and the proof of Theorem \ref{thm:scaled_stacking}. Hence Lemma \ref{lem:first_order_bounds} applies throughout, with constants independent of $L$, $M$, $j$, and $\xi$.

    \paragraph{Fine-grid state consistency.}
    Let $y_j^{L,M}$ be the ideal Euler refinement driven by $f_L$, with $y_0^{L,M}=x_0^{L,M}=\rvx_{\mathrm{simp}}^{L,\ast}(0)$.
    Using \eqref{eq:first_order_field_consistency} gives $\|\partial_\rvx g_{L,M}\|\le C_f+C_g$. Hence $d_j:=\|x_j^{L,M}-y_j^{L,M}\|$ satisfies
    \begin{equation*}
        d_{j+1}\le\bigl(1+\delta(C_f+C_g)\bigr)d_j+\delta C_g(h-\delta),
        \qquad d_0=0.
    \end{equation*}
    Consequently, the Gronwall's inequality gives
    \begin{equation*}
        \max_{0\le j\le ML}d_j\le C_{\mathrm{bias}}(h-\delta),
        \qquad C_{\mathrm{bias}}:=C_g e^{C_f+C_g}.
    \end{equation*}
    The ordinary Euler error $r_j:=\|y_j^{L,M}-\rvx_{\mathrm{simp}}^{L,\ast}(t_j)\|$ obeys
    \begin{equation*}
        r_{j+1}\le(1+\delta C_f)r_j+\frac{C_f^2}{2}\delta^2,
        \qquad r_0=0,
    \end{equation*}
    and therefore
    \begin{equation*}
        \max_{0\le j\le ML}r_j\le C_{\mathrm{Euler}}\delta,
        \qquad C_{\mathrm{Euler}}:=\frac{C_f^2}{2}e^{C_f}.
    \end{equation*}
    Since $(h-\delta)+\delta=h$, these estimates give
    \begin{equation}\label{eq:fine_state_error}
        \max_{0\le j\le ML}\|x_j^{L,M}-\rvx_{\mathrm{simp}}^{L,\ast}(t_j)\|
        \le C_{\mathrm{fine}}h,
        \qquad C_{\mathrm{fine}}:=\max\{C_{\mathrm{bias}},C_{\mathrm{Euler}}\}.
    \end{equation}
    Thus the two-stage bias is controlled by $h-\delta$, whereas the Euler discretization error is controlled by $\delta$; their sum is uniformly $\gO(h)$.

    \paragraph{Fine-grid adjoint consistency.}
    Applying the same chain-rule calculation as in Lemma \ref{lem:multipliers} to \eqref{eq:fine_state_update} gives
    \begin{equation}\label{eq:fine_multiplier_recursion}
        \lambda^{L,M}_{ML}=\partial_\rvx\ell(x_{ML}^{L,M}),\qquad
        \lambda^{L,M}_j=\lambda^{L,M}_{j+1}+\delta\partial_\rvx g_{L,M}(x_j^{L,M},\theta_k^{L,\ast})^T\lambda^{L,M}_{j+1}.
    \end{equation}
    Set $e_j^a:=\|\lambda^{L,M}_j-\rva_{\mathrm{simp}}^{L,\ast}(t_j)\|$. The bounds in \eqref{eq:first_order_bounds}, \eqref{eq:first_order_field_consistency}, and \eqref{eq:fine_state_error} give
    \begin{equation*}
        \left\|\partial_x g_{L,M}(x_j^{L,M},\theta_k^{L,\ast})
        -\partial_\rvx f_L(\rvx_{\mathrm{simp}}^{L,\ast}(t_j),\theta_k^{L,\ast})\right\|
        \le C_{\mathrm{jac}}h,
        \qquad C_{\mathrm{jac}}:=C_g+C_fC_{\mathrm{fine}}.
    \end{equation*}
    Let $L_\ell$ again denote a Lipschitz constant of $\partial_x\ell$ on the compact state set. The terminal error satisfies $e_{ML}^a\le L_\ell C_{\mathrm{fine}}h$.
    Comparing \eqref{eq:fine_multiplier_recursion} with the integral form of \eqref{eq:adjoint} on $[t_j,t_{j+1}]$ gives
    \begin{equation*}
        e_j^a\le\bigl(1+\delta(C_f+C_g)\bigr)e_{j+1}^a
        +\delta C_{\mathrm{jac}}C_ah+C_{\mathrm{quad}}\delta^2,
    \end{equation*}
    where $C_{\mathrm{quad}}:=C_a(C_f^2/2+C_f)$ controls the within-subinterval variation of the continuous state and adjoint. Backward discrete Gronwall, together with $ML\delta=1$ and $\delta\le h$, yields
    \begin{equation}\label{eq:fine_adjoint_error}
        \max_{0\le j\le ML}e_j^a\le C_{\lambda,\mathrm{fine}} h,
        \qquad C_{\lambda,\mathrm{fine}}:=e^{C_f+C_g}\bigl(L_\ell C_{\mathrm{fine}}+C_{\mathrm{jac}}C_a+C_{\mathrm{quad}}\bigr).
    \end{equation}

    \paragraph{Normalized-gradient consistency.}
    Applying the same chain-rule calculation to the coarse and fine updates gives the exact identities
    \begin{align*}
        \frac{1}{\delta}\frac{\partial}{\partial\theta_j^{L,M}}\E[\ell(x_{ML}^{L,M})]
        &=\E\left[\partial_\theta g_{L,M}(x_j^{L,M},\theta_k^{L,\ast})^T\lambda^{L,M}_{j+1}\right],\\
        \frac{1}{h}\frac{\partial}{\partial\theta_k^L}\E[\ell(x_L^{L,\ast})]
        &=\E\left[\partial_\theta f_L(x_k^{L,\ast},\theta_k^{L,\ast})^T\lambda_{k+1}^L\right].
    \end{align*}
    The first-order bounds and the coarse and fine state estimates imply
    \begin{equation*}
        \|\partial_\theta g_{L,M}(x_j^{L,M},\theta_k^{L,\ast})-\partial_\theta f_L(x_k^{L,\ast},\theta_k^{L,\ast})\|
        \le C_{par}h,
    \end{equation*}
    where $C_{par}:=C_g+C_f(C_{\mathrm{fine}}+C_f+C_{\mathrm{state}})$. Indeed, insert the continuous states at $t_j$ and $kh$ and use $0\le t_j-kh<h$.
    Similarly, \eqref{eq:fine_adjoint_error}, Proposition \ref{prop:simplectic_discretization}, and \eqref{eq:adjoint_uniform_bounds} give
    \begin{equation*}
        \|\lambda^{L,M}_{j+1}-\lambda_{k+1}^L\|\le(C_{\lambda,\mathrm{fine}}+C_a+C_\lambda)h.
    \end{equation*}
    Since $\|\partial_\theta f_L\|\le C_f$ and $\|\lambda^{L,M}_{j+1}\|\le C_a+C_{\lambda,\mathrm{fine}}$, the two exact identities yield
    \begin{equation}\label{eq:normalized_gradient_consistency}
        \left\|
        \frac{1}{\delta}\frac{\partial}{\partial\theta_j^{L,M}}\E[\ell(x_{ML}^{L,M})]
        -\frac{1}{h}\frac{\partial}{\partial\theta_k^L}\E[\ell(x_L^{L,\ast})]
        \right\|\le C_{\mathrm{grad}}h,
    \end{equation}
    where $C_{\mathrm{grad}}:=C_{par}(C_a+C_{\lambda,\mathrm{fine}})+C_f(C_{\lambda,\mathrm{fine}}+C_a+C_\lambda)$ is independent of $M$.

    \paragraph{Loss differentials and descent.}
    Pairing \eqref{eq:normalized_gradient_consistency} with $v_j^{L,M}=v_{\pi_M(j)}^L$ and using $M\delta=h$ yields
    \begin{equation*}
        \left|\sum_{j=0}^{ML-1}\left\langle
        \frac{\partial}{\partial\theta_j^{L,M}}\E[\ell(x_{ML}^{L,M})],v_j^{L,M}\right\rangle
        -\sum_{k=0}^{L-1}\left\langle
        \frac{\partial}{\partial\theta_k^L}\E[\ell(x_L^{L,\ast})],v_k^L\right\rangle\right|
        \le C_{\mathrm{grad}}h\sum_{k=0}^{L-1}h\|v_k^L\|.
    \end{equation*}
    The right-hand side is independent of $M$, proving the stated differential estimate. In particular, a negative coarse directional derivative remains negative after refinement whenever its magnitude exceeds this error.
\end{proof}

\newpage

\section{Experiments}\label{sec:exp_details}

\subsection{Depth Up-Scaling Diagrams}

\begin{figure}[htbp]
    \centering
    \includegraphics[width=0.95\textwidth]{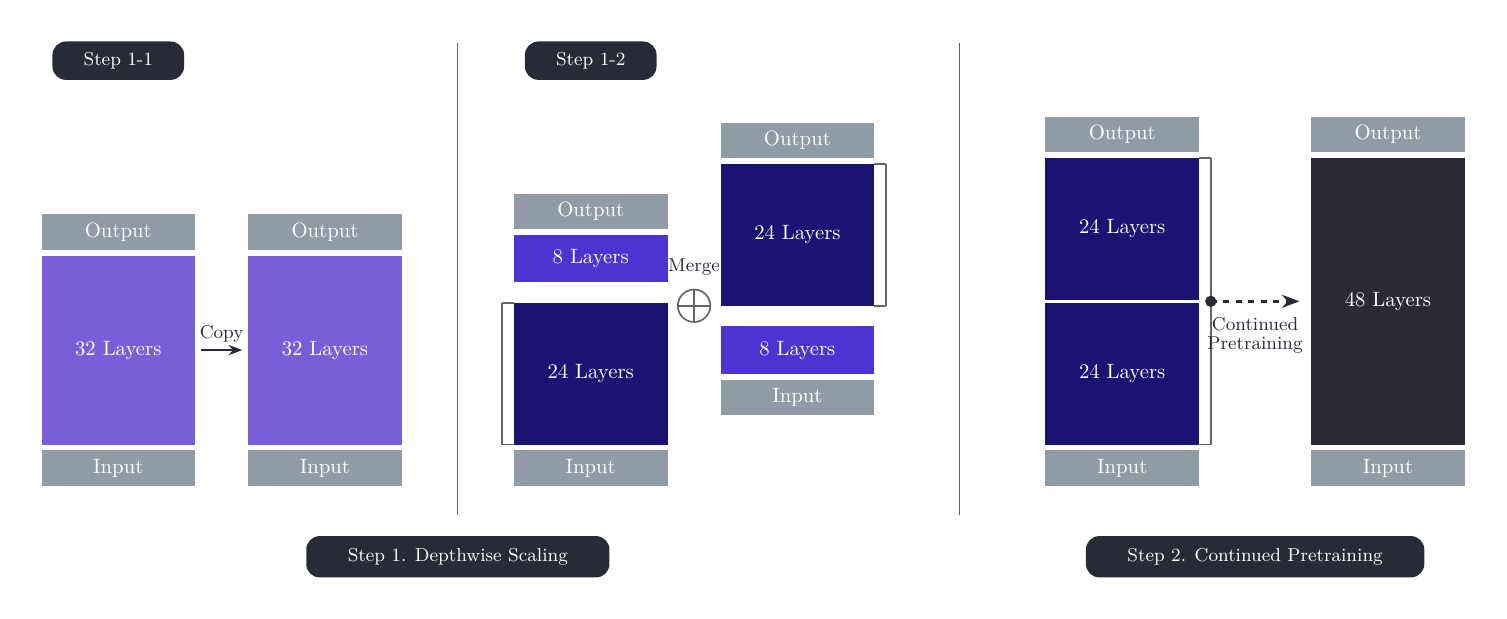}
    \caption{Layer concatenation. \citet{kim2024solar} drop prefix and suffix blocks from the base model, while \citet{du2024stacking} select full blocks of the base model (i.e., all 32 layers in the diagram). The selected blocks are then duplicated and concatenated to form the deeper initialization.}
    \label{fig:concatenation}
\end{figure}

\begin{figure}[htbp]
    \centering
    \includegraphics[width=0.95\textwidth]{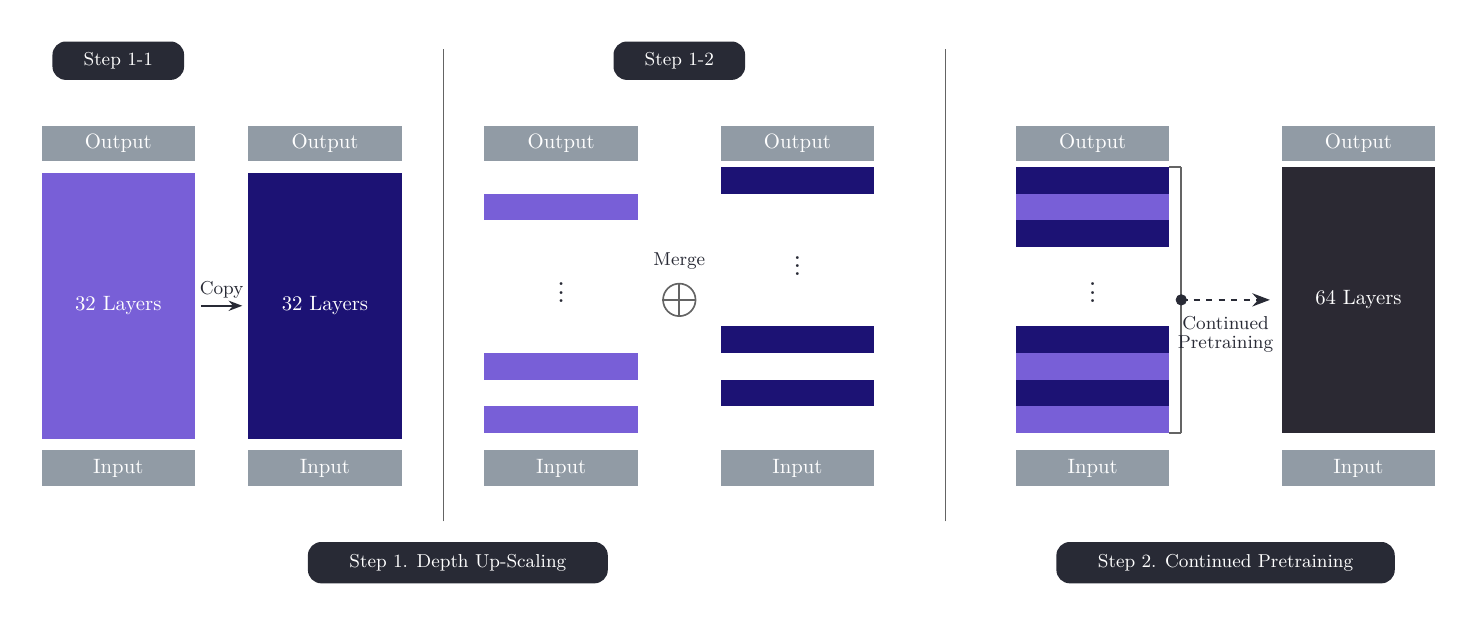}
    \caption{Layer stacking \citep{du2024stacking}. Each block is duplicated in place, preserving layer order while increasing the number of depth steps.}
    \label{fig:stacking}
\end{figure}

\subsection{Model Architectures}

\begin{xltabular}{\textwidth}{
    >{\hsize=0.3\hsize\centering\arraybackslash}X
    >{\hsize=0.2\hsize\centering\arraybackslash}X
    >{\hsize=0.25\hsize\centering\arraybackslash}X
    >{\hsize=0.25\hsize\centering\arraybackslash}X
}
\caption{Architectures of the evaluated Qwen3 models.}
\label{tab:qwen3} \\
\toprule
Model & Layers & Heads (Q / KV) & Architecture \\
\midrule
\endfirsthead

\toprule
Model & Layers & Heads (Q / KV) & Architecture \\
\midrule
\endhead

\bottomrule
\endfoot

\bottomrule
\endlastfoot

Qwen3-0.6B & 28 & (GQA) 16 / 8 & Dense \\
Qwen3-1.7B & 28 & (GQA) 16 / 8 & Dense \\
Qwen3-4B & 36 & (GQA) 32 / 8 & Dense \\
Qwen3-8B & 36 & (GQA) 32 / 8 & Dense \\
Qwen3-14B & 40 & (GQA) 40 / 8 & Dense \\
Qwen3-32B & 64 & (GQA) 64 / 8 & Dense \\
Qwen3-30B-A3B & 48 & (GQA) 32 / 4 & MoE \\
\end{xltabular}

\subsection{Experimental Setup}\label{sec:experiment_settings}


\paragraph{Implementation of scaled stacking.}
During continual training, we implement scaled stacking by applying a $1/M$ gate to each MHA and FFN residual mapping.
After continual training or for inference and immediate evaluation, these gates can be folded into the MHA output matrices $W_i^O$ and the FFN down-projection matrix $W^{\mathrm{down}}$:
\begin{equation}\label{eq:scaled}
    \mA_M(x):=\sum_{i=1}^{m}\mathrm{Attn}(\mathrm{Norm}(x))\left(\frac{1}{M}W^O_i\right),\quad
    \mF_M(x):=\sigma(\mathrm{Norm}(x))\left(\frac{1}{M}W^{\mathrm{down}}\right).
\end{equation}
This implementation preserves the standard serial block interface and KV-cache structure.

\subsubsection*{Post-Growth Performance}

\paragraph{Models and benchmarks.}
We evaluate dense Qwen3 checkpoints from 0.6B to 32B parameters and the Qwen3-30B-A3B mixture-of-experts model; their architectures are listed in Table~\ref{tab:qwen3}.
Evaluation uses \texttt{lm-evaluation-harness} \citep{eval-harness} on ARC \citep{Clark2018ThinkYH}, GLUE \citep{wang2018glue}, GPQA \citep{reingpqa}, HellaSwag \citep{zellers2019hellaswag}, IFEval \citep{zhou2023instruction}, Lambada \citep{paperno2016lambada}, MGSM \citep{cobbe2021training,shilanguage}, MMLU \citep{hendryckstest2021,hendrycks2021ethics}, Pile 10K \citep{gao2020pile}, TruthfulQA \citep{lin2022truthfulqa}, and WikiText-2 \citep{merity2017pointer}.
We group Knowledge \& Commonsense (K\&C) and Language Modeling (LM) as basic abilities, and Generative Answering (GA) and Language Alignment (LA) as advanced abilities.
\begin{xltabular}{\textwidth}{
    >{\hsize=0.5\hsize\centering\arraybackslash}X
    >{\hsize=0.5\hsize\centering\arraybackslash}X
    >{\hsize=1.5\hsize\centering\arraybackslash}X
}
\caption{Benchmark groups used for immediate post-growth evaluation.}
\label{tab:bench} \\
\toprule
Group & Abilities & Benchmarks \\
\midrule
\endfirsthead

\toprule
Group & Abilities & Benchmarks \\
\midrule
\endhead

\bottomrule
\endfoot

\multirow{2}{*}{Basic} & K\&C (ACC $\uparrow$) & ARC-C, ARC-E, HellaSwag, MMLU \\
& LM (PPL $\downarrow$) & Lambada, Pile 10K, WikiText-2 \\
\midrule
\multirow{2}{*}{Advanced} & GA (EM $\uparrow$) & GPQA, IFEval, Lambada, MGSM, TruthfulQA \\
& LA (ACC $\uparrow$) & GLUE, IFEval, TruthfulQA \\

\bottomrule
\endlastfoot
\end{xltabular}

\paragraph{Benchmark metrics.}
The tasks share three metrics: accuracy ($acc\_norm$), flexible-extraction exact match ($exact\_match$-$flexible\_extract$), and word-level perplexity ($word\_perplexity$).
We normalize each score by that of the corresponding base model.
If $\gM_{\mathrm{new}}$ is up-scaled from $\gM_{\mathrm{old}}$, the normalized score is
\begin{equation*}
    \gS(\gM_{\mathrm{new}}) := \frac{\mathrm{Score}(\gM_{\mathrm{new}})}{\mathrm{Score}(\gM_{\mathrm{old}})}.
\end{equation*}
For multiple-choice tasks, let $b$ denote random-guess accuracy; for example, $b=0.25$ for four choices.
To prevent chance-level predictions from appearing to preserve nontrivial capability, we subtract this baseline before normalization:
\begin{equation*}
    \gS(\gM_{\mathrm{new}}) := \frac{\max\{\mathrm{Score}(\gM_{\mathrm{new}}) - b, 0\}}{\mathrm{Score}(\gM_{\mathrm{old}}) - b}.
\end{equation*}

For accuracy and exact match, a normalized score of $1$ (reported as $100\%$ in figures) denotes base-model performance; for perplexity, a ratio of $1$ denotes the same reference level and lower is better.

\paragraph{Evaluation protocol.}
We use 5-shot evaluation for ARC-C, ARC-E, GLUE, GPQA, HellaSwag, MGSM, and MMLU, and 0-shot evaluation for the remaining tasks.
For GPQA, we evaluate the generative-answering and chain-of-thought settings on the Diamond, Extended, and Main subsets.
Lambada and MGSM contain multilingual subtasks; we report their averages.
=The Qwen3 base models are downloaded without modification from the Qwen collection\footnote{\url{https://huggingface.co/collections/Qwen/qwen3}} on Hugging Face and evaluated in the default BF16 precision.

\subsubsection*{Continual Training}

We train decoder-only GPT-2 models on OpenWebText with a context length of 1024 and evaluate post-growth training under AdamW and Muon.
For each target configuration, all compared growth rules start from the same base checkpoint and use the same post-growth token budget.
We report training and validation loss, and token accuracy against the number of tokens processed after expansion.
Table~\ref{tab:hyper} summarizes the configurations recorded for the base and progressive stages.
The 50.4M, 256-layer model is grown from the 12.6M checkpoint with $M=4$, whereas the 50.4M, 64-layer model is trained as the base checkpoint for the 100.8M target.

\begin{xltabular}{\textwidth}{
    >{\hsize=0.1\hsize\centering\arraybackslash}X
    >{\hsize=0.1\hsize\centering\arraybackslash}X
    >{\hsize=0.1\hsize\centering\arraybackslash}X
    >{\hsize=0.1\hsize\centering\arraybackslash}X
    >{\hsize=0.1\hsize\centering\arraybackslash}X
    >{\hsize=0.1\hsize\centering\arraybackslash}X
    >{\hsize=0.15\hsize\centering\arraybackslash}X
    >{\hsize=0.1\hsize\centering\arraybackslash}X
    >{\hsize=0.1\hsize\centering\arraybackslash}X
}
\caption{Recorded configurations for base-model and post-growth training.}
\label{tab:hyper} \\
\toprule
Size & Context & Heads & Base & Layers & Batch & Schedule & Warmup & Tokens \\
\midrule
\endfirsthead

\toprule
Size & Context & Heads & Base & Layers & Batch & Schedule & Warmup & Tokens \\
\midrule
\endhead

\bottomrule
\endfoot

\bottomrule
\endlastfoot

12.6M & 1024 & 8 & - & 64 & 1M & cosine & 100 & 0.2B \\
50.4M & 1024 & 8 & - & 64 & 1M & cosine & 100 & 0.8B \\
453.2M & 1024 & 8 & - & 256 & 1M & cosine & 400 & 1.6B \\
25.2M & 1024 & 8 & 12.6M & 128 & 1M & cosine & 0 & 2B \\
50.4M & 1024 & 8 & 12.6M & 256 & 1M & cosine & 0 & 3B \\
100.8M & 1024 & 8 & 50.4M & 128 & 1M & cosine & 0 & 3B \\
0.9B & 1024 & 8 & 453.2M & 512 & 1M & cosine & 0 & 10B \\
\end{xltabular}

For all models, dropout and bias are disabled.
For each training run, we use a learning rate ranging from $6e-5$ to $6e-4$.
The warmup schedule is linear.
For AdamW, we set $\beta_1=0.9$ and $\beta_2=0.95$; for Muon, the number of Newton-Schulz steps is $5$, the momentum is $\beta=0.95$, and Nesterov is enabled.
For both optimizers, we use weight decay $\lambda=0.1$ and clip the gradient norm to $1.0$.
The growth-timing is selected randomly without manual tuning.

\subsection{Empirical Diagnostic for Residual Scaling}\label{subsec:parallel}

\blue{Assumption~\ref{assm:rescale} controls the residual mappings across model depth.
\citet{chang2018multi} report that average residual $\normltwo$-norms decrease with depth in ResNets trained on CIFAR-10 and CIFAR-100.
We examine this behavior in serial Transformers and test its predicted consequences for depth up-scaling.
}

\subsubsection*{\blue{Empirical Diagnostics on Toy Models}}

\blue{
We train five GPT-2 models on OpenWebText with depths $L\in\{16,32,48,64,80\}$ and fixed hidden dimension $d=128$.
All models use eight attention heads, a context length of 1024, and batches of 1M tokens.
We use AdamW with learning rates from $6\times10^{-5}$ to $6\times10^{-4}$.
Each run uses a cosine learning-rate schedule with 200 linear warmup steps.
Table~\ref{tab:toy} lists the configurations.
The training token budget increases from 3B to 9B with depth.
}
\begin{xltabular}{\textwidth}{
    >{\hsize=0.1\hsize\centering\arraybackslash}X
    >{\hsize=0.1\hsize\centering\arraybackslash}X
    >{\hsize=0.1\hsize\centering\arraybackslash}X
    >{\hsize=0.1\hsize\centering\arraybackslash}X
    >{\hsize=0.1\hsize\centering\arraybackslash}X
    >{\hsize=0.11\hsize\centering\arraybackslash}X
    >{\hsize=0.14\hsize\centering\arraybackslash}X
    >{\hsize=0.1\hsize\centering\arraybackslash}X
}
\caption{Training configurations for GPT-2 models with fixed width and varying depth.}
\label{tab:toy} \\
\toprule
Layers & Context & Heads & Width & Batch & Schedule & Warmup & Tokens \\
\midrule
\endfirsthead
\toprule
Layers & Context & Heads & Width & Batch & Schedule & Warmup & Tokens \\
\midrule
\endhead
\bottomrule
\endfoot
\bottomrule
\endlastfoot
16 & 1024 & 8 & 128 & 1M & cosine & 200 & 3B \\
32 & 1024 & 8 & 128 & 1M & cosine & 200 & 4.5B \\
48 & 1024 & 8 & 128 & 1M & cosine & 200 & 6B \\
64 & 1024 & 8 & 128 & 1M & cosine & 200 & 7.5B \\
80 & 1024 & 8 & 128 & 1M & cosine & 200 & 9B \\
\end{xltabular}

\begin{figure}[htbp]
    \centering
    \subfigure[Transformer residual.]{
        \includegraphics[width=0.31\textwidth]{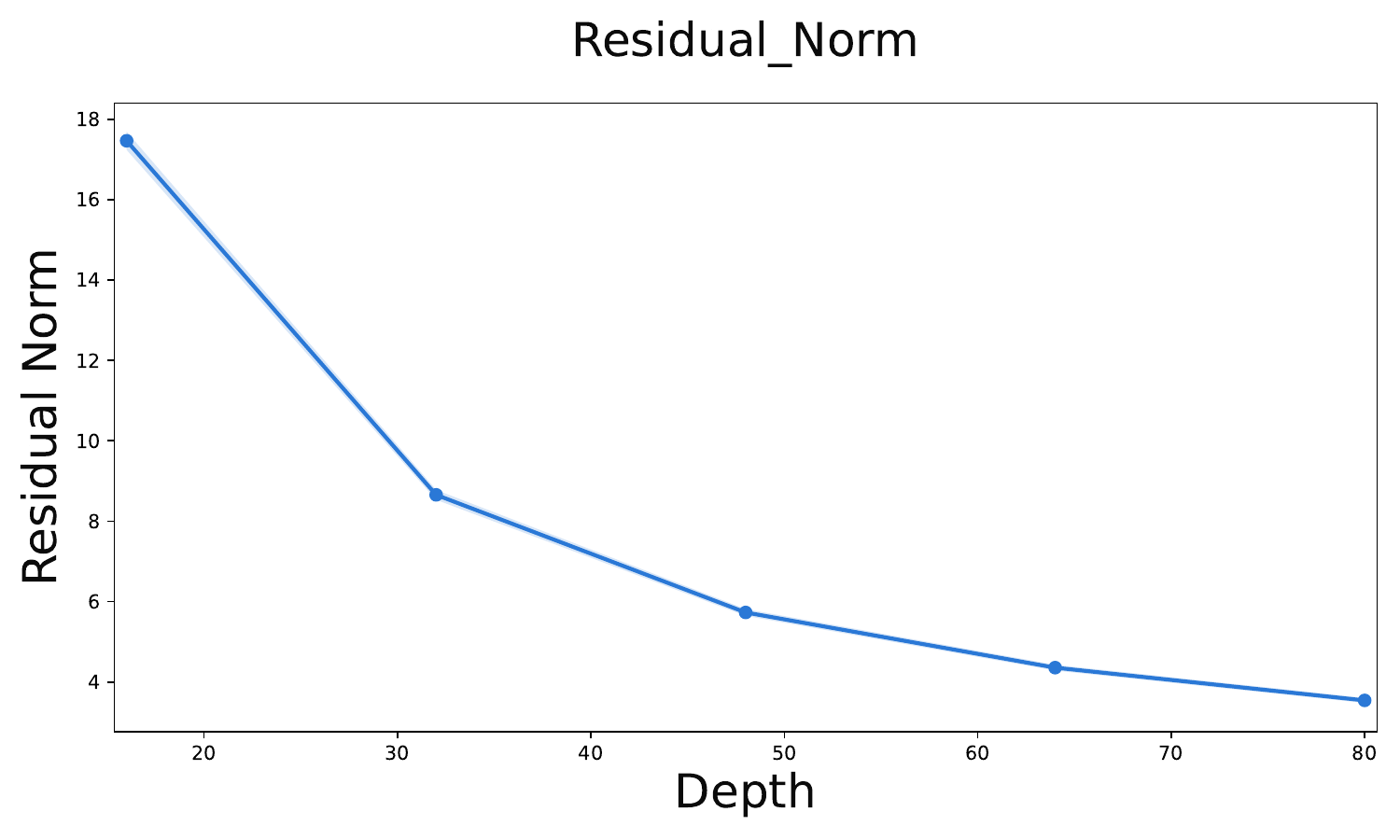}
        \label{fig:transformer_res}
    }
    \subfigure[MHA residual.]{
        \includegraphics[width=0.31\textwidth]{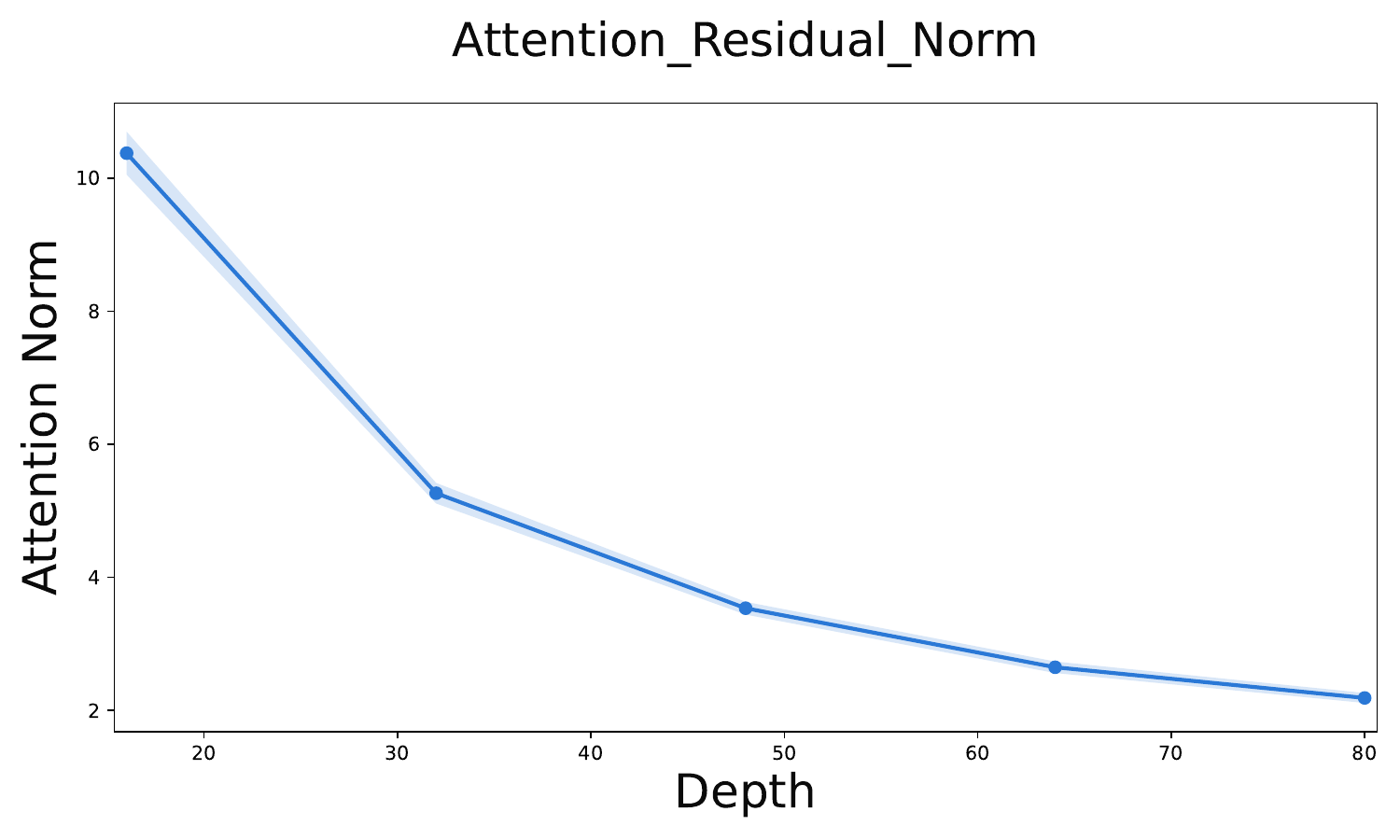}
        \label{fig:attn_res}
    }
    \subfigure[FFN residual.]{
        \includegraphics[width=0.31\textwidth]{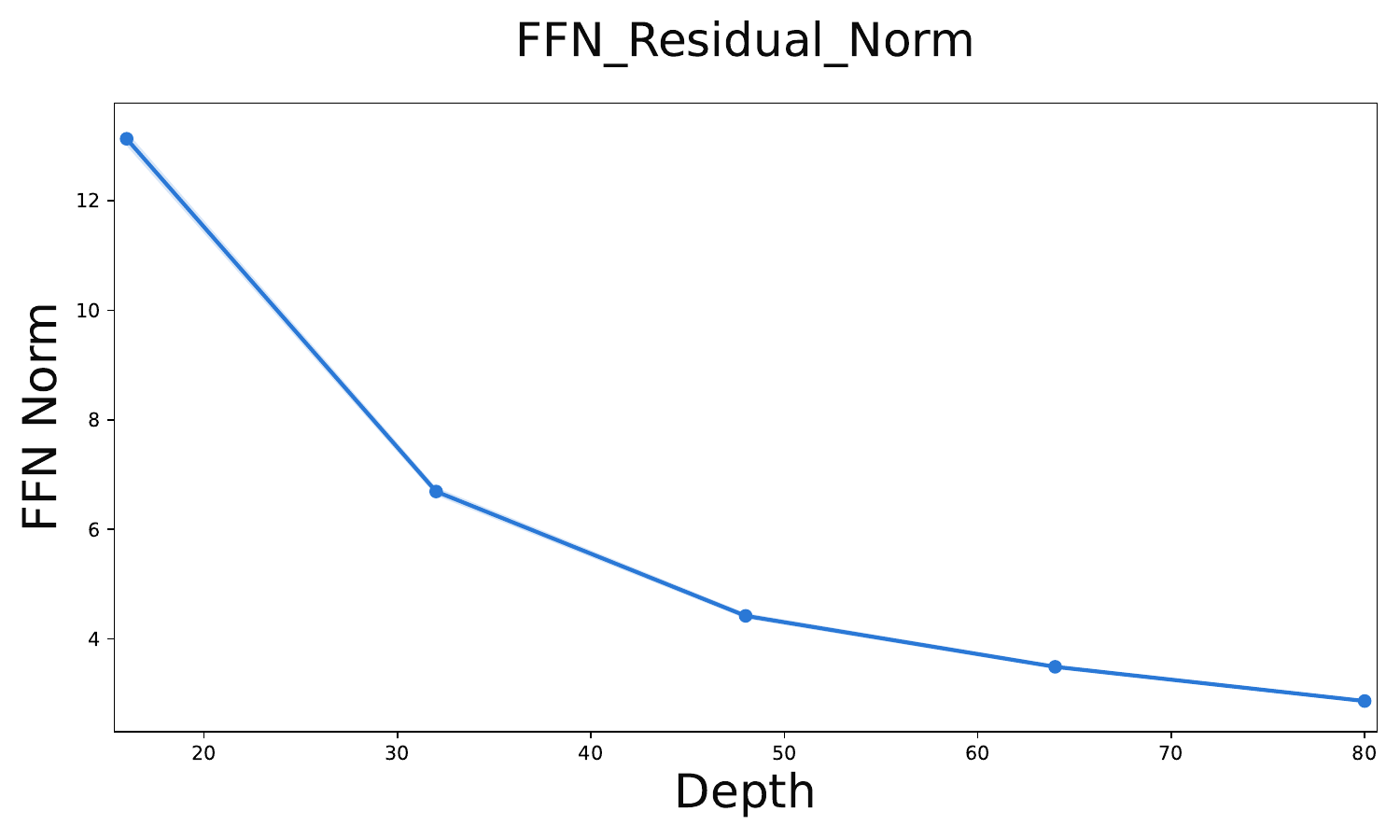}
        \label{fig:rrn_res}
    }
    \caption{Transformer, MHA, and FFN residual norms across model depth, evaluated on 1000 OpenWebText validation sequences. Points show mean norms of the full residual matrices, and shaded regions indicate standard deviations. All three residual norms decrease with depth, supporting the residual-scaling behavior in Assumption~\ref{assm:rescale}.}\label{fig:residual_norm}
\end{figure}

\blue{
We evaluate the trained models on 1000 randomly sampled OpenWebText validation sequences.
We measure the $\normltwo$-norms of the composite Transformer residual $\mT$, the MHA residual $\mA$, and the FFN residual $\mF$.
Each norm is computed over the full $1024\times d$ residual matrix for one sequence.
We report the means and standard deviations of these sequence-level norms.
Figure~\ref{fig:residual_norm} shows that all three residual norms decrease with model depth.
This trend supports the depth-dependent residual scaling in Assumption~\ref{assm:rescale}.
}

\begin{figure}[htbp]
    \centering
    \subfigure[Zeroth-order consistency.]{
        \includegraphics[width=0.45\textwidth]{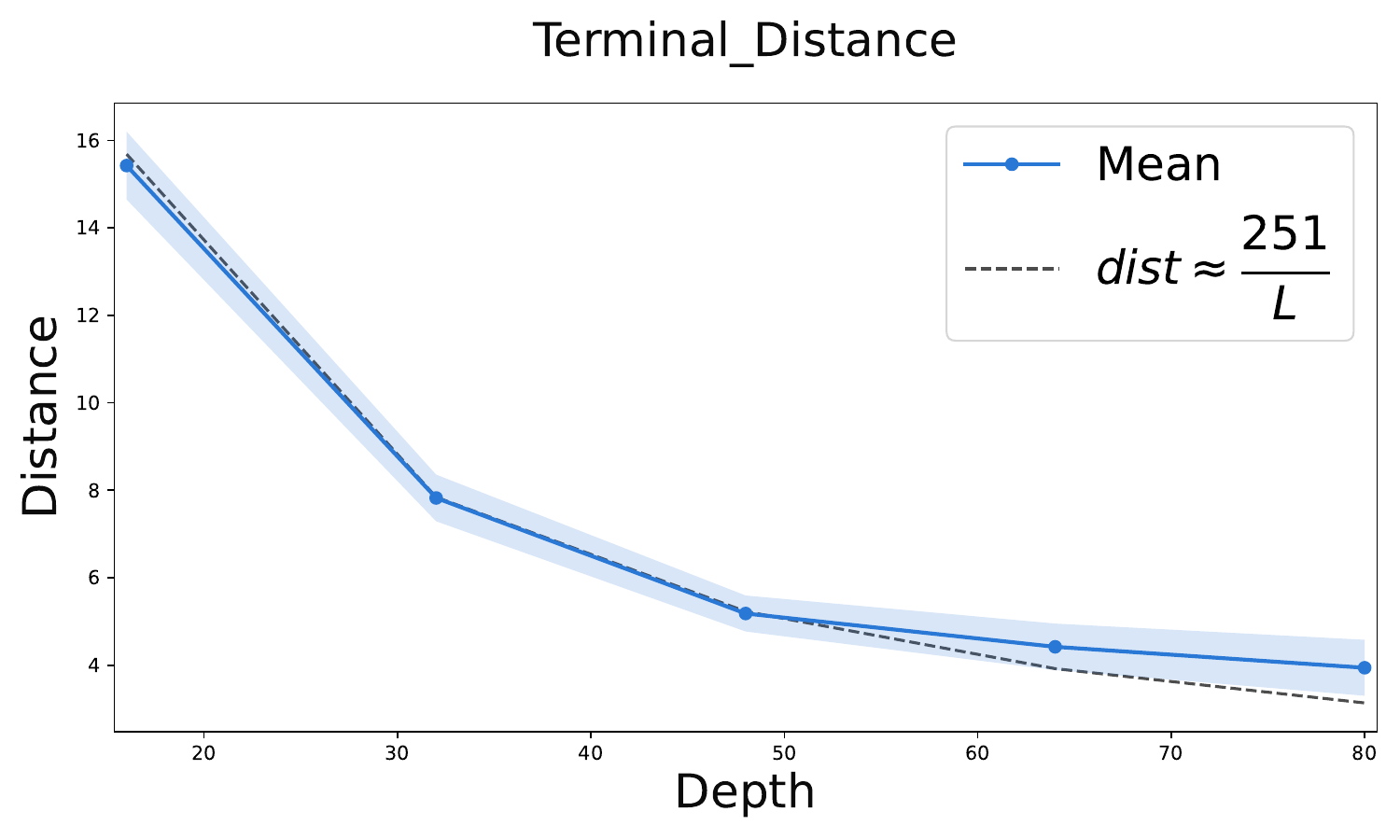}
        \label{fig:zero}
    }
    \subfigure[First-order consistency.]{
        \includegraphics[width=0.45\textwidth]{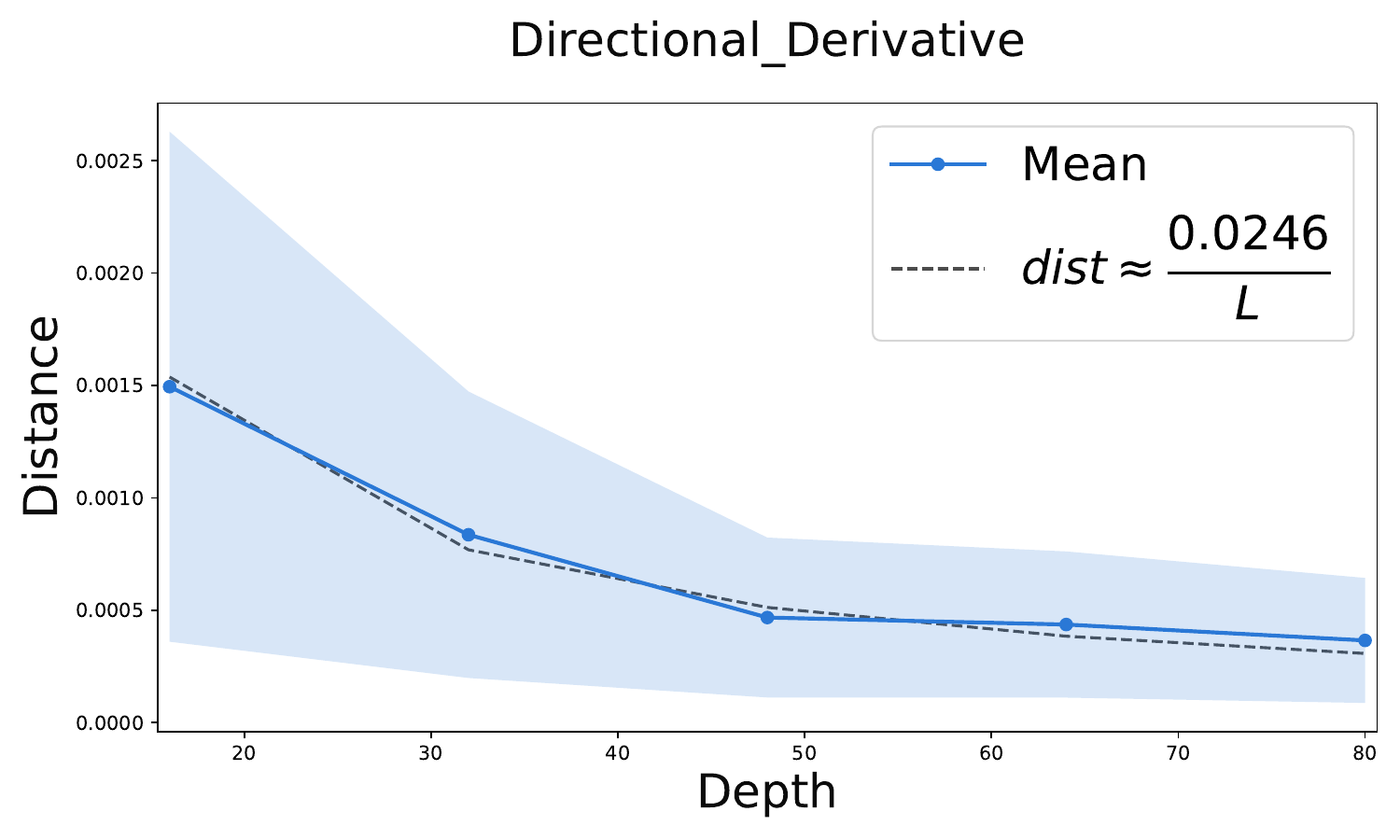}
        \label{fig:first}
    }
    \caption{Zeroth- and first-order consistency after scaled stacking with $M=2$. Left: terminal-state discrepancies over 1000 OpenWebText validation sequences. Right: absolute differences in loss directional derivatives over 1024 normalized directions, evaluated on 10M validation tokens. Points show means, and shaded regions indicate standard deviations. Both discrepancies decrease with base-model depth, supporting the consistency predictions of Theorems~\ref{thm:scaled_stacking} and~\ref{thm:descent_criterion}.}\label{fig:consistency}
\end{figure}

\blue{
We next test the consistency predictions in Theorems~\ref{thm:scaled_stacking} and~\ref{thm:descent_criterion}.
We up-scale each trained model by scaled stacking with growth-factor $M=2$, and followed by no continual training.
For zeroth-order consistency, we measure the terminal-state discrepancy $\|x_{2L}^{L,2}-x_L^{L,\ast}\|$ on 1000 randomly sampled OpenWebText validation sequences.
For first-order consistency, we first evaluate the loss gradients on 10M randomly sampled OpenWebText validation tokens.
We then sample 1024 directions on the $\normltwo$ unit sphere for the Transformer blocks and compare the models along corresponding directions.
The embedding and language-model head use identical directions in both models.
We report the means and standard deviations of the absolute differences between the two loss directional derivatives.
Both discrepancies decrease with base-model depth (Figures~\ref{fig:zero} and~\ref{fig:first}), supporting the predicted zeroth- and first-order consistency of scaled stacking.
}

\subsubsection*{\blue{Empirical Diagnostic on the Qwen3 Family}}

\blue{We next show a consequence of Assumption~\ref{assm:rescale} in the Qwen3 family.
With all parameters fixed, replacing serial MHA-FFN blocks by parallel blocks yields an $\gO(L^{-1})$ terminal-state discrepancy.}

\paragraph{Serial and parallel dynamics.}
Recall the notation of Section~\ref{sec:stacking}: for $L\ge2$ and $M\in\sN_+$, a depth-$L$ model has step size $h=1/L$, an $M$-fold refinement has step size $\delta=h/M$, and $\pi_M(j)=\lfloor j/M\rfloor$ maps fine-grid step $j$ to its parent layer.
For $s\in[0,h]$, define the field
\begin{equation*}
    \Phi_{L,s}(x,\theta)
    :=\tilde{\mA}(x,\theta)
    +\tilde{\mF}\bigl(x+s\tilde{\mA}(x,\theta),\theta\bigr).
\end{equation*}
The serial field of the trained model is $f_L=\Phi_{L,h}$, while the scaled-stacking field in the proof of Theorem~\ref{thm:scaled_stacking} is $g_{L,M}=\Phi_{L,\delta}$.
A parallel block evaluates MHA and FFN at the same hidden-states and gives
\begin{equation*}
    f_L^{\mathrm{para}}(x,\theta)
    :=\Phi_{L,0}(x,\theta)
    =\tilde{\mA}(x,\theta)+\tilde{\mF}(x,\theta).
\end{equation*}
Thus, $f_L$, $g_{L,M}$, and $f_L^{\mathrm{para}}$ differ only in the MHA-induced displacement at which the FFN is evaluated: $h$, $\delta$, and $0$, respectively.

To compare the scaled serial and parallel computations on the same refined grid, let $\{z_j^{L,M}\}_{j=0}^{ML}$ denote the parallel states obtained from the copied parameters:
\begin{equation}\label{eq:parallel_refinement}
    z_0^{L,M}=x_0^{L,\ast},\qquad
    z_{j+1}^{L,M}
    =z_j^{L,M}+\delta f_L^{\mathrm{para}}\bigl(z_j^{L,M},\theta_{\pi_M(j)}^{L,\ast}\bigr),
    \quad j=0,\ldots,ML-1.
\end{equation}
Recall that scaled-stacking uses the same initial state, fine grid, and copied parameters, but follows the update
\begin{equation*}
    x_{j+1}^{L,M}
    =x_j^{L,M}+\delta g_{L,M}\bigl(x_j^{L,M},\theta_{\pi_M(j)}^{L,\ast}\bigr).
\end{equation*}
Both trajectories remain in the compact set $K_x$ from Lemma~\ref{lem:lipschitz}, because each of their $ML$ increments is bounded by $\delta(M_A+M_F)$.
The FFN arguments lie in the fixed compact and convex set $K_A$.
The uniform local Lipschitz condition in Assumption~\ref{assm:rescale}, together with a finite-cover argument along line segments in $K_A$, therefore yields a constant $L_F$, independent of $L$, $M$, and $k$, such that
\begin{equation*}
    \|\tilde{\mF}(u,\theta_k^{L,\ast})-\tilde{\mF}(v,\theta_k^{L,\ast})\|
    \le L_F\|u-v\|,
    \qquad u,v\in K_A.
\end{equation*}
This is the depth-uniform constant supplied by Lemma~\ref{lem:lipschitz}.
Consequently, for every $x\in K_x$,
\begin{equation}\label{eq:parallel_field_gap}
    \bigl\|g_{L,M}(x,\theta_k^{L,\ast})
    -f_L^{\mathrm{para}}(x,\theta_k^{L,\ast})\bigr\|
    \le L_F M_A\delta.
\end{equation}
The field discrepancy is therefore $\gO(\delta)$, and the corresponding same-input state update differs by at most $L_F M_A\delta^2$.

The estimate also controls the accumulated network discrepancy.
Indeed, $f_L^{\mathrm{para}}$ is Lipschitz on $K_x$ with constant $L_A+L_F\le L_f$.
For $d_j:=\|x_j^{L,M}-z_j^{L,M}\|$, \eqref{eq:parallel_refinement} and \eqref{eq:parallel_field_gap} give
\begin{equation*}
    d_{j+1}\le(1+\delta L_f)d_j+L_F M_A\delta^2,
    \qquad d_0=0.
\end{equation*}
A discrete Gronwall estimate then yields
\begin{equation}\label{eq:parallel_terminal_gap}
    d_{ML}
    \le L_F M_A\delta^2\sum_{r=0}^{ML-1}(1+\delta L_f)^r
    \le L_F M_A e^{L_f}\delta
    =\frac{L_F M_A e^{L_f}}{ML}.
\end{equation}
When $M=1$, we have $\delta=h$, $\pi_1(k)=k$, and $x_k^{L,1}=x_k^{L,\ast}$.
In this case, $\{z_k^{L,1}\}_{k=0}^L$ is precisely the trajectory obtained by replacing every serial block in the trained model by its parallel counterpart while retaining $\{\theta_k^{L,\ast}\}_{k=0}^{L-1}$, and \eqref{eq:parallel_terminal_gap} becomes
\begin{equation*}
    \|x_L^{L,\ast}-z_L^{L,1}\|=\gO(L^{-1}).
\end{equation*}
The serial-to-parallel conversion therefore provides an end-to-end diagnostic of the predicted depth-dependent perturbation.

\paragraph{Serial-to-parallel conversion.}
Qwen3 uses serial blocks by default.
For each checkpoint, we replace every block by the update in \eqref{eq:parallel_refinement} with $M=1$, keeping all trained parameters fixed and applying no additional training.
We then evaluate the converted model immediately.

\begin{figure}[htbp]
    \centering
    \subfigure[Basic Abilities]{
        \includegraphics[width=0.48\textwidth]{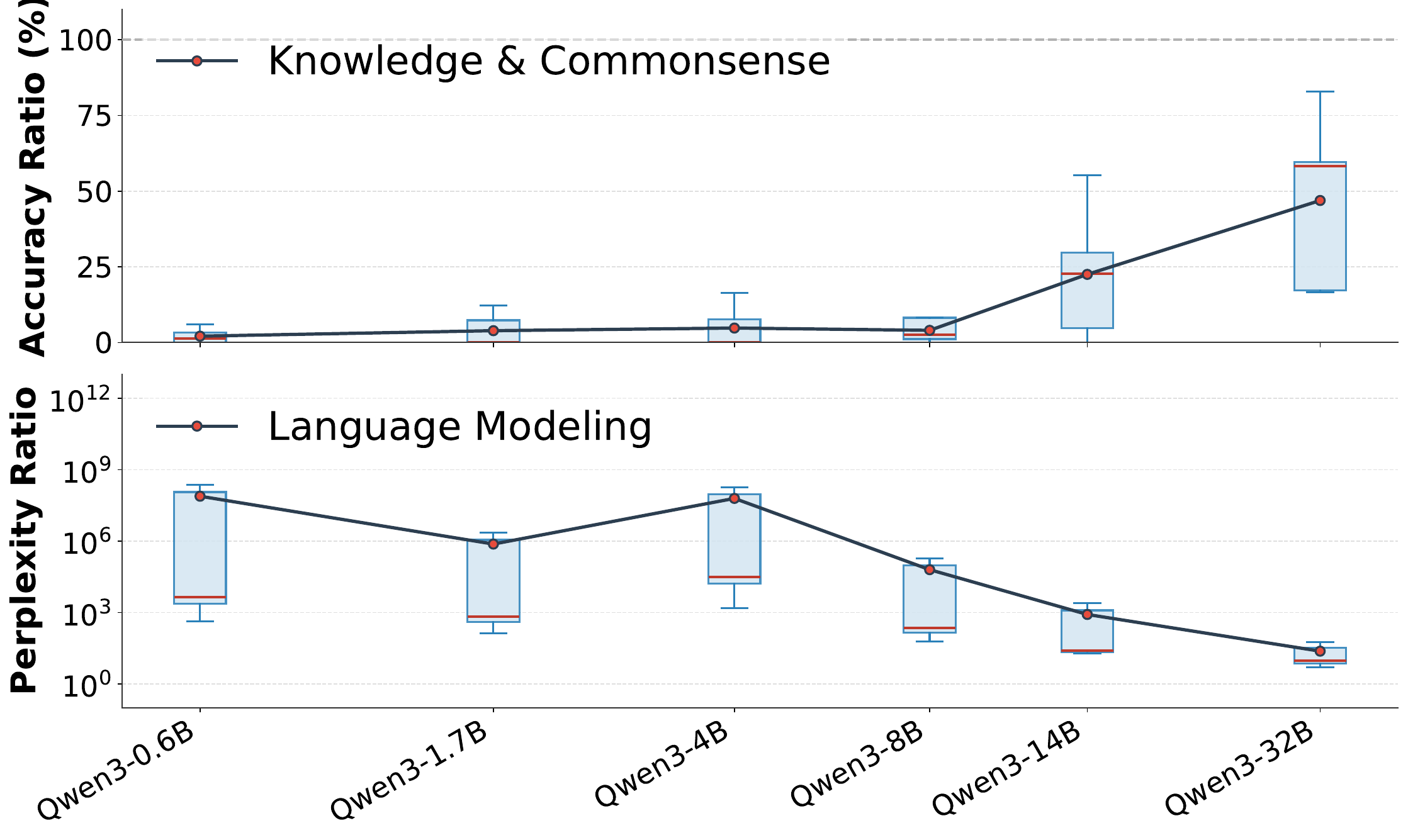}
    }
    \subfigure[Advanced Abilities]{
        \includegraphics[width=0.48\textwidth]{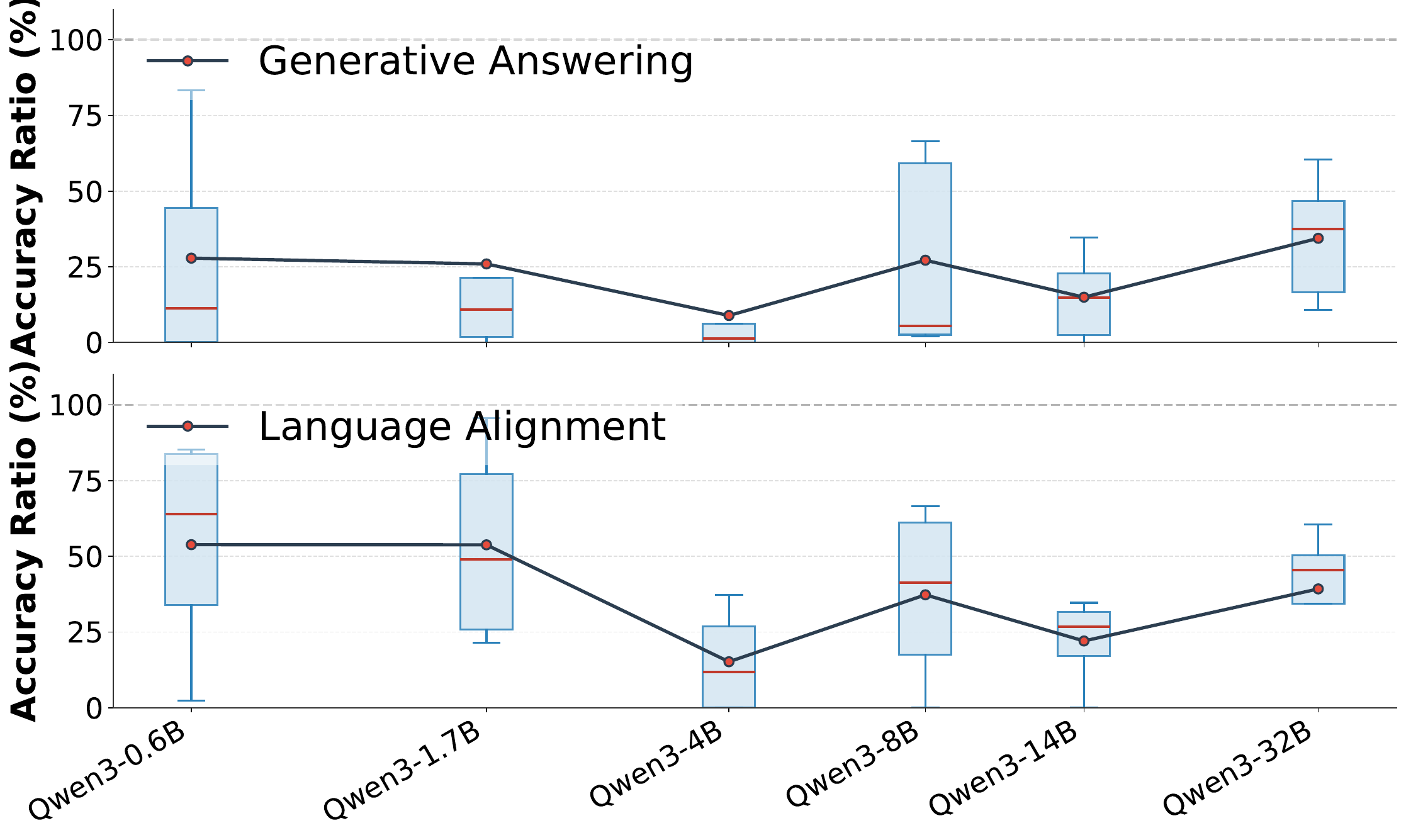}
    }
    \caption{Serial-to-parallel conversion of Qwen3 checkpoints, evaluated without any additional training. For basic-abilities, the performance gaps for both language modeling and knowledge \& commonsense narrow markedly toward the deepest checkpoint. The advanced abilities gradually improve from 4B onward.}
    \label{fig:parallel_performance}
\end{figure}

In \Figref{fig:parallel_performance}, the serial-to-parallel performance gap narrows markedly toward the deepest checkpoint for both language modeling and knowledge \& commonsense, while the advanced-ability metrics improve progressively from 4B onward.
Because the conversion keeps all trained parameters fixed and changes only the within-block FFN evaluation point, this recovery with depth is consistent with the diminishing terminal-state discrepancy predicted by \eqref{eq:parallel_terminal_gap}.
These results provide empirical support for the depth-stable residual dynamics in Assumption~\ref{assm:rescale}.

\paragraph{Relation to parallel-trained Transformers.}
A parallel-trained Transformer uses the residual $f_L^{\mathrm{para}}=\Phi_{L,0}$, whereas a serial Transformer uses $f_L=\Phi_{L,h}$.
Setting $M=1$ in \eqref{eq:parallel_field_gap} gives an $\gO(h)$ field discrepancy, so the corresponding one-step updates differ by $\gO(h^2)$ and their accumulated fixed-parameter discrepancy is $\gO(L^{-1})$ by \eqref{eq:parallel_terminal_gap}.
Parallel training optimizes the parameters directly under $f_L^{\mathrm{para}}$, while our conversion evaluates this field at the serial-trained parameters $\theta_k^{L,\ast}$, thereby isolating the higher-order architectural difference before parameter adaptation.

This connection is also reflected in existing parallel-trained Transformers.
Parallel MHA-FFN blocks are used by GPT-J \citep{gpt-j}, GPT-NeoX-20B \citep{black2022gpt}, Pythia \citep{biderman2023pythia}, and PaLM \citep{chowdhery2023palm}.
Most directly, PaLM reports a small quality degradation for its 8B, 32-layer model but no degradation for its 62B, 64-layer model when comparing the parallel and serial formulations.
This agreement in evaluation performance at the larger, deeper model scale matches the vanishing serial-parallel discrepancy predicted above and provides independent empirical support for Assumption~\ref{assm:rescale}.

\subsection{Additional Experiments}\label{sec:additional_experiments}

\subsubsection{Linear-Interpolation Continuations}

The accuracy-based metrics reinforce the perplexity comparison in \Figref{fig:euler_ppl}.
Simple-continuation is inaccurate at the shallow end but approaches the base-model reference for the two deepest checkpoints.
Linear interpolation shows no comparable recovery, consistent with the nonlinear failure mode isolated by Example~\ref{ex:lin_fail}.

\begin{figure}[htbp]
    \centering
    \subfigure[Simple-continuation.]{
        \includegraphics[width=0.48\textwidth]{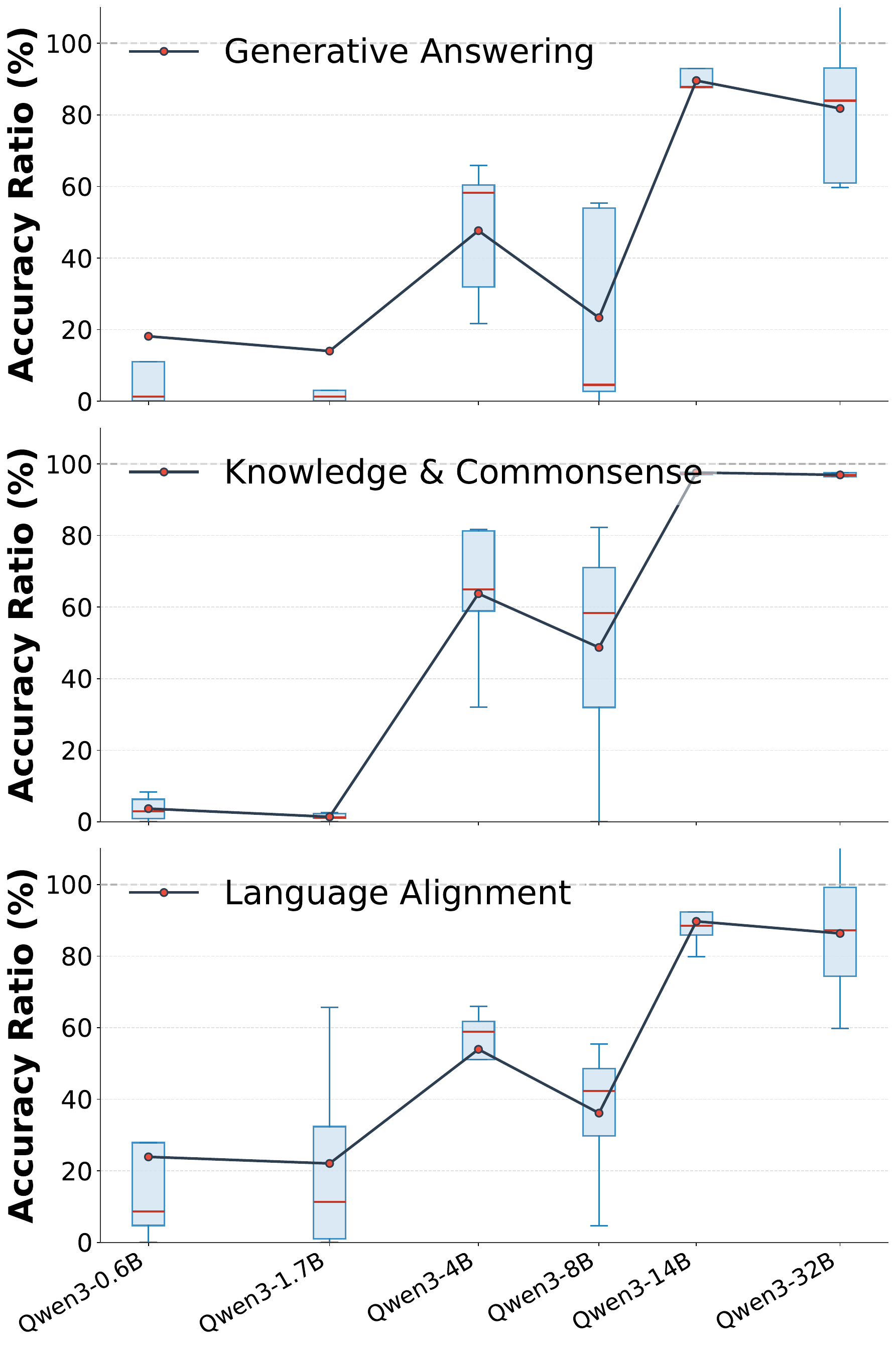}
        \label{fig:simple_euler}
    }
    \subfigure[Linear-interpolation continuation.]{
        \includegraphics[width=0.48\textwidth]{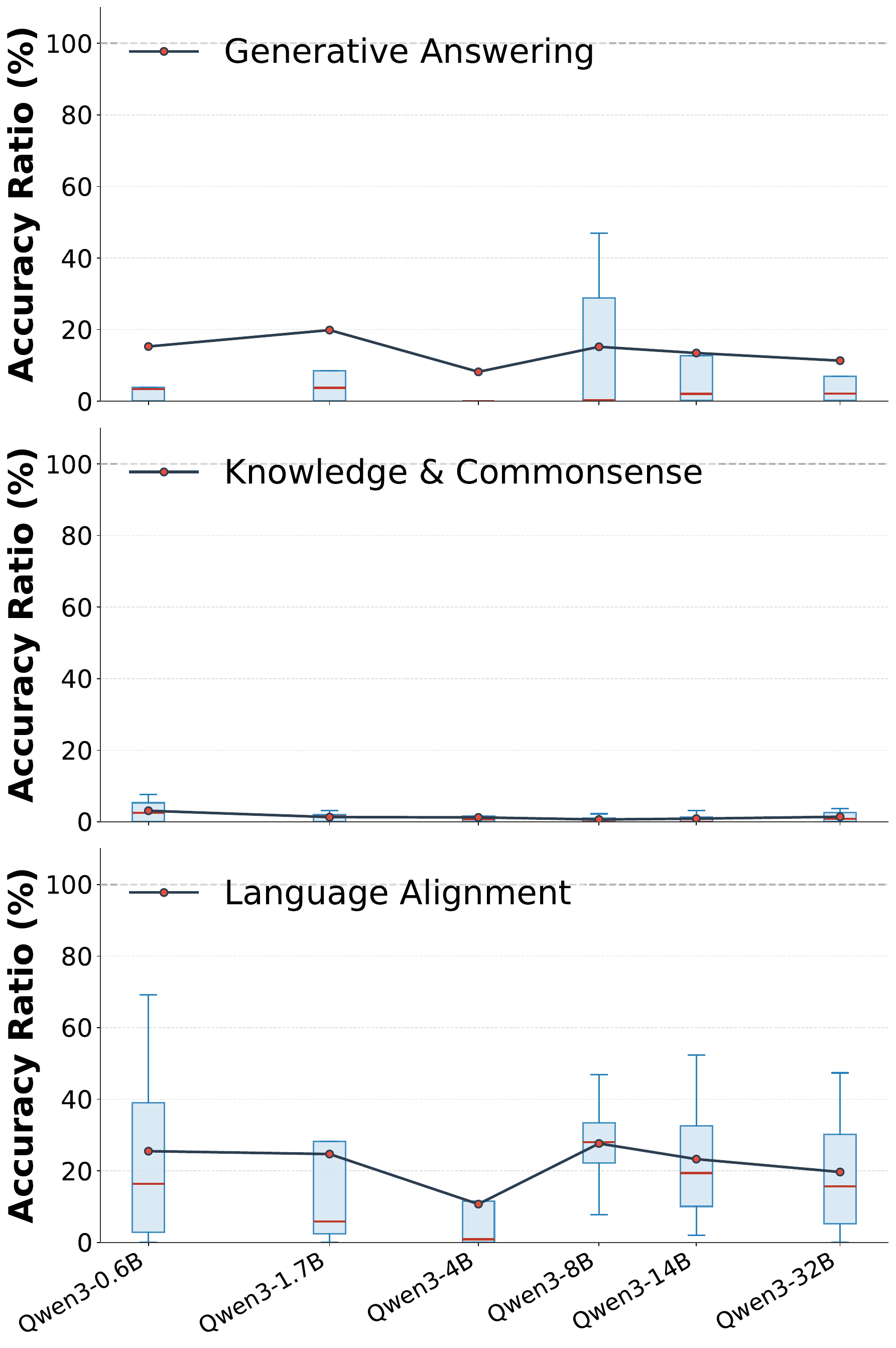}
        \label{fig:linear_euler}
    }
    \caption{Immediate performance of simple-continuation (\ref{fig:simple_euler}) and linear-interpolation (\ref{fig:linear_euler}).
    Simple-continuation recovers sharply for the 14B and 32B checkpoints, whereas linear interpolation remains severely degraded across the evaluated range.}\label{fig:euler}
\end{figure}

\begin{figure}[htbp]
    \centering
    \subfigure[Scaled interpolation.]{
        \includegraphics[width=0.48\textwidth]{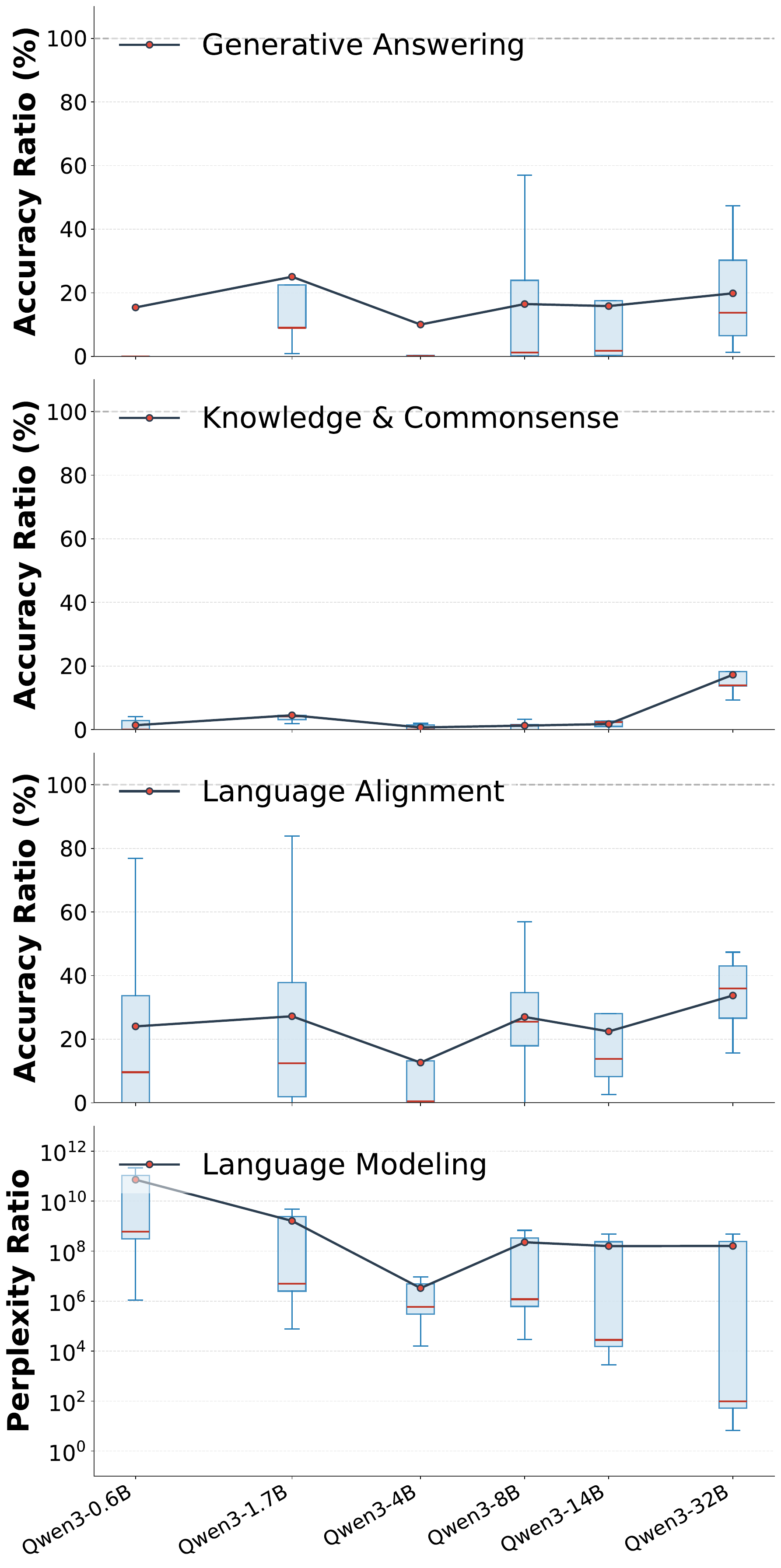}
        \label{fig:linear_scaled}
    }
    \subfigure[Direct interpolation.]{
        \includegraphics[width=0.48\textwidth]{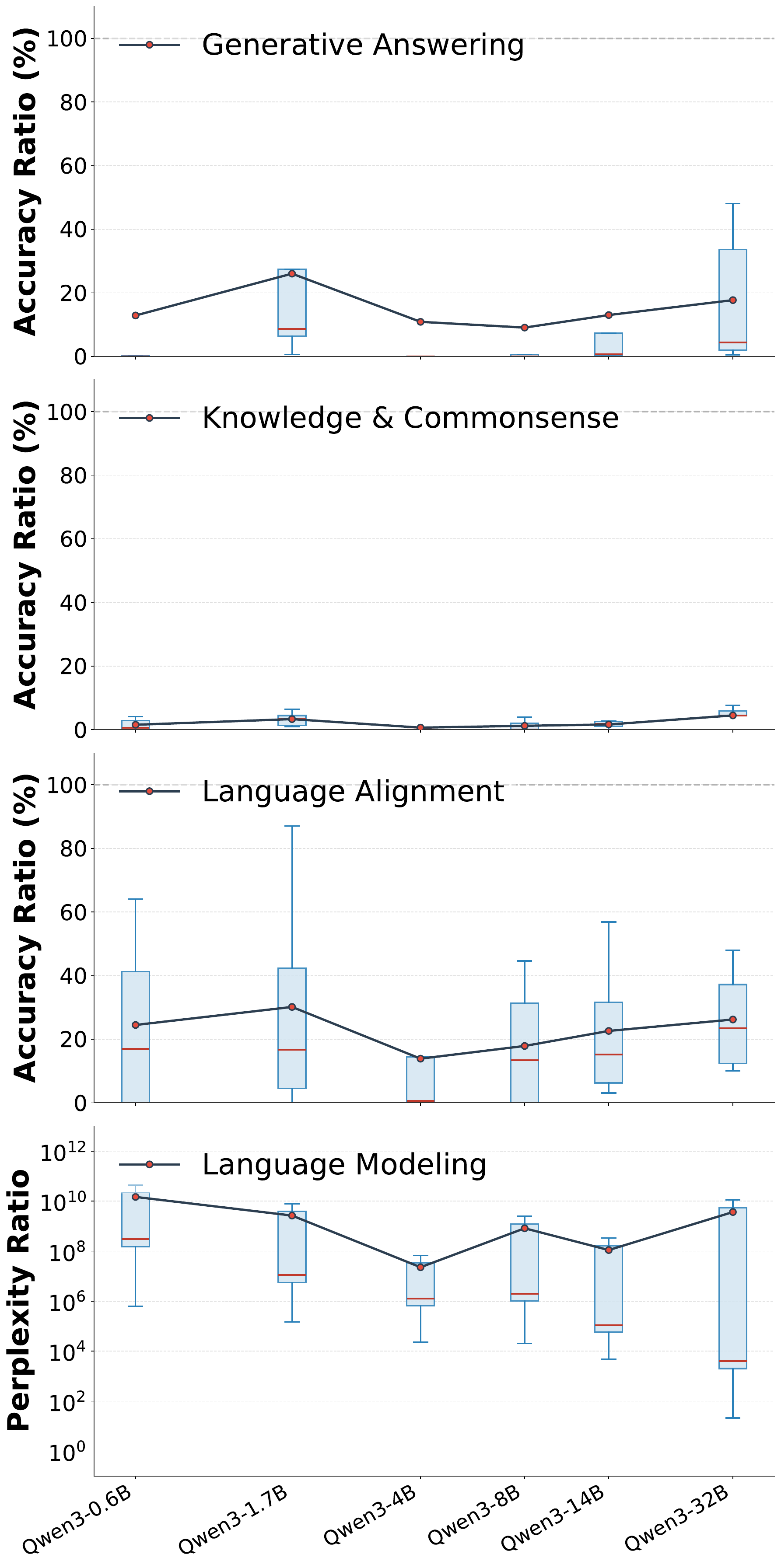}
        \label{fig:linear}
    }
    \caption{Practical depth up-scaling of linear-interpolation continuation, with scaled (\ref{fig:linear_scaled}) and direct (\ref{fig:linear}) residual implementations similar to those of simple-continuation. Both exhibit large perplexity inflation and low normalized accuracy or exact match across the checkpoint family.}\label{fig:lin}
\end{figure}

\Figref{fig:lin} performs practical depth up-scaling with linear-interpolation continuation using scaled and direct residual implementations analogous to those of simple-continuation.
Both variants exhibit large perplexity inflation and low normalized accuracy or exact match across the checkpoint family.

\newpage

\subsubsection{Stacking and Concatenation across Dense Models}

\begin{figure}[htbp]
    \centering
    \subfigure[Stacking (scaled).]{
        \includegraphics[width=0.31\textwidth]{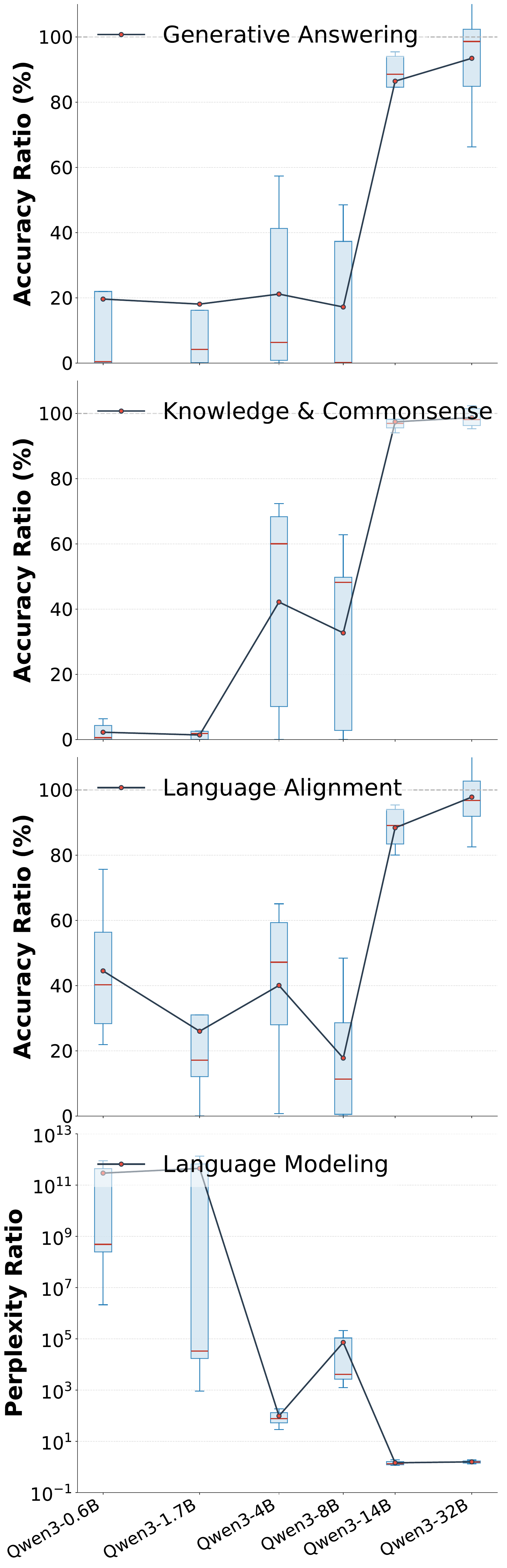}
        \label{fig:stacking_scaled}
    }
    \subfigure[Stacking (direct).]{
        \includegraphics[width=0.31\textwidth]{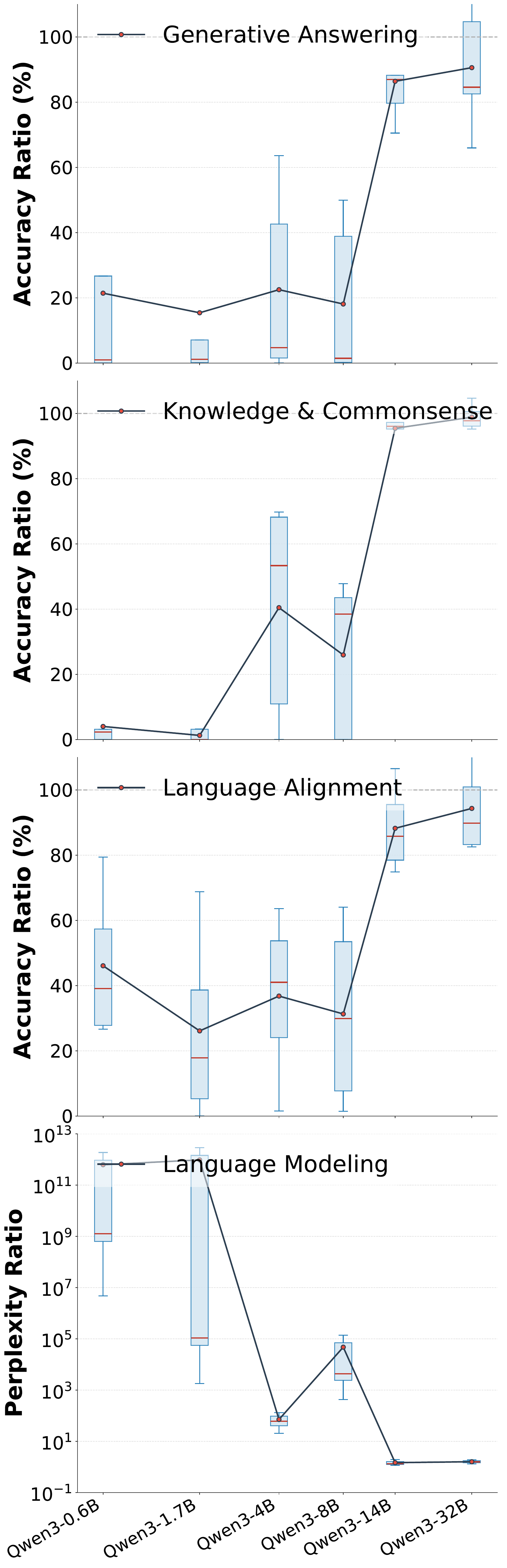}
        \label{fig:stacking_unscaled}
    }
    \subfigure[Concatenation.]{
        \includegraphics[width=0.31\textwidth]{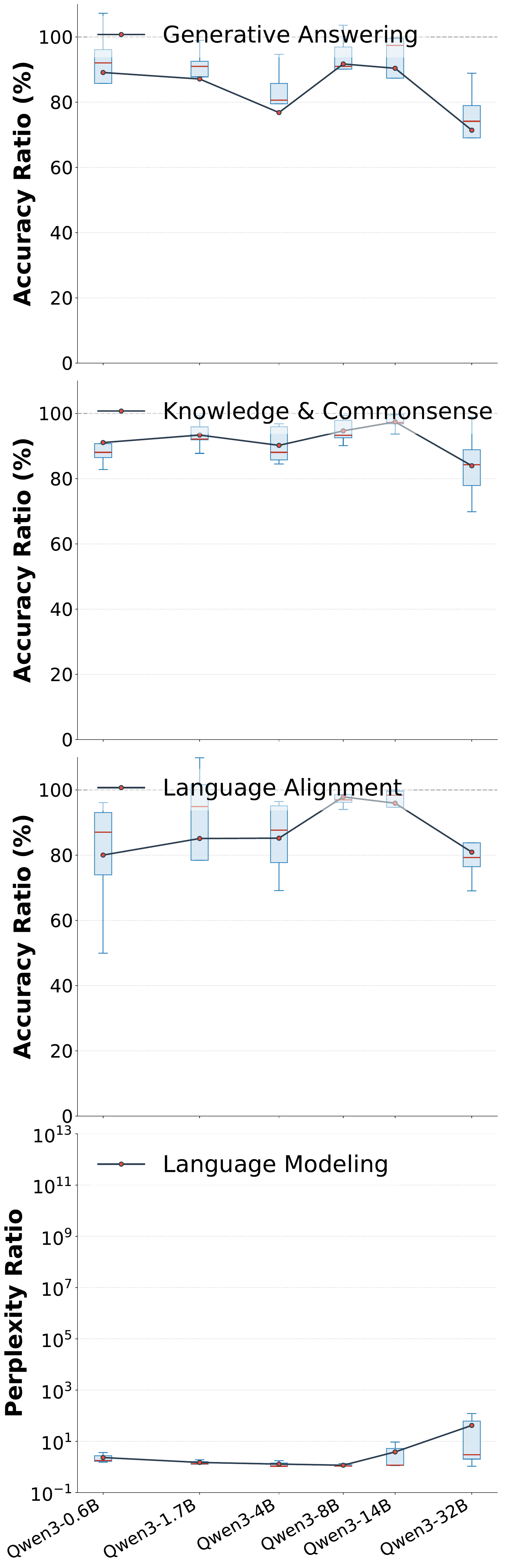}
        \label{fig:concat}
    }
    \caption{Immediate performance of scaled stacking (\ref{fig:stacking_scaled}), direct stacking (\ref{fig:stacking_unscaled}), and the concatenation baseline (\ref{fig:concat}) across the full family of dense Qwen3 checkpoints. The results exhibit a depth-dependent crossover: concatenation is more stable at shallow checkpoints but degrades performance as depth increases, whereas both stacking variants recover sharply at 14B and 32B.}\label{fig:up}
\end{figure}

\Figref{fig:up} compares scaled stacking, direct stacking, and concatenation across the full family of dense Qwen3 checkpoints and traces their performance across depth.
Concatenation is more stable at shallow checkpoints but degrades performance as depth increases.
In contrast, both stacking variants recover sharply at 14B and 32B, producing the depth-dependent crossover.

\subsubsection{Growth-Factor Sensitivity}

\begin{figure}[htbp]
    \centering
    \subfigure[$M=2$.]{
        \includegraphics[width=0.38\textwidth]{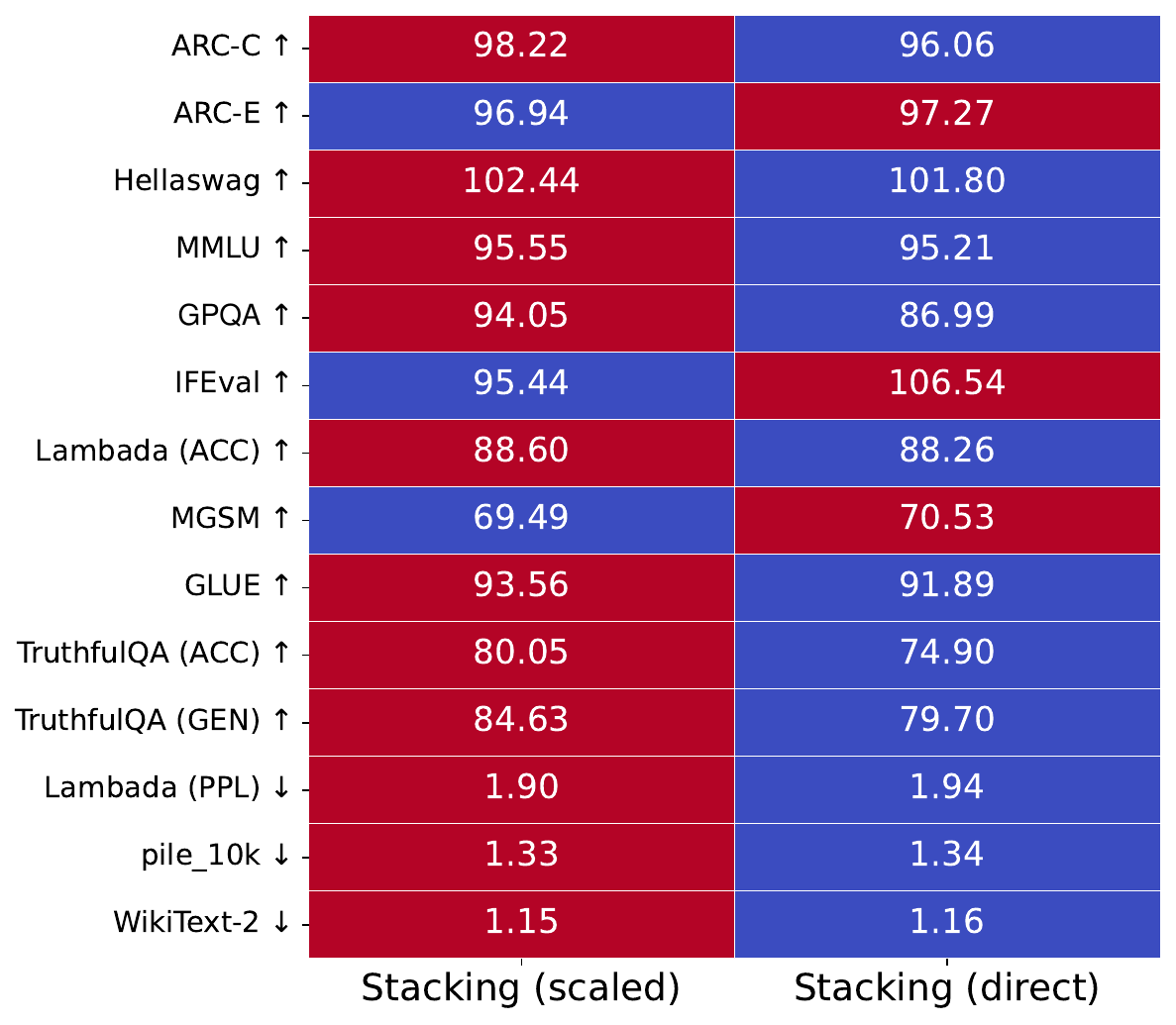}
        \label{fig:2step}
    }
    \subfigure[$M=3$.]{
        \includegraphics[width=0.284\textwidth]{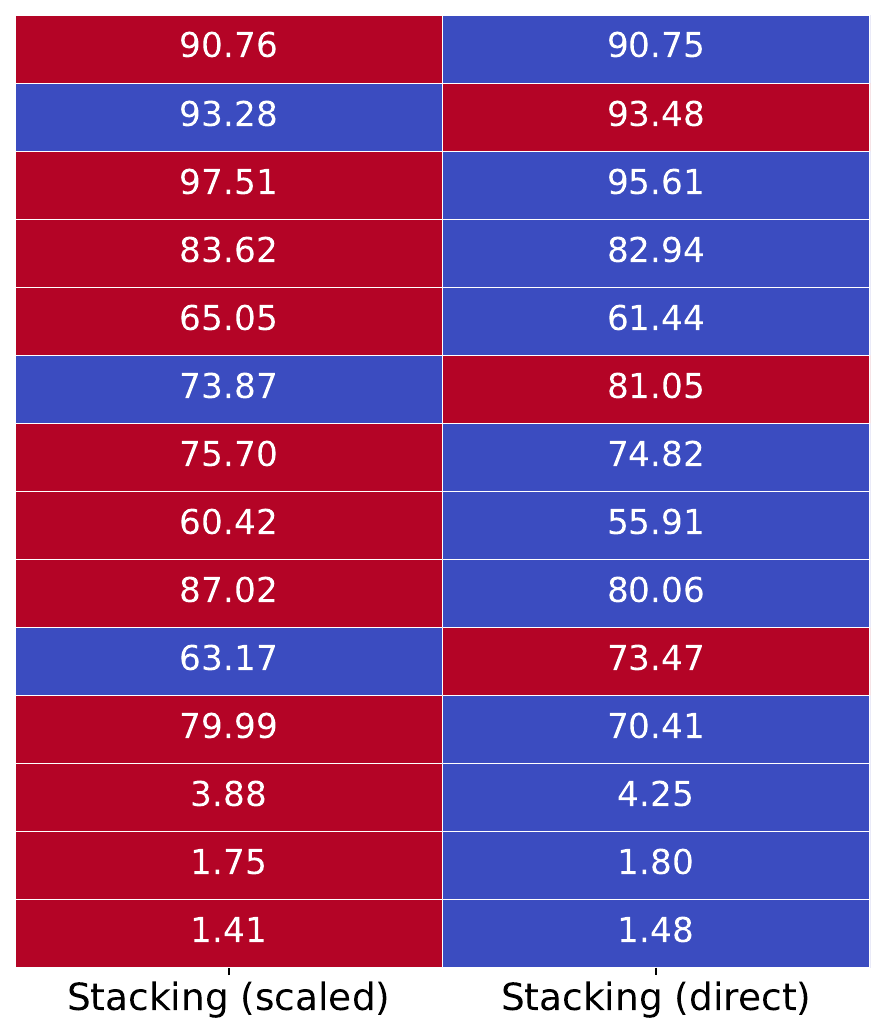}
        \label{fig:3step}
    }
    \subfigure[$M=4$.]{
        \includegraphics[width=0.284\textwidth]{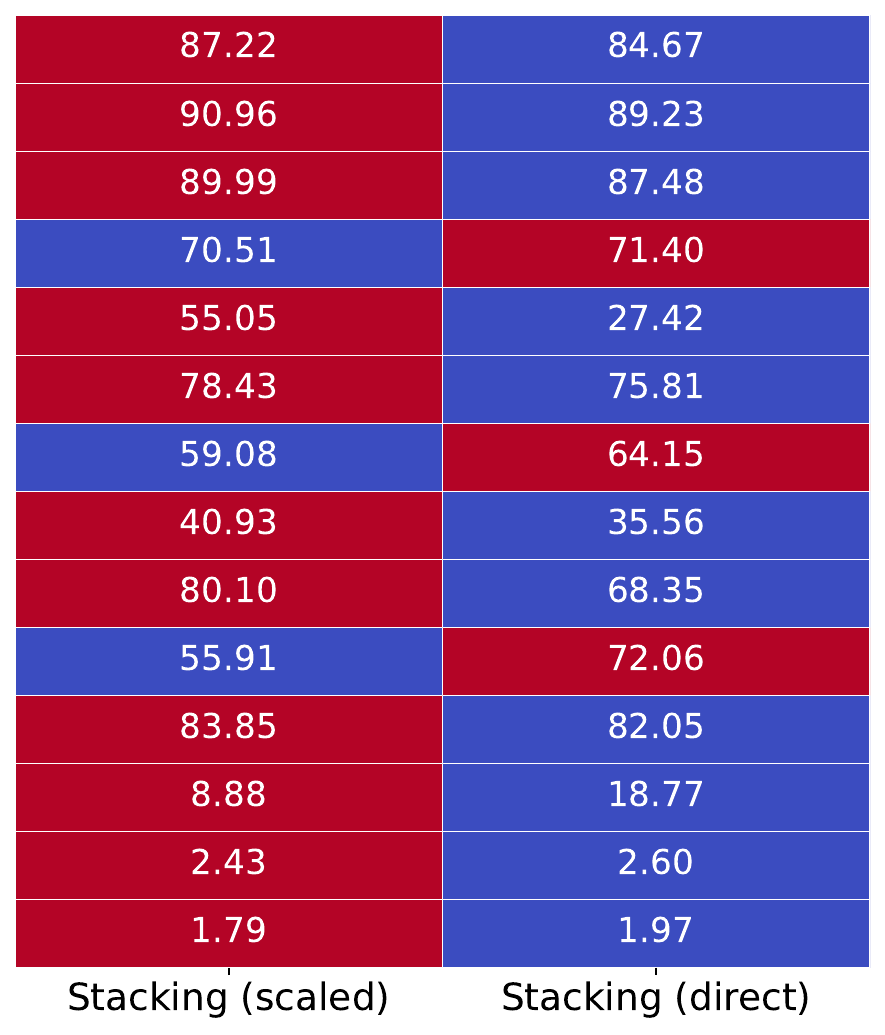}
        \label{fig:4step}
    }
    \caption{Immediate Qwen3-14B performance of scaled and direct stacking at growth-factors $M=2,3,4$. Scaled stacking attains better values on 11 of 14 metrics at each growth-factor.}\label{fig:scaledirect}
\end{figure}

Theorem~\ref{thm:scaled_stacking} establishes terminal-state consistency for scaled stacking uniformly over the growth-factor $M$, whereas direct stacking has no corresponding guarantee.
This uniformity controls the asymptotic error constant as $L$ grows; for a fixed base depth, it does not imply that preservation improves as $M$ increases.
We compare the two variants on Qwen3-14B for $M\in\{2,3,4\}$ in \Figref{fig:scaledirect}.
At each growth-factor, scaled stacking attains better values on 11 of 14 metrics, including lower perplexity on all three language-modeling datasets.
Both variants degrade as $M$ increases, but residual scaling yields the more stable finite-depth refinement throughout the evaluated range.

\subsubsection{\blue{Applicability Beyond Dense Qwen3}}\label{subsec:moe}

\blue{We test whether zeroth-order performance preservation extends beyond dense Qwen3 to Qwen3 MoE, Gemma 2, GPT-OSS, and Llama 3.
Each model is evaluated immediately after scaled stacking with growth-factor $M=2$, without further training.
Table~\ref{tab:beyond_qwen_arch} summarizes the depths and architectural features relevant to our analysis.
Llama 3 matches the architectural conditions in Section~\ref{sec:setup}, while the other models extend the evaluation beyond these conditions.}

\begin{table}[htbp]
    \centering
    \small
    \blue{
    \caption{Architectures of the evaluated models.}
    \label{tab:beyond_qwen_arch}
    \begin{tabularx}{\textwidth}{@{}lc>{\centering\arraybackslash}p{0.85in}>{\centering\arraybackslash}X@{}}
        \toprule
        Model & $L$ & Normalization & Residual mappings \\
        \midrule
        Qwen3-30B-A3B & 48 & Pre-norm & MoE; nonsmooth top-$k$ routing; same functional across layers. \\
        \addlinespace
        Gemma 2-9B & 42 & Pre-norm + Post-norm & Dense and smooth; alternating local and global attention gives different functional across layers. \\
        \addlinespace
        GPT-OSS-20B & 24 & Pre-norm & MoE; nonsmooth routing and clipped activations; alternating local and global attention gives different functional across layers. \\
        \addlinespace
        Llama 3-8B & 32 & Pre-norm & Dense and smooth; same functional form across layers. \\
        \bottomrule
    \end{tabularx}
    }
\end{table}

\begin{figure}[htbp]
    \centering
    \includegraphics[width=0.9\textwidth]{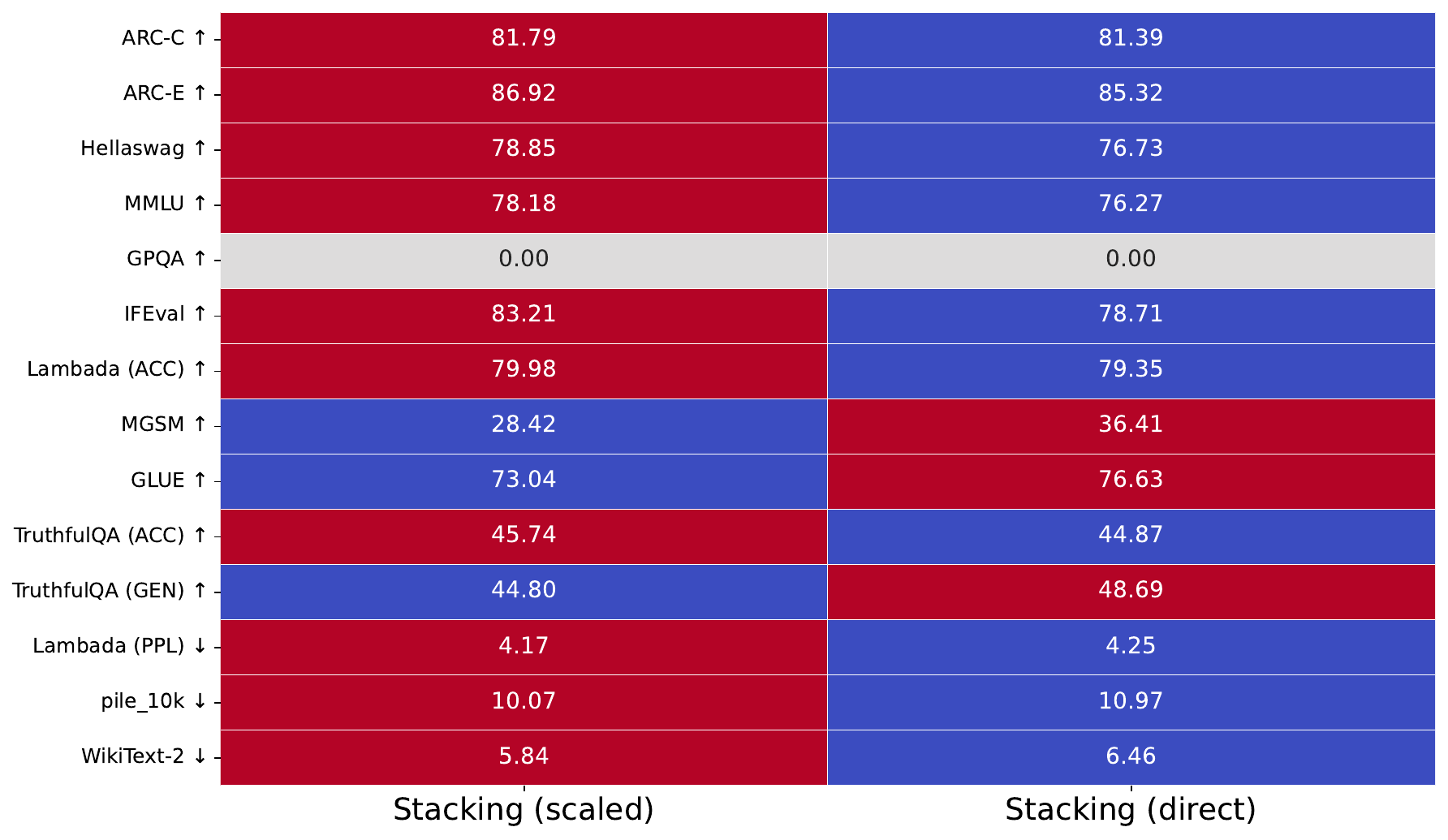}
    \caption{
        Immediate performance of scaled and direct stacking on Qwen3-30B-A3B at growth-factor $M=2$.
        Scaled stacking outperforms direct stacking on 10 of the 14 evaluated metrics, including all K\&C and LM benchmarks.
        Both variants exhibit immediate performance preservation despite nonsmooth expert routing.
    }\label{fig:moe}
\end{figure}

\blue{We use the metrics and normalization in Section~\ref{sec:experiment_settings}.
For Qwen3 MoE, Figure~\ref{fig:moe} compares scaled and direct stacking.
Scaled stacking attains better values on 10 of 14 metrics, including every K\&C and LM benchmark.
This result extends the observed performance preservation to a model with nonsmooth expert routing.}

\blue{Table~\ref{tab:beyond_qwen_results} reports results for the additional model families.
GPT-OSS retains near-base performance on ARC-C, ARC-E, HellaSwag, and IFEval, with normalized scores of $90.51\%$, $88.56\%$, $100.83\%$, and $91.81\%$, respectively.
Gemma 2 retains $78.03\%$ on IFEval and $75.22\%$ on TruthfulQA (GEN), despite its additional normalization and alternating attention patterns.
Llama 3 retains $82.06\%$ on HellaSwag and reaches $160.94\%$ on IFEval.
These results extend the empirical evidence for zeroth-order consistency beyond dense Qwen3, including architectures beyond our assumptions.}

\begin{table}[htbp]
    \centering
    \small
    \caption{Immediate performance after scaled stacking with $M=2$, normalized by each base model as in Section~\ref{sec:experiment_settings}.}
    \label{tab:beyond_qwen_results}
    \begin{tabular}{lcccc}
        \toprule
        Metric & Qwen3-30B-A3B & Gemma 2-9B & GPT-OSS-20B & Llama 3-8B \\
        \midrule
        ARC-C $\uparrow$ & 81.79 & 16.50 & 90.51 & 54.33 \\
        ARC-E $\uparrow$ & 86.92 & 57.96 & 88.56 & 75.41 \\
        HellaSwag $\uparrow$ & 78.85 & 17.87 & 100.83 & 82.06 \\
        MMLU $\uparrow$ & 78.18 & 3.29 & 57.91 & 53.55 \\
        GPQA $\uparrow$ & 0.00 & 8.63 & 0.00 & 10.02 \\
        IFEval $\uparrow$ & 83.21 & 78.03 & 91.81 & 160.94 \\
        Lambada (ACC) $\uparrow$ & 79.98 & 20.58 & 52.26 & 69.17 \\
        MGSM $\uparrow$ & 28.42 & 4.99 & 73.72 & 44.02 \\
        GLUE $\uparrow$ & 73.04 & 11.81 & 57.08 & 13.78 \\
        TruthfulQA (ACC) $\uparrow$ & 45.74 & 0.00 & 147.56 & 0.00 \\
        TruthfulQA (GEN) $\uparrow$ & 44.80 & 75.22 & 391.93 & 87.18 \\
        \midrule
        Lambada (PPL) $\downarrow$ & 4.17 & 225.04 & 182.81 & 4.06 \\
        Pile 10K (PPL) $\downarrow$ & 10.07 & 30.85 & 3.14 & 2.42 \\
        WikiText-2 (PPL) $\downarrow$ & 5.84 & 10.95 & 2.00 & 1.94 \\
        \bottomrule
    \end{tabular}
\end{table}

\newpage

\subsubsection{Continual Training Experiments}\label{sec:first_order_additional}

We report the full training and validation trajectories underlying the first-order comparisons in Section~\ref{sec:experiments}.
\blue{The GPT-2 panels plot loss and token accuracy against post-growth training tokens.}
These trajectories test consequences of retaining useful first-order information, rather than directly measuring adjoint or gradient error.

\begin{figure}[htbp]
    \centering
    \includegraphics[width=1.0\textwidth]{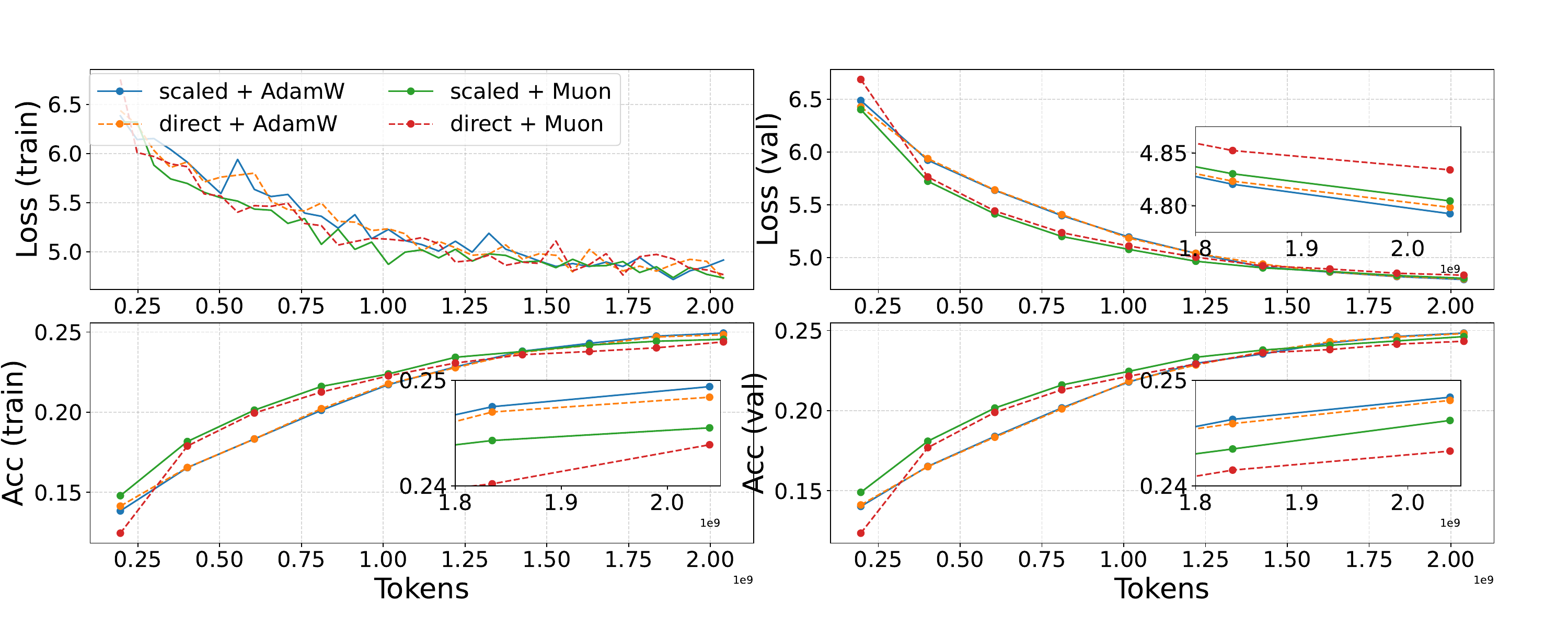}
    \caption{Direct and scaled stacking after expanding the 12.6M, 64-layer checkpoint to 25.2M parameters and 128 layers. The performance of scaled stacking with both AdamW and Muon is compared with that of direct stacking.}\label{fig:38M_direct_scaled}
\end{figure}

The finite-depth effect of residual scaling depends on the optimizer in \Figref{fig:38M_direct_scaled}.
The Muon curves favor scaled stacking, whereas the AdamW curves nearly overlap.
This comparison is compatible with the asymptotic consistency result but does not imply that scaled stacking must improve every post-growth training trajectory.

\begin{figure}[htbp]
    \centering
    \includegraphics[width=1.0\textwidth]{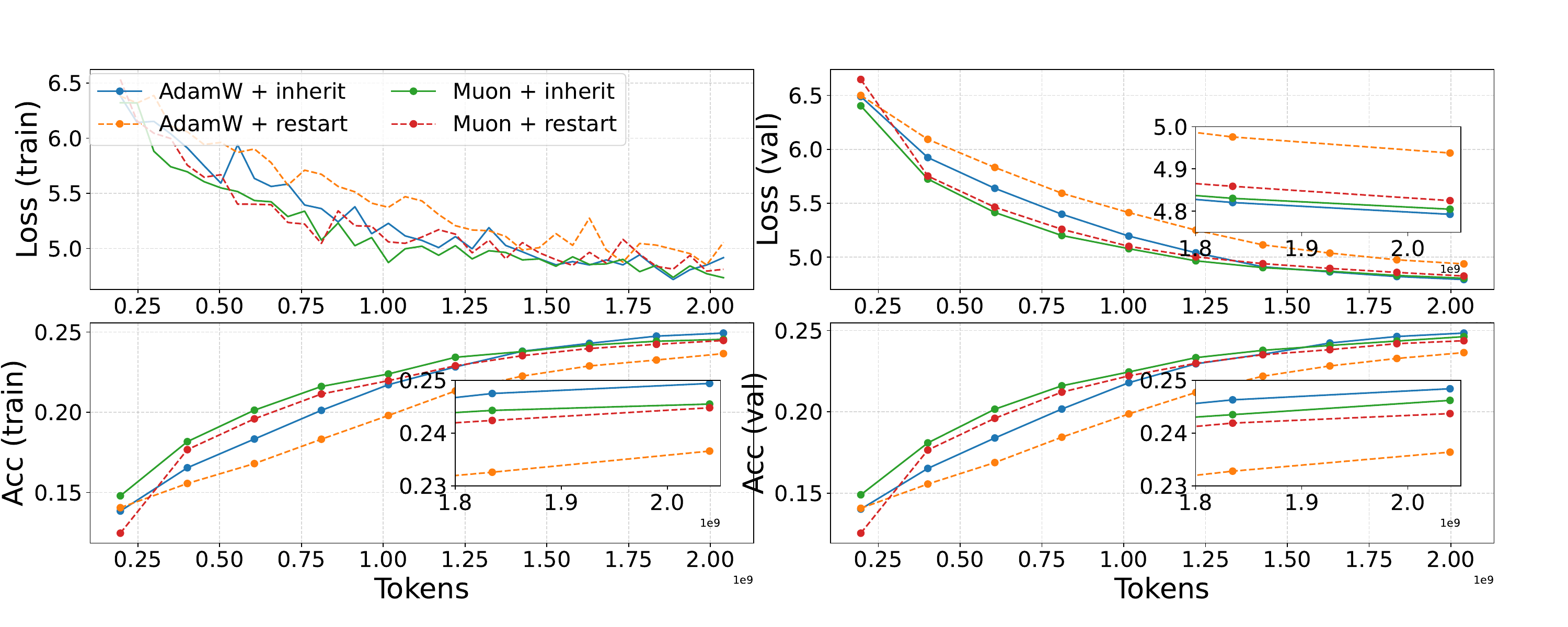}
    \caption{Optimizer-state inheritance versus restart after the 12.6M-to-25.2M depth expansion. Inheritance lowers loss and increases token accuracy for both AdamW and Muon, with a larger separation for AdamW. By the end of training, AdamW with inherited state attains the lowest validation loss among the four configurations.}\label{fig:38M_restart}
\end{figure}

\begin{figure}[htbp]
    \centering
    \includegraphics[width=1.0\textwidth]{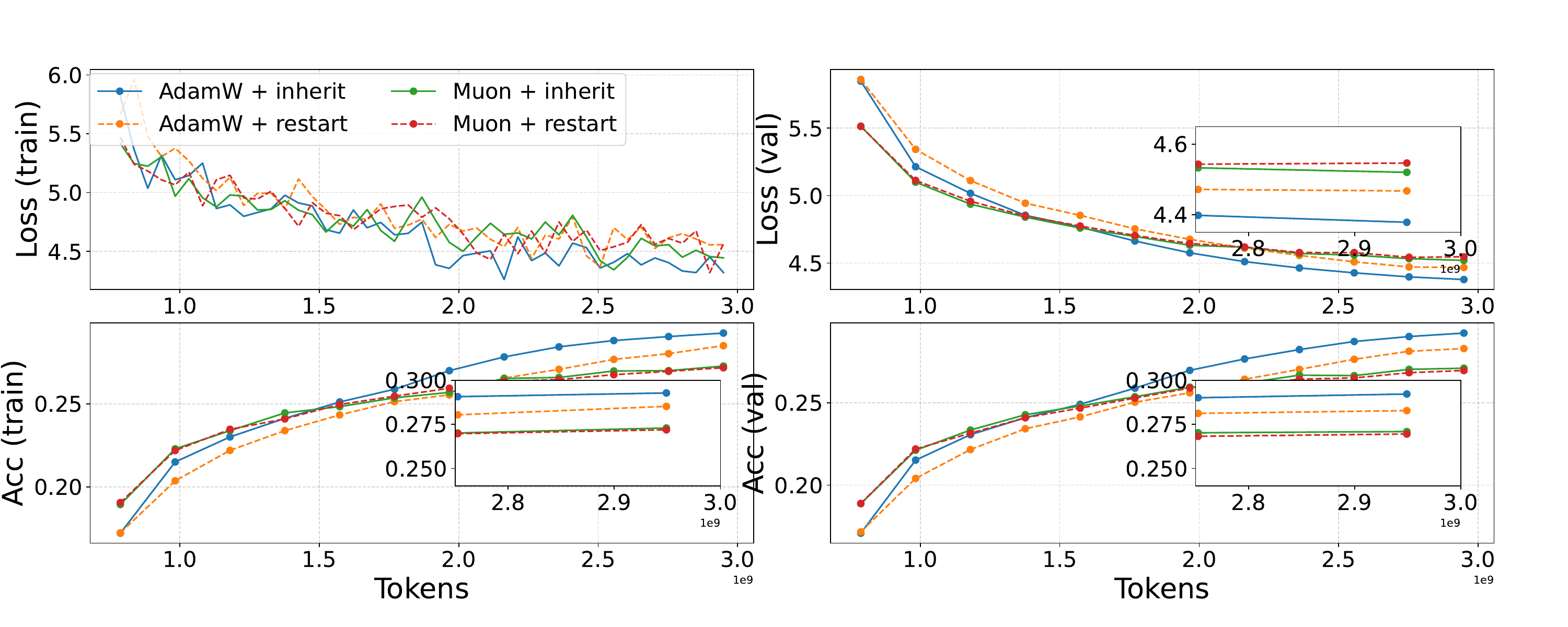}
    \caption{Optimizer-state inheritance versus restart after the 12.6M-to-50.4M depth expansion ($M=4$).
    The advantages of inheriting optimizer state hold for a larger growth-factor.
    The benefit is still more pronounced for AdamW.}\label{fig:70M_restart}
\end{figure}

\begin{figure}[htbp]
    \centering
    \includegraphics[width=1.0\textwidth]{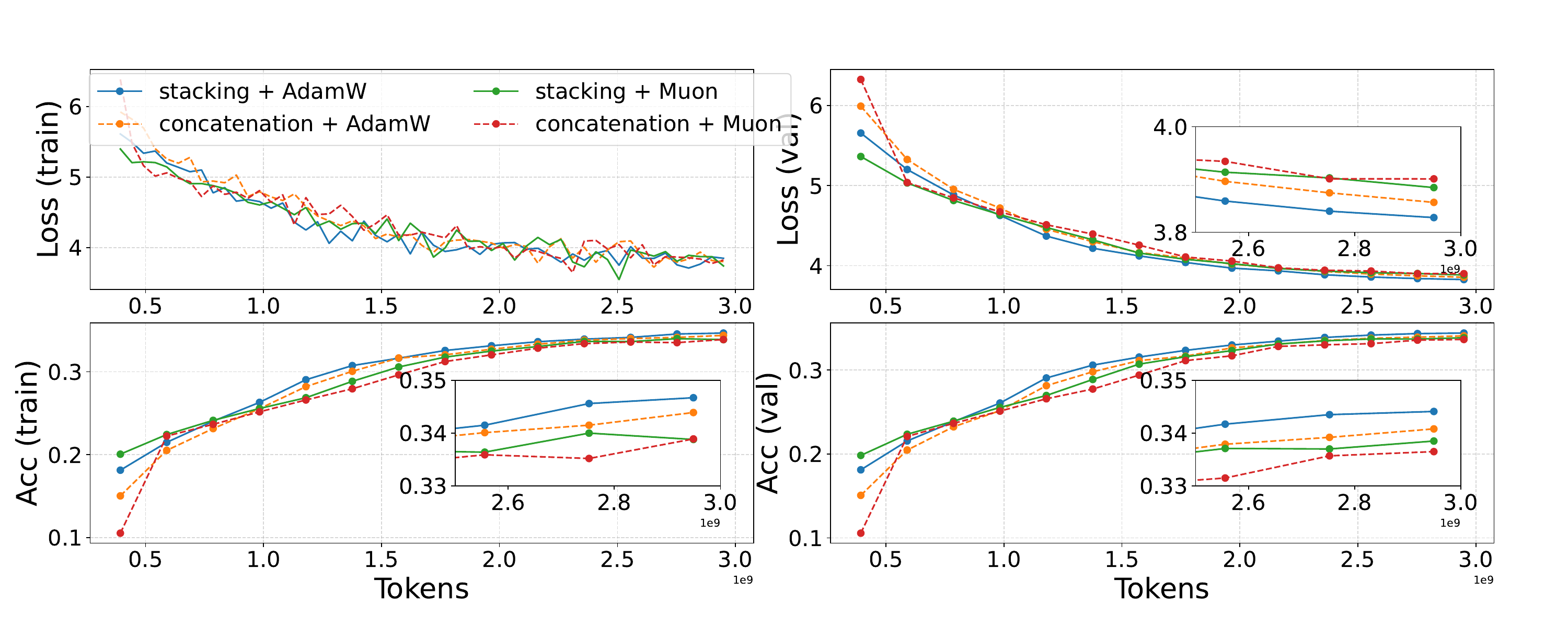}
    \caption{Stacking and concatenation for the 50.4M, 64-layer to 100.8M, 128-layer expansion. Stacking has lower loss and higher accuracy within each optimizer.}\label{fig:100M}
\end{figure}

\begin{figure}[htbp]
    \centering
    \includegraphics[width=1.0\textwidth]{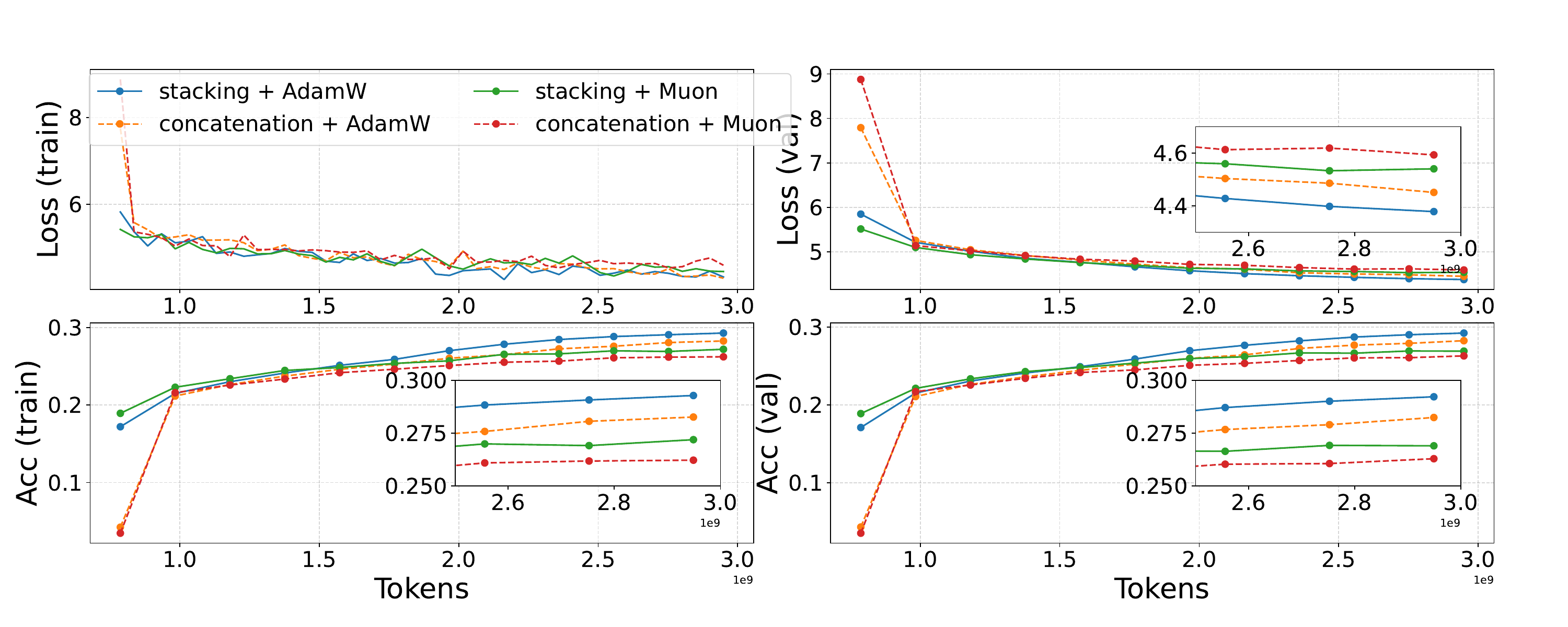}
    \caption{Stacking and concatenation for the 12.6M, 64-layer to 50.4M, 256-layer expansion ($M=4$). The stacking configurations retain lower loss and higher accuracy at the end of training.}\label{fig:70M}
\end{figure}

Inheriting optimizer state has a clearer effect for both growth-factors $M=2$ (\Figref{fig:38M_restart}) and $M=4$ (\Figref{fig:70M_restart}).
Across both optimizers, the inherited-state runs retain an advantage throughout the displayed training horizon; the improvement is particularly pronounced for AdamW.
This behavior supports the qualitative prediction that a depth refinement can reuse optimization information from the base model.
The same results appear in the 100.8M target and in the more aggressive $M=4$ expansion (Figures~\ref{fig:100M} and \ref{fig:70M}).
In both cases, the configuration labeled stacking ends with better loss and accuracy than the corresponding concatenation configuration under AdamW and Muon.

\begin{figure}[htbp]
    \centering
    \includegraphics[width=1.0\textwidth]{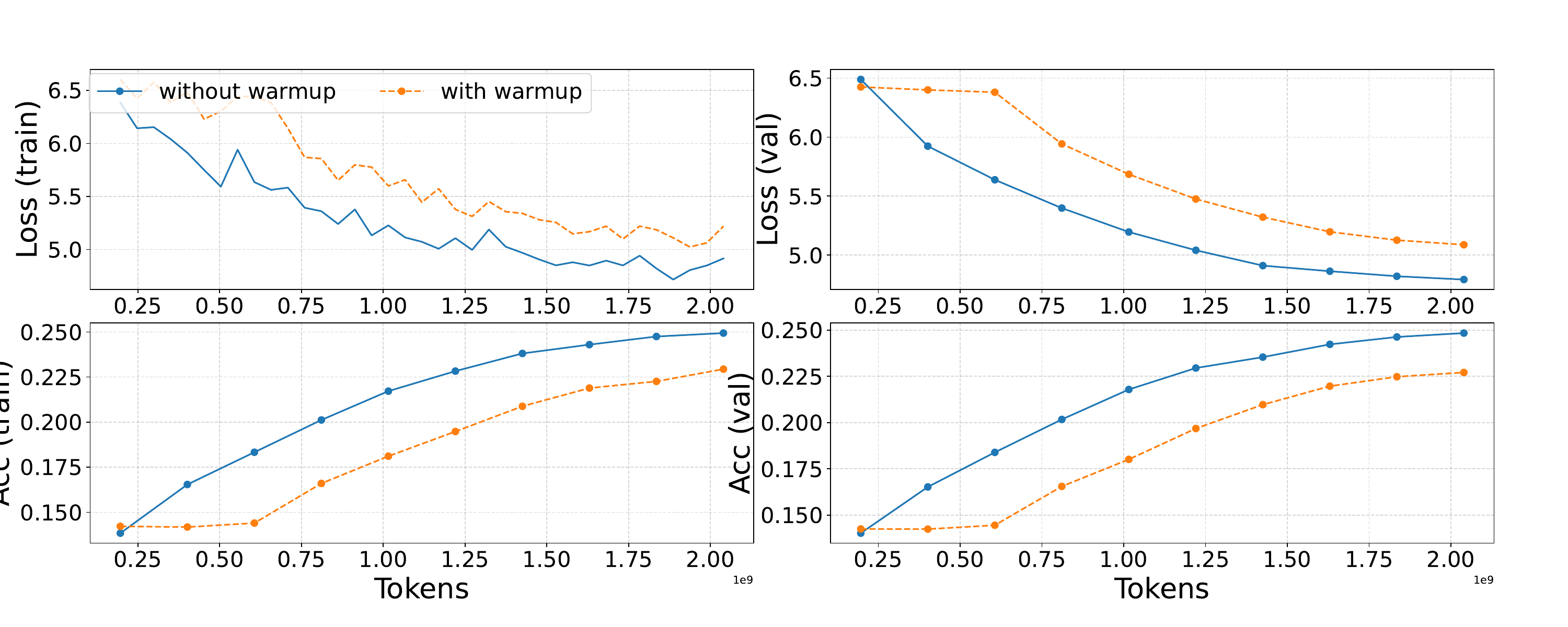}
    \caption{Scaled stacking for the 12.6M-to-25.2M depth expansion, with and without warmup. With the inherited optimizer state, the continual training is not affected by the absence of a warmup, while is slowed down when a warmup is used.}\label{fig:warmup}
\end{figure}

\paragraph{\blue{Downstream performance after continual training.}}\label{sec:downstream_continual}

\blue{We evaluate the final 0.9B checkpoints from Figure~\ref{fig:900M} to test whether the continual-training gains extend to downstream tasks.
Tables~\ref{tab:900M_downstream} and~\ref{tab:900M_glue} report the final benchmark scores and detailed GLUE results.
Scaled stacking outperforms concatenation on six of seven metrics in Table~\ref{tab:900M_downstream} and seven of eleven GLUE metrics.
These results show that the continual-training with scaled stacking gains extend to downstream performance over with concatenation at the same model size and training FLOP budget.}

\begin{table}[htbp]
    \centering
    \small
    \caption{Downstream performance of the final 0.9B checkpoints. All metrics are the original scores.}
    \label{tab:900M_downstream}
    \begin{tabular}{lcc}
        \toprule
        Metric & Scaled stacking & Concatenation \\
        \midrule
        ARC-C $\uparrow$ & \textbf{23.29} & 22.18 \\
        ARC-E $\uparrow$ & \textbf{40.53} & 38.22 \\
        HellaSwag $\uparrow$ & \textbf{31.97} & 29.59 \\
        MMLU $\uparrow$ & 25.61 & \textbf{27.01} \\
        Lambada-en (ACC) $\uparrow$ & \textbf{32.41} & 28.41 \\
        \midrule
        Lambada-en (PPL) $\downarrow$ & \textbf{41.89} & 75.91 \\
        WikiText-2 (PPL) $\downarrow$ & \textbf{35.67} & 44.11 \\
        \bottomrule
    \end{tabular}
\end{table}

\begin{table}[htbp]
    \centering
    \small
    \caption{GLUE results for the final 0.9B checkpoints. All metrics are the original scores.}
    \label{tab:900M_glue}
    \begin{tabular}{lcc}
        \toprule
        Metric & Scaled stacking & Concatenation \\
        \midrule
        CoLA (MCC) $\uparrow$ & \textbf{3.99} & 2.54 \\
        MNLI (ACC) $\uparrow$ & \textbf{34.29} & 32.69 \\
        MNLI-mm (ACC) $\uparrow$ & \textbf{34.99} & 34.09 \\
        MRPC (ACC) $\uparrow$ & \textbf{57.60} & 38.48 \\
        MRPC (F1) $\uparrow$ & \textbf{69.27} & 31.98 \\
        QNLI (ACC) $\uparrow$ & 50.59 & \textbf{50.69} \\
        QQP (ACC) $\uparrow$ & 48.36 & \textbf{59.33} \\
        QQP (F1) $\uparrow$ & \textbf{43.43} & 25.54 \\
        RTE (ACC) $\uparrow$ & \textbf{54.51} & 54.15 \\
        SST-2 (ACC) $\uparrow$ & 53.90 & \textbf{56.42} \\
        WNLI (ACC) $\uparrow$ & 54.93 & \textbf{56.34} \\
        \bottomrule
    \end{tabular}
\end{table}

\clearpage

\paragraph{\blue{Continual training with TinyLlama.}}\label{sec:tinyllama_continual}

\blue{We further compare scaled stacking and concatenation using the TinyLlama pre-training codebase\footnote{\blue{\url{https://github.com/jzhang38/TinyLlama}}} \citep{zhang2024tinyllama}.
This is also the codebase used by \citet{du2024stacking}, allowing us to revisit their comparison within the same training framework using a deeper base model.}

\blue{We first train an 80-layer base model on 1B tokens, with the configuration in Table~\ref{tab:tinyllama_config}.
Starting from the same checkpoint, we apply in-place stacking or full-block concatenation with growth-factor $M=2$, producing two 160-layer models.
Both models then undergo continual training on approximately 3B additional tokens.
The global batch size is 1M tokens during both base-model training and continual training.
The two up-scaled models use identical training data and matched token and training FLOP budgets.}

\begin{table}[htbp]
    \centering
    \small
    \caption{\blue{Base-model configuration for the TinyLlama continual-training experiment. Depth up-scaling increases the number of layers from 80 to 160.}}
    \label{tab:tinyllama_config}
    \blue{\begin{tabular}{ll}
        \toprule
        Configuration & Value \\
        \midrule
        block size & 1024 \\
        layers & 80 \\
        head counts & 8 \\
        embedding dim & 128 \\
        rotary percentage & 1.0 \\
        norm & FusedRMSNorm \\
        mlpclass & LLaMAMLP \\
        \bottomrule
    \end{tabular}}
\end{table}

\begin{figure}[htbp]
    \centering
    \includegraphics[width=1.0\textwidth]{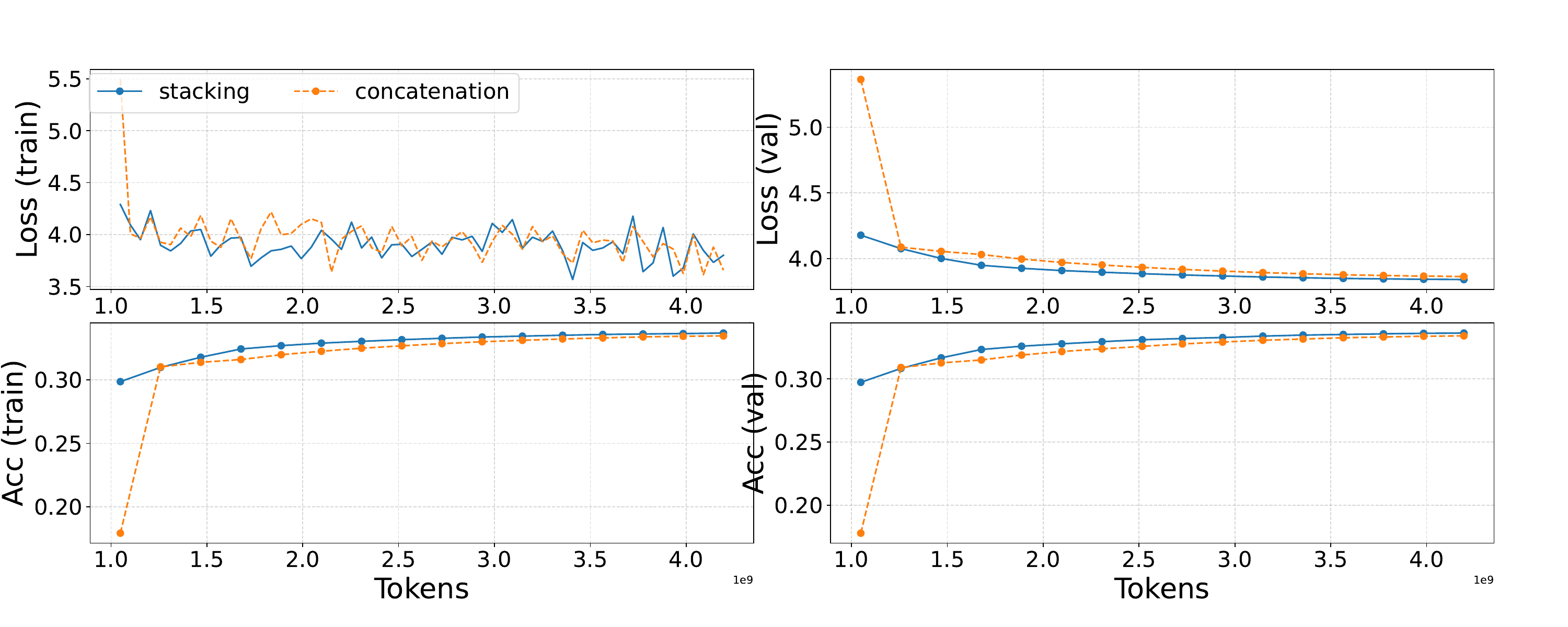}
    \caption{\blue{Continual training with the TinyLlama codebase after depth up-scaling from 80 to 160 layers ($M=2$).
    Stacking and concatenation start from the same checkpoint trained on 1B tokens and are each trained on approximately 3B additional tokens, using identical data and matching training FLOP budgets.}}
    \label{fig:tinyllama_continual}
\end{figure}

\blue{Figure~\ref{fig:tinyllama_continual} reports training and validation loss and token accuracy.
Stacking starts with lower loss and higher token accuracy after up-scaling, while oncatenation produces a larger lass spike and recovers slower during continual training. 
Stacking retains lower validation loss and higher validation token accuracy at the end of the matched training budget.}

\end{document}